%% file: main.tex
\documentclass[10pt]{article}
\usepackage{opbpreprint}
\usepackage[T1]{fontenc}
\usepackage{amsmath,amsthm}
\usepackage{newtxmath}
\usepackage{microtype}
\usepackage{booktabs,tabularx,multirow,makecell}
\usepackage{array}
\usepackage{longtable}
\usepackage{xcolor}
\usepackage{combelow}
\usepackage{graphicx}
\usepackage{tikz}
\usetikzlibrary{arrows.meta,positioning}
\usepackage{enumitem}
\usepackage[numbers,sort&compress]{natbib}
\usepackage[colorlinks=true,linkcolor=blue!50!black,citecolor=blue!50!black,urlcolor=blue!50!black]{hyperref}
\usepackage[capitalise]{cleveref}
\usepackage{caption}
\usepackage{placeins}

\usepackage{xurl}
\usepackage{etoc}
\setlist{nosep,leftmargin=*}

\input{macros}
\input{tables/gen-final/macros}
\input{tables/gen-final/analysis_macros}

\input{tables/gen-final/benchtrust_agree_macros}

\input{tables/gen-final/benchtrust_plane_macros}

\input{release}
\renewcommand{\genNTests}{\dsHeadlineTests}

\theoremstyle{plain}

\newcommand{\pass}{\textsc{pass}}
\newcommand{\fail}{\textsc{fail}}
\newcommand{\code}[1]{\texttt{#1}}

\title{A Parsing Benchmark's Scorer Is a Measuring Instrument: \opb}
\author{%
  \makebox[1.6in][c]{Hunter Heidenreich}\makebox[1.6in][c]{Vikas Paruchuri}\makebox[1.6in][c]{Paul Scemama}\\
  \makebox[1.6in][c]{\small\texttt{hunter@datalab.to}}\makebox[1.6in][c]{\small\texttt{vik@datalab.to}}\makebox[1.6in][c]{\small\texttt{paul@datalab.to}}\\[6pt]
  \includegraphics[height=10pt]{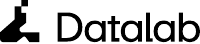}
}
\date{}

\begin{document}
\maketitle\suppressfloats[t]

\begin{abstract}
\input{sections/body/abstract}
\end{abstract}

\etocdepthtag.toc{mtbody}
\input{sections/body/intro}
\input{sections/body/benchmark}
\input{sections/body/instrument}
\input{sections/body/results}
\input{sections/body/related}
\input{sections/body/conclusion}

\FloatBarrier
\bibliographystyle{plainnat}
\bibliography{refs}

\clearpage
\appendix
\etocdepthtag.toc{mtappendix}
\etocsettagdepth{mtbody}{none}
\etocsettagdepth{mtappendix}{subsection}
\etocsettocstyle{\section*{Appendix Contents}}{}
{\small\tableofcontents}
\input{sections/app/construction}
\input{sections/app/spec}
\input{sections/app/verification}
\input{sections/app/protocol}
\input{sections/app/results}
\input{sections/app/related}

\end{document}

%% file: macros.tex

\input{tables/gen-final/dataset_macros}

\input{tables/gen-final/family_macros}

\input{tables/gen-final/release/release_macros}

\input{tables/gen-final/layout_kinds_macros}

\input{tables/gen-final/scorer_tables_macros}
\providecommand{\dsDerComputed}{0}
\newcommand{\opb}{OmniParseBench}
\newcommand{\OPB}{OPB}
\newcommand{\opbversion}{\scorerName}   %
\newcommand{\nTests}{\dsTests}
\newcommand{\nPages}{\dsPages}
\newcommand{\nDocs}{\dsDocs}
\newcommand{\nSuites}{\dsSuites}
\newcommand{\nLangs}{\dsLangs}
\newcommand{\nImagePages}{\dsImagePages}

\newcommand{\nPresentText}{\dsPresentText}
\newcommand{\nPresentLatex}{\dsPresentLatex}
\newcommand{\nPresentNumber}{\dsPresentNumber}
\newcommand{\nOrder}{\dsOrder}
\newcommand{\nRepeat}{\dsRepeat}
\newcommand{\nTableCell}{\dsTableCell}
\newcommand{\nLayout}{\dsLayoutKind}

\newcommand{\nTextFam}{\dsTextFam}
\newcommand{\nSystems}{\genNSystems}          %

\newcommand{\ord}[1]{#1\ifnum\numexpr((#1-5)/10)-(((#1-50)/100)*10)\relax=1 th\else\ifcase\numexpr #1-((#1-5)/10)*10\relax th\or st\or nd\or rd\else th\fi\fi}

\providecommand{\budgetHwMax}{3}\providecommand{\budgetHwRate}{25}\providecommand{\budgetDegMax}{2}\providecommand{\budgetDegRate}{40}\providecommand{\budgetMinG}{12}

\newcommand{\nword}[1]{\ifcase\numexpr#1\relax zero\or one\or two\or three\or four\or five\or six\or seven\or eight\or nine\or ten\else #1\fi}

%% file: tables/gen-final/dataset_macros.tex
\newcommand{\dsTests}{57{,}697}
\newcommand{\dsPages}{4{,}532}
\newcommand{\dsDocs}{3{,}667}
\newcommand{\dsSuites}{29}
\newcommand{\dsLangs}{100}
\newcommand{\dsTestsPerPage}{12.7}

\newcommand{\dsImagePages}{2{,}070}
\newcommand{\dsImagePagesPct}{46}
\newcommand{\dsDerModelPanel}{21{,}565}
\newcommand{\dsDerAuthored}{8{,}081}
\newcommand{\dsDerPublisherMarkup}{7{,}823}
\newcommand{\dsDerHumanReview}{7{,}131}
\newcommand{\dsDerTextLayer}{5{,}939}
\newcommand{\dsDerUpstreamOlmocr}{3{,}933}
\newcommand{\dsDerSourceTranscription}{1{,}285}
\newcommand{\dsDerExtractorAgreement}{651}
\newcommand{\dsDerComputed}{626}
\newcommand{\dsDerModelReview}{600}
\newcommand{\dsDerUpstreamFrbench}{63}

\newcommand{\dsDerPctModelPanel}{38}
\newcommand{\dsDerPctAuthored}{14}
\newcommand{\dsDerPctPublisherMarkup}{14}
\newcommand{\dsDerPctHumanReview}{12}
\newcommand{\dsDerPctTextLayer}{10}
\newcommand{\dsDerPctUpstreamOlmocr}{7}
\newcommand{\dsDerPctSourceTranscription}{2}
\newcommand{\dsDerPctExtractorAgreement}{1}
\newcommand{\dsDerPctComputed}{1}
\newcommand{\dsDerPctModelReview}{1}
\newcommand{\dsDerPctUpstreamFrbench}{$<$1}

\newcommand{\dsDerGroupPctIndep}{41}
\newcommand{\dsDerGroupPctReviewed}{20}
\newcommand{\dsDerGroupPctModel}{39}
\newcommand{\dsAbsent}{236}
\newcommand{\dsBlankField}{122}
\newcommand{\dsEmptyCellRatio}{351}

\newcommand{\dsFormat}{537}
\newcommand{\dsHeadingLevels}{60}
\newcommand{\dsLayoutAbsent}{1{,}218}
\newcommand{\dsLayoutKind}{6{,}189}

\newcommand{\dsMaxTables}{350}

\newcommand{\dsNoBlockInCell}{499}
\newcommand{\dsNoExcessRepeats}{1{,}456}
\newcommand{\dsNoInventedText}{271}
\newcommand{\dsOrder}{5{,}575}
\newcommand{\dsPageNearEmpty}{144}

\newcommand{\dsRepeat}{4{,}933}
\newcommand{\dsTableCell}{10{,}530}

\newcommand{\dsLayoutKindModelPanel}{1{,}513}
\newcommand{\dsPresentText}{17{,}077}
\newcommand{\dsPresentLatex}{4{,}175}
\newcommand{\dsPresentNumber}{3{,}974}

\newcommand{\dsTextFam}{37{,}963}
\newcommand{\dsTablesFam}{11{,}730}
\newcommand{\dsLayoutFam}{7{,}407}
\newcommand{\dsFormatFam}{597}

\newcommand{\dsHeadlineTests}{57{,}100}

\newcommand{\dsPresentKZero}{16{,}166}
\newcommand{\dsPresentKOne}{622}
\newcommand{\dsPresentKTwo}{241}
\newcommand{\dsPresentKThree}{48}

\newcommand{\dsPresentKMax}{3}
\newcommand{\dsTextDigit}{6{,}088}
\newcommand{\dsTextDigitEdits}{143}
\newcommand{\dsCellDigit}{8{,}168}

\newcommand{\dsExactCase}{4{,}714}

%% file: tables/gen-final/family_macros.tex
\newcommand{\fpTopN}{15}
\newcommand{\fpNSystems}{54}
\newcommand{\fpDraws}{2{,}000}
\newcommand{\fpAdjTotal}{53}
\newcommand{\fpPairTotal}{1{,}431}
\newcommand{\fpHalfMedText}{1.1}
\newcommand{\fpHalfMaxText}{1.5}
\newcommand{\fpAdjSigText}{26}
\newcommand{\fpPairSigText}{1{,}386}
\newcommand{\fpSdAllText}{15.5}
\newcommand{\fpSdTopText}{4.5}
\newcommand{\fpTestsText}{37{,}963}
\newcommand{\fpDocsText}{3{,}504}
\newcommand{\fpEffWeightAllText}{32}
\newcommand{\fpEffWeightTopText}{32}
\newcommand{\fpHalfMedTables}{1.9}
\newcommand{\fpHalfMaxTables}{2.4}
\newcommand{\fpAdjSigTables}{11}
\newcommand{\fpPairSigTables}{1{,}326}
\newcommand{\fpSdAllTables}{19.0}
\newcommand{\fpSdTopTables}{4.8}
\newcommand{\fpTestsTables}{11{,}730}
\newcommand{\fpDocsTables}{1{,}269}
\newcommand{\fpEffWeightAllTables}{40}
\newcommand{\fpEffWeightTopTables}{31}
\newcommand{\fpHalfMedLayout}{1.4}
\newcommand{\fpHalfMaxLayout}{1.9}
\newcommand{\fpAdjSigLayout}{18}
\newcommand{\fpPairSigLayout}{1{,}345}
\newcommand{\fpSdAllLayout}{14.8}
\newcommand{\fpSdTopLayout}{7.2}
\newcommand{\fpTestsLayout}{7{,}407}
\newcommand{\fpDocsLayout}{1{,}934}
\newcommand{\fpEffWeightAllLayout}{28}
\newcommand{\fpEffWeightTopLayout}{37}
\newcommand{\fpHalfMedHeadline}{1.0}
\newcommand{\fpHalfMaxHeadline}{1.5}
\newcommand{\fpAdjSigHeadline}{20}
\newcommand{\fpPairSigHeadline}{1{,}372}
\newcommand{\fpSdAllHeadline}{15.4}
\newcommand{\fpSdTopHeadline}{3.6}
\newcommand{\fpTestsHeadline}{57{,}100}
\newcommand{\fpDocsHeadline}{3{,}642}

\newcommand{\fpEtaSqText}{0.34}
\newcommand{\fpEffDocsText}{2{,}376}

\newcommand{\fpEtaSqTables}{0.51}
\newcommand{\fpEffDocsTables}{932}

\newcommand{\fpEtaSqLayout}{0.43}
\newcommand{\fpEffDocsLayout}{1{,}257}

\newcommand{\fpSeRatioMin}{1.4}
\newcommand{\fpSeRatioMax}{2.4}

%% file: tables/gen-final/release/release_macros.tex
\newcommand{\relPagesNew}{4{,}532}

%% file: tables/gen-final/layout_kinds_macros.tex
\newcommand{\lkNKinds}{10}
\newcommand{\lkTestsAll}{6{,}189}

\newcommand{\lkColSpec}{@{}l r r r r r r r r r r r r @{}}

%% file: tables/gen-final/scorer_tables_macros.tex
\newcommand{\stMarkKinds}{bold, italic, underline, strikethrough, superscript, subscript, insertion and code}

\newcommand{\stDegRaw}{1{,}000{,}000}
\newcommand{\stDegText}{200{,}000}
\newcommand{\stDegDepth}{200}
\newcommand{\stDegUnclosed}{2{,}000}
\newcommand{\stDegGroups}{200}
\newcommand{\stDegElements}{50{,}000}
\newcommand{\stMathNesting}{64}
\newcommand{\stInventedRun}{40}
\newcommand{\stRepeatRun}{16}
\newcommand{\stAbsentMinWords}{2}
\newcommand{\stAbsentMinChars}{8}
\newcommand{\stAbsentBudgetShare}{a quarter}
\newcommand{\stEmptyCellsMin}{20}
\newcommand{\stLayoutCover}{half}
\newcommand{\stLeaderWeight}{4}

\newcommand{\stMarkChars}{3}

%% file: tables/gen-final/macros.tex
\newcommand{\genNSystems}{67}
\newcommand{\genNHeadlineSystems}{54}
\newcommand{\genNNoHeadlineSystems}{13}
\newcommand{\genNDatalabSystems}{9}
\newcommand{\genNTests}{57{,}100}

\newcommand{\genTierAdjSig}{20}
\newcommand{\genTierAdjTotal}{53}
\newcommand{\genTierPairsSig}{1{,}372}
\newcommand{\genTierPairsTotal}{1{,}431}
\newcommand{\genTierHalfMin}{0.5}
\newcommand{\genTierHalfMax}{1.5}
\newcommand{\genTierDraws}{2{,}000}
\newcommand{\genTierAdjSigHolm}{13}
\newcommand{\genTierPairsSigHolm}{1{,}324}
\newcommand{\genTierPDraws}{200{,}000}

\newcommand{\genSuiteTopThreePct}{44}
\newcommand{\genSuiteTopThreeN}{25,174}
\newcommand{\genNSuiteCellsText}{29}
\newcommand{\genTauSuiteText}{0.925}
\newcommand{\genSuiteGapText}{2.4}
\newcommand{\genNSuiteCellsTables}{17}
\newcommand{\genTauSuiteTables}{0.881}
\newcommand{\genSuiteGapTables}{9.7}
\newcommand{\genNSuiteCellsLayout}{25}
\newcommand{\genTauSuiteLayout}{0.856}
\newcommand{\genSuiteGapLayout}{$-$1.6}
\newcommand{\genTauB}{0.880}

\newcommand{\genTauC}{0.821}

\newcommand{\genTauF}{0.908}
\newcommand{\genMaxRankShiftF}{9}
\newcommand{\genTauNoiseA}{0.983}

\newcommand{\genFlipB}{48}

\newcommand{\genNResolvedA}{1{,}372}
\newcommand{\genSplitHalfTau}{0.966}
\newcommand{\genSplitHalfLo}{0.951}
\newcommand{\genSplitHalfHi}{0.976}

\newcommand{\genMoveRise}{GPT-6.1 Terra (from \ord{32} to \ord{12}), Reducto (R-1, agentic) (from \ord{26} to \ord{17}), Extend (performance engine 2.1, agentic) (from \ord{22} to \ord{14})}
\newcommand{\genMoveFall}{Gemini 4 Argon (from \ord{1} to \ord{8}), grounded OCRia-1 (from \ord{18} to \ord{25}), MinerU2.5-Pro (from \ord{19} to \ord{26})}

\newcommand{\genSliceHandwritingEff}{119}

\newcommand{\genSliceFormEff}{182}

\newcommand{\genSliceHandwritingBest}{92.9}

\newcommand{\genSliceHandwritingBestOpen}{80.7}

\newcommand{\genSliceHandwritingHardest}{12}

\newcommand{\genSliceTinyHardest}{37}

\providecommand{\genSys}[2]{\ifcsname genSys@#1@#2\endcsname\csname genSys@#1@#2\endcsname\else\genSysUndefined\fi}
\expandafter\def\csname genSys@Gemini 4 Argon@headline\endcsname{92.8}
\expandafter\def\csname genSys@Gemini 4 Argon@rankA\endcsname{1}
\expandafter\def\csname genSys@Gemini 4 Argon@rankB\endcsname{5}
\expandafter\def\csname genSys@Gemini 4 Argon@rankC\endcsname{8}
\expandafter\def\csname genSys@Gemini 4 Argon@rankD\endcsname{1}
\expandafter\def\csname genSys@Gemini 4 Argon@rankE\endcsname{1}
\expandafter\def\csname genSys@Gemini 4 Argon@rankF\endcsname{1}
\expandafter\def\csname genSys@Gemini 4 Carbon@headline\endcsname{92.8}
\expandafter\def\csname genSys@Gemini 4 Carbon@rankA\endcsname{2}
\expandafter\def\csname genSys@Gemini 4 Carbon@rankB\endcsname{4}
\expandafter\def\csname genSys@Gemini 4 Carbon@rankC\endcsname{6}
\expandafter\def\csname genSys@Gemini 4 Carbon@rankD\endcsname{2}
\expandafter\def\csname genSys@Gemini 4 Carbon@rankE\endcsname{2}
\expandafter\def\csname genSys@Gemini 4 Carbon@rankF\endcsname{2}
\expandafter\def\csname genSys@Datalab accurate@headline\endcsname{92.4}
\expandafter\def\csname genSys@Datalab accurate@rankA\endcsname{3}
\expandafter\def\csname genSys@Datalab accurate@rankB\endcsname{1}
\expandafter\def\csname genSys@Datalab accurate@rankC\endcsname{2}
\expandafter\def\csname genSys@Datalab accurate@rankD\endcsname{3}
\expandafter\def\csname genSys@Datalab accurate@rankE\endcsname{3}
\expandafter\def\csname genSys@Datalab accurate@rankF\endcsname{3}
\expandafter\def\csname genSys@Datalab balanced@headline\endcsname{92.2}
\expandafter\def\csname genSys@Datalab balanced@rankA\endcsname{4}
\expandafter\def\csname genSys@Datalab balanced@rankB\endcsname{2}
\expandafter\def\csname genSys@Datalab balanced@rankC\endcsname{3}
\expandafter\def\csname genSys@Datalab balanced@rankD\endcsname{4}
\expandafter\def\csname genSys@Datalab balanced@rankE\endcsname{4}
\expandafter\def\csname genSys@Datalab balanced@rankF\endcsname{5}
\expandafter\def\csname genSys@Datalab fast@headline\endcsname{91.7}
\expandafter\def\csname genSys@Datalab fast@rankA\endcsname{5}
\expandafter\def\csname genSys@Datalab fast@rankB\endcsname{3}
\expandafter\def\csname genSys@Datalab fast@rankC\endcsname{5}
\expandafter\def\csname genSys@Datalab fast@rankD\endcsname{5}
\expandafter\def\csname genSys@Datalab fast@rankE\endcsname{5}
\expandafter\def\csname genSys@Datalab fast@rankF\endcsname{4}
\expandafter\def\csname genSys@Gemini 4 Hydrogen@headline\endcsname{89.7}
\expandafter\def\csname genSys@Gemini 4 Hydrogen@rankA\endcsname{6}
\expandafter\def\csname genSys@Gemini 4 Hydrogen@rankB\endcsname{9}
\expandafter\def\csname genSys@Gemini 4 Hydrogen@rankC\endcsname{11}
\expandafter\def\csname genSys@Gemini 4 Hydrogen@rankD\endcsname{6}
\expandafter\def\csname genSys@Gemini 4 Hydrogen@rankE\endcsname{6}
\expandafter\def\csname genSys@Gemini 4 Hydrogen@rankF\endcsname{6}
\expandafter\def\csname genSys@Gemini 3.8 Flash@headline\endcsname{87.5}
\expandafter\def\csname genSys@Gemini 3.8 Flash@rankA\endcsname{7}
\expandafter\def\csname genSys@Gemini 3.8 Flash@rankB\endcsname{10}
\expandafter\def\csname genSys@Gemini 3.8 Flash@rankC\endcsname{9}
\expandafter\def\csname genSys@Gemini 3.8 Flash@rankD\endcsname{8}
\expandafter\def\csname genSys@Gemini 3.8 Flash@rankE\endcsname{8}
\expandafter\def\csname genSys@Gemini 3.8 Flash@rankF\endcsname{8}
\expandafter\def\csname genSys@Claude Opus 5.5@headline\endcsname{87.5}
\expandafter\def\csname genSys@Claude Opus 5.5@rankA\endcsname{8}
\expandafter\def\csname genSys@Claude Opus 5.5@rankB\endcsname{6}
\expandafter\def\csname genSys@Claude Opus 5.5@rankC\endcsname{1}
\expandafter\def\csname genSys@Claude Opus 5.5@rankD\endcsname{7}
\expandafter\def\csname genSys@Claude Opus 5.5@rankE\endcsname{7}
\expandafter\def\csname genSys@Claude Opus 5.5@rankF\endcsname{7}
\expandafter\def\csname genSys@LlamaParse@headline\endcsname{86.8}
\expandafter\def\csname genSys@LlamaParse@rankA\endcsname{9}
\expandafter\def\csname genSys@LlamaParse@rankB\endcsname{11}
\expandafter\def\csname genSys@LlamaParse@rankC\endcsname{10}
\expandafter\def\csname genSys@LlamaParse@rankD\endcsname{9}
\expandafter\def\csname genSys@LlamaParse@rankE\endcsname{9}
\expandafter\def\csname genSys@LlamaParse@rankF\endcsname{13}
\expandafter\def\csname genSys@Claude Sonnet 5.5@headline\endcsname{86.3}
\expandafter\def\csname genSys@Claude Sonnet 5.5@rankA\endcsname{10}
\expandafter\def\csname genSys@Claude Sonnet 5.5@rankB\endcsname{7}
\expandafter\def\csname genSys@Claude Sonnet 5.5@rankC\endcsname{4}
\expandafter\def\csname genSys@Claude Sonnet 5.5@rankD\endcsname{10}
\expandafter\def\csname genSys@Claude Sonnet 5.5@rankE\endcsname{10}
\expandafter\def\csname genSys@Claude Sonnet 5.5@rankF\endcsname{9}
\expandafter\def\csname genSys@GPT-6.2 Sol@headline\endcsname{86.2}
\expandafter\def\csname genSys@GPT-6.2 Sol@rankA\endcsname{11}
\expandafter\def\csname genSys@GPT-6.2 Sol@rankB\endcsname{8}
\expandafter\def\csname genSys@GPT-6.2 Sol@rankC\endcsname{7}
\expandafter\def\csname genSys@GPT-6.2 Sol@rankD\endcsname{11}
\expandafter\def\csname genSys@GPT-6.2 Sol@rankE\endcsname{11}
\expandafter\def\csname genSys@GPT-6.2 Sol@rankF\endcsname{10}
\expandafter\def\csname genSys@chandra-ocr-2@headline\endcsname{85.6}
\expandafter\def\csname genSys@chandra-ocr-2@rankA\endcsname{12}
\expandafter\def\csname genSys@chandra-ocr-2@rankB\endcsname{13}
\expandafter\def\csname genSys@chandra-ocr-2@rankC\endcsname{15}
\expandafter\def\csname genSys@chandra-ocr-2@rankD\endcsname{12}
\expandafter\def\csname genSys@chandra-ocr-2@rankE\endcsname{12}
\expandafter\def\csname genSys@chandra-ocr-2@rankF\endcsname{12}
\expandafter\def\csname genSys@Gemini 4 Neon@headline\endcsname{83.3}
\expandafter\def\csname genSys@Gemini 4 Neon@rankA\endcsname{13}
\expandafter\def\csname genSys@Gemini 4 Neon@rankB\endcsname{14}
\expandafter\def\csname genSys@Gemini 4 Neon@rankC\endcsname{18}
\expandafter\def\csname genSys@Gemini 4 Neon@rankD\endcsname{15}
\expandafter\def\csname genSys@Gemini 4 Neon@rankE\endcsname{15}
\expandafter\def\csname genSys@Gemini 4 Neon@rankF\endcsname{11}
\expandafter\def\csname genSys@dots.mocr@headline\endcsname{83.3}
\expandafter\def\csname genSys@dots.mocr@rankA\endcsname{14}
\expandafter\def\csname genSys@dots.mocr@rankB\endcsname{15}
\expandafter\def\csname genSys@dots.mocr@rankC\endcsname{16}
\expandafter\def\csname genSys@dots.mocr@rankD\endcsname{14}
\expandafter\def\csname genSys@dots.mocr@rankE\endcsname{13}
\expandafter\def\csname genSys@dots.mocr@rankF\endcsname{20}
\expandafter\def\csname genSys@PaddleOCR-VL-1.8@headline\endcsname{83.2}
\expandafter\def\csname genSys@PaddleOCR-VL-1.8@rankA\endcsname{15}
\expandafter\def\csname genSys@PaddleOCR-VL-1.8@rankB\endcsname{19}
\expandafter\def\csname genSys@PaddleOCR-VL-1.8@rankC\endcsname{21}
\expandafter\def\csname genSys@PaddleOCR-VL-1.8@rankD\endcsname{13}
\expandafter\def\csname genSys@PaddleOCR-VL-1.8@rankE\endcsname{14}
\expandafter\def\csname genSys@PaddleOCR-VL-1.8@rankF\endcsname{19}
\expandafter\def\csname genSys@Surya OCR 2.5@headline\endcsname{82.5}
\expandafter\def\csname genSys@Surya OCR 2.5@rankA\endcsname{16}
\expandafter\def\csname genSys@Surya OCR 2.5@rankB\endcsname{16}
\expandafter\def\csname genSys@Surya OCR 2.5@rankC\endcsname{22}
\expandafter\def\csname genSys@Surya OCR 2.5@rankD\endcsname{17}
\expandafter\def\csname genSys@Surya OCR 2.5@rankE\endcsname{16}
\expandafter\def\csname genSys@Surya OCR 2.5@rankF\endcsname{15}
\expandafter\def\csname genSys@Claude Haiku 5.5@headline\endcsname{82.0}
\expandafter\def\csname genSys@Claude Haiku 5.5@rankA\endcsname{17}
\expandafter\def\csname genSys@Claude Haiku 5.5@rankB\endcsname{12}
\expandafter\def\csname genSys@Claude Haiku 5.5@rankC\endcsname{13}
\expandafter\def\csname genSys@Claude Haiku 5.5@rankD\endcsname{18}
\expandafter\def\csname genSys@Claude Haiku 5.5@rankE\endcsname{17}
\expandafter\def\csname genSys@Claude Haiku 5.5@rankF\endcsname{16}
\expandafter\def\csname genSys@OCRia-1 (+ vendor grounding, Docling Heron)@headline\endcsname{82.0}
\expandafter\def\csname genSys@OCRia-1 (+ vendor grounding, Docling Heron)@rankA\endcsname{18}
\expandafter\def\csname genSys@OCRia-1 (+ vendor grounding, Docling Heron)@rankB\endcsname{21}
\expandafter\def\csname genSys@OCRia-1 (+ vendor grounding, Docling Heron)@rankC\endcsname{25}
\expandafter\def\csname genSys@OCRia-1 (+ vendor grounding, Docling Heron)@rankD\endcsname{19}
\expandafter\def\csname genSys@OCRia-1 (+ vendor grounding, Docling Heron)@rankE\endcsname{18}
\expandafter\def\csname genSys@OCRia-1 (+ vendor grounding, Docling Heron)@rankF\endcsname{18}
\expandafter\def\csname genSys@MinerU2.5-Pro@headline\endcsname{81.7}
\expandafter\def\csname genSys@MinerU2.5-Pro@rankA\endcsname{19}
\expandafter\def\csname genSys@MinerU2.5-Pro@rankB\endcsname{26}
\expandafter\def\csname genSys@MinerU2.5-Pro@rankC\endcsname{26}
\expandafter\def\csname genSys@MinerU2.5-Pro@rankD\endcsname{20}
\expandafter\def\csname genSys@MinerU2.5-Pro@rankE\endcsname{19}
\expandafter\def\csname genSys@MinerU2.5-Pro@rankF\endcsname{25}
\expandafter\def\csname genSys@Infinity-Parser2-Pro@headline\endcsname{81.4}
\expandafter\def\csname genSys@Infinity-Parser2-Pro@rankA\endcsname{20}
\expandafter\def\csname genSys@Infinity-Parser2-Pro@rankB\endcsname{20}
\expandafter\def\csname genSys@Infinity-Parser2-Pro@rankC\endcsname{23}
\expandafter\def\csname genSys@Infinity-Parser2-Pro@rankD\endcsname{21}
\expandafter\def\csname genSys@Infinity-Parser2-Pro@rankE\endcsname{20}
\expandafter\def\csname genSys@Infinity-Parser2-Pro@rankF\endcsname{21}
\expandafter\def\csname genSys@GPT-6 Luna@headline\endcsname{81.0}
\expandafter\def\csname genSys@GPT-6 Luna@rankA\endcsname{21}
\expandafter\def\csname genSys@GPT-6 Luna@rankB\endcsname{25}
\expandafter\def\csname genSys@GPT-6 Luna@rankC\endcsname{20}
\expandafter\def\csname genSys@GPT-6 Luna@rankD\endcsname{22}
\expandafter\def\csname genSys@GPT-6 Luna@rankE\endcsname{21}
\expandafter\def\csname genSys@GPT-6 Luna@rankF\endcsname{22}
\expandafter\def\csname genSys@Extend@headline\endcsname{80.6}
\expandafter\def\csname genSys@Extend@rankA\endcsname{22}
\expandafter\def\csname genSys@Extend@rankB\endcsname{24}
\expandafter\def\csname genSys@Extend@rankC\endcsname{14}
\expandafter\def\csname genSys@Extend@rankD\endcsname{16}
\expandafter\def\csname genSys@Extend@rankE\endcsname{22}
\expandafter\def\csname genSys@Extend@rankF\endcsname{14}
\expandafter\def\csname genSys@Mistral OCR 4.1@headline\endcsname{80.3}
\expandafter\def\csname genSys@Mistral OCR 4.1@rankA\endcsname{23}
\expandafter\def\csname genSys@Mistral OCR 4.1@rankB\endcsname{22}
\expandafter\def\csname genSys@Mistral OCR 4.1@rankC\endcsname{19}
\expandafter\def\csname genSys@Mistral OCR 4.1@rankD\endcsname{23}
\expandafter\def\csname genSys@Mistral OCR 4.1@rankE\endcsname{23}
\expandafter\def\csname genSys@Mistral OCR 4.1@rankF\endcsname{24}
\expandafter\def\csname genSys@Surya OCR 2@headline\endcsname{79.8}
\expandafter\def\csname genSys@Surya OCR 2@rankA\endcsname{24}
\expandafter\def\csname genSys@Surya OCR 2@rankB\endcsname{23}
\expandafter\def\csname genSys@Surya OCR 2@rankC\endcsname{27}
\expandafter\def\csname genSys@Surya OCR 2@rankD\endcsname{24}
\expandafter\def\csname genSys@Surya OCR 2@rankE\endcsname{24}
\expandafter\def\csname genSys@Surya OCR 2@rankF\endcsname{23}
\expandafter\def\csname genSys@MiniCPM-OCR-1.0@headline\endcsname{78.9}
\expandafter\def\csname genSys@MiniCPM-OCR-1.0@rankA\endcsname{25}
\expandafter\def\csname genSys@MiniCPM-OCR-1.0@rankB\endcsname{31}
\expandafter\def\csname genSys@MiniCPM-OCR-1.0@rankC\endcsname{29}
\expandafter\def\csname genSys@MiniCPM-OCR-1.0@rankD\endcsname{25}
\expandafter\def\csname genSys@MiniCPM-OCR-1.0@rankE\endcsname{25}
\expandafter\def\csname genSys@MiniCPM-OCR-1.0@rankF\endcsname{31}
\expandafter\def\csname genSys@Reducto@headline\endcsname{78.7}
\expandafter\def\csname genSys@Reducto@rankA\endcsname{26}
\expandafter\def\csname genSys@Reducto@rankB\endcsname{18}
\expandafter\def\csname genSys@Reducto@rankC\endcsname{17}
\expandafter\def\csname genSys@Reducto@rankD\endcsname{26}
\expandafter\def\csname genSys@Reducto@rankE\endcsname{26}
\expandafter\def\csname genSys@Reducto@rankF\endcsname{17}
\expandafter\def\csname genSys@OvisOCR3@headline\endcsname{77.6}
\expandafter\def\csname genSys@OvisOCR3@rankA\endcsname{27}
\expandafter\def\csname genSys@OvisOCR3@rankB\endcsname{30}
\expandafter\def\csname genSys@OvisOCR3@rankC\endcsname{31}
\expandafter\def\csname genSys@OvisOCR3@rankD\endcsname{29}
\expandafter\def\csname genSys@OvisOCR3@rankE\endcsname{27}
\expandafter\def\csname genSys@OvisOCR3@rankF\endcsname{29}
\expandafter\def\csname genSys@PaddleOCR-VL-1.6@headline\endcsname{77.4}
\expandafter\def\csname genSys@PaddleOCR-VL-1.6@rankA\endcsname{28}
\expandafter\def\csname genSys@PaddleOCR-VL-1.6@rankB\endcsname{33}
\expandafter\def\csname genSys@PaddleOCR-VL-1.6@rankC\endcsname{34}
\expandafter\def\csname genSys@PaddleOCR-VL-1.6@rankD\endcsname{28}
\expandafter\def\csname genSys@PaddleOCR-VL-1.6@rankE\endcsname{28}
\expandafter\def\csname genSys@PaddleOCR-VL-1.6@rankF\endcsname{32}
\expandafter\def\csname genSys@Azure@headline\endcsname{77.4}
\expandafter\def\csname genSys@Azure@rankA\endcsname{29}
\expandafter\def\csname genSys@Azure@rankB\endcsname{27}
\expandafter\def\csname genSys@Azure@rankC\endcsname{24}
\expandafter\def\csname genSys@Azure@rankD\endcsname{27}
\expandafter\def\csname genSys@Azure@rankE\endcsname{29}
\expandafter\def\csname genSys@Azure@rankF\endcsname{28}
\expandafter\def\csname genSys@LightOnOCR-3-4B@headline\endcsname{76.1}
\expandafter\def\csname genSys@LightOnOCR-3-4B@rankA\endcsname{30}
\expandafter\def\csname genSys@LightOnOCR-3-4B@rankB\endcsname{28}
\expandafter\def\csname genSys@LightOnOCR-3-4B@rankC\endcsname{30}
\expandafter\def\csname genSys@LightOnOCR-3-4B@rankD\endcsname{30}
\expandafter\def\csname genSys@LightOnOCR-3-4B@rankE\endcsname{30}
\expandafter\def\csname genSys@LightOnOCR-3-4B@rankF\endcsname{26}
\expandafter\def\csname genSys@OXR-1.0@headline\endcsname{75.5}
\expandafter\def\csname genSys@OXR-1.0@rankA\endcsname{31}
\expandafter\def\csname genSys@OXR-1.0@rankB\endcsname{34}
\expandafter\def\csname genSys@OXR-1.0@rankC\endcsname{33}
\expandafter\def\csname genSys@OXR-1.0@rankD\endcsname{31}
\expandafter\def\csname genSys@OXR-1.0@rankE\endcsname{31}
\expandafter\def\csname genSys@OXR-1.0@rankF\endcsname{34}
\expandafter\def\csname genSys@GPT-6.1 Terra@headline\endcsname{75.0}
\expandafter\def\csname genSys@GPT-6.1 Terra@rankA\endcsname{32}
\expandafter\def\csname genSys@GPT-6.1 Terra@rankB\endcsname{17}
\expandafter\def\csname genSys@GPT-6.1 Terra@rankC\endcsname{12}
\expandafter\def\csname genSys@GPT-6.1 Terra@rankD\endcsname{32}
\expandafter\def\csname genSys@GPT-6.1 Terra@rankE\endcsname{32}
\expandafter\def\csname genSys@GPT-6.1 Terra@rankF\endcsname{27}
\expandafter\def\csname genSys@LightOnOCR-3-0.8B@headline\endcsname{74.9}
\expandafter\def\csname genSys@LightOnOCR-3-0.8B@rankA\endcsname{33}
\expandafter\def\csname genSys@LightOnOCR-3-0.8B@rankB\endcsname{29}
\expandafter\def\csname genSys@LightOnOCR-3-0.8B@rankC\endcsname{32}
\expandafter\def\csname genSys@LightOnOCR-3-0.8B@rankD\endcsname{33}
\expandafter\def\csname genSys@LightOnOCR-3-0.8B@rankE\endcsname{33}
\expandafter\def\csname genSys@LightOnOCR-3-0.8B@rankF\endcsname{30}
\expandafter\def\csname genSys@Datalab lite@headline\endcsname{73.1}
\expandafter\def\csname genSys@Datalab lite@rankA\endcsname{34}
\expandafter\def\csname genSys@Datalab lite@rankB\endcsname{32}
\expandafter\def\csname genSys@Datalab lite@rankC\endcsname{28}
\expandafter\def\csname genSys@Datalab lite@rankD\endcsname{34}
\expandafter\def\csname genSys@Datalab lite@rankE\endcsname{34}
\expandafter\def\csname genSys@Datalab lite@rankF\endcsname{40}
\expandafter\def\csname genSys@Infinity-Parser2-Flash@headline\endcsname{72.4}
\expandafter\def\csname genSys@Infinity-Parser2-Flash@rankA\endcsname{35}
\expandafter\def\csname genSys@Infinity-Parser2-Flash@rankB\endcsname{35}
\expandafter\def\csname genSys@Infinity-Parser2-Flash@rankC\endcsname{37}
\expandafter\def\csname genSys@Infinity-Parser2-Flash@rankD\endcsname{35}
\expandafter\def\csname genSys@Infinity-Parser2-Flash@rankE\endcsname{36}
\expandafter\def\csname genSys@Infinity-Parser2-Flash@rankF\endcsname{33}
\expandafter\def\csname genSys@Unlimited-OCR 2@headline\endcsname{71.2}
\expandafter\def\csname genSys@Unlimited-OCR 2@rankA\endcsname{36}
\expandafter\def\csname genSys@Unlimited-OCR 2@rankB\endcsname{37}
\expandafter\def\csname genSys@Unlimited-OCR 2@rankC\endcsname{38}
\expandafter\def\csname genSys@Unlimited-OCR 2@rankD\endcsname{36}
\expandafter\def\csname genSys@Unlimited-OCR 2@rankE\endcsname{38}
\expandafter\def\csname genSys@Unlimited-OCR 2@rankF\endcsname{38}
\expandafter\def\csname genSys@GLM-OCR@headline\endcsname{71.2}
\expandafter\def\csname genSys@GLM-OCR@rankA\endcsname{37}
\expandafter\def\csname genSys@GLM-OCR@rankB\endcsname{40}
\expandafter\def\csname genSys@GLM-OCR@rankC\endcsname{43}
\expandafter\def\csname genSys@GLM-OCR@rankD\endcsname{39}
\expandafter\def\csname genSys@GLM-OCR@rankE\endcsname{37}
\expandafter\def\csname genSys@GLM-OCR@rankF\endcsname{35}
\expandafter\def\csname genSys@Granite-Docling@headline\endcsname{70.8}
\expandafter\def\csname genSys@Granite-Docling@rankA\endcsname{38}
\expandafter\def\csname genSys@Granite-Docling@rankB\endcsname{39}
\expandafter\def\csname genSys@Granite-Docling@rankC\endcsname{40}
\expandafter\def\csname genSys@Granite-Docling@rankD\endcsname{37}
\expandafter\def\csname genSys@Granite-Docling@rankE\endcsname{35}
\expandafter\def\csname genSys@Granite-Docling@rankF\endcsname{36}
\expandafter\def\csname genSys@Nemotron 3.5 Parse@headline\endcsname{70.6}
\expandafter\def\csname genSys@Nemotron 3.5 Parse@rankA\endcsname{39}
\expandafter\def\csname genSys@Nemotron 3.5 Parse@rankB\endcsname{41}
\expandafter\def\csname genSys@Nemotron 3.5 Parse@rankC\endcsname{39}
\expandafter\def\csname genSys@Nemotron 3.5 Parse@rankD\endcsname{38}
\expandafter\def\csname genSys@Nemotron 3.5 Parse@rankE\endcsname{39}
\expandafter\def\csname genSys@Nemotron 3.5 Parse@rankF\endcsname{37}
\expandafter\def\csname genSys@Unlimited-OCR@headline\endcsname{68.6}
\expandafter\def\csname genSys@Unlimited-OCR@rankA\endcsname{40}
\expandafter\def\csname genSys@Unlimited-OCR@rankB\endcsname{42}
\expandafter\def\csname genSys@Unlimited-OCR@rankC\endcsname{41}
\expandafter\def\csname genSys@Unlimited-OCR@rankD\endcsname{41}
\expandafter\def\csname genSys@Unlimited-OCR@rankE\endcsname{40}
\expandafter\def\csname genSys@Unlimited-OCR@rankF\endcsname{39}
\expandafter\def\csname genSys@MonkeyOCR@headline\endcsname{68.3}
\expandafter\def\csname genSys@MonkeyOCR@rankA\endcsname{41}
\expandafter\def\csname genSys@MonkeyOCR@rankB\endcsname{43}
\expandafter\def\csname genSys@MonkeyOCR@rankC\endcsname{42}
\expandafter\def\csname genSys@MonkeyOCR@rankD\endcsname{44}
\expandafter\def\csname genSys@MonkeyOCR@rankE\endcsname{41}
\expandafter\def\csname genSys@MonkeyOCR@rankF\endcsname{41}
\expandafter\def\csname genSys@Indra OCR@headline\endcsname{68.3}
\expandafter\def\csname genSys@Indra OCR@rankA\endcsname{42}
\expandafter\def\csname genSys@Indra OCR@rankB\endcsname{36}
\expandafter\def\csname genSys@Indra OCR@rankC\endcsname{35}
\expandafter\def\csname genSys@Indra OCR@rankD\endcsname{40}
\expandafter\def\csname genSys@Indra OCR@rankE\endcsname{42}
\expandafter\def\csname genSys@Indra OCR@rankF\endcsname{42}
\expandafter\def\csname genSys@LiteParse (OCRia-nano-1.5)@headline\endcsname{66.3}
\expandafter\def\csname genSys@LiteParse (OCRia-nano-1.5)@rankA\endcsname{43}
\expandafter\def\csname genSys@LiteParse (OCRia-nano-1.5)@rankB\endcsname{38}
\expandafter\def\csname genSys@LiteParse (OCRia-nano-1.5)@rankC\endcsname{36}
\expandafter\def\csname genSys@LiteParse (OCRia-nano-1.5)@rankD\endcsname{45}
\expandafter\def\csname genSys@LiteParse (OCRia-nano-1.5)@rankE\endcsname{44}
\expandafter\def\csname genSys@LiteParse (OCRia-nano-1.5)@rankF\endcsname{43}
\expandafter\def\csname genSys@Docling (formula)@headline\endcsname{66.3}
\expandafter\def\csname genSys@Docling (formula)@rankA\endcsname{44}
\expandafter\def\csname genSys@Docling (formula)@rankB\endcsname{45}
\expandafter\def\csname genSys@Docling (formula)@rankC\endcsname{47}
\expandafter\def\csname genSys@Docling (formula)@rankD\endcsname{43}
\expandafter\def\csname genSys@Docling (formula)@rankE\endcsname{43}
\expandafter\def\csname genSys@Docling (formula)@rankF\endcsname{45}
\expandafter\def\csname genSys@Docling@headline\endcsname{65.8}
\expandafter\def\csname genSys@Docling@rankA\endcsname{45}
\expandafter\def\csname genSys@Docling@rankB\endcsname{46}
\expandafter\def\csname genSys@Docling@rankC\endcsname{48}
\expandafter\def\csname genSys@Docling@rankD\endcsname{42}
\expandafter\def\csname genSys@Docling@rankE\endcsname{45}
\expandafter\def\csname genSys@Docling@rankF\endcsname{46}
\expandafter\def\csname genSys@HunyuanOCR-1.5@headline\endcsname{64.4}
\expandafter\def\csname genSys@HunyuanOCR-1.5@rankA\endcsname{46}
\expandafter\def\csname genSys@HunyuanOCR-1.5@rankB\endcsname{44}
\expandafter\def\csname genSys@HunyuanOCR-1.5@rankC\endcsname{44}
\expandafter\def\csname genSys@HunyuanOCR-1.5@rankD\endcsname{46}
\expandafter\def\csname genSys@HunyuanOCR-1.5@rankE\endcsname{46}
\expandafter\def\csname genSys@HunyuanOCR-1.5@rankF\endcsname{44}
\expandafter\def\csname genSys@DeepSeek-OCR-2@headline\endcsname{62.2}
\expandafter\def\csname genSys@DeepSeek-OCR-2@rankA\endcsname{47}
\expandafter\def\csname genSys@DeepSeek-OCR-2@rankB\endcsname{48}
\expandafter\def\csname genSys@DeepSeek-OCR-2@rankC\endcsname{46}
\expandafter\def\csname genSys@DeepSeek-OCR-2@rankD\endcsname{47}
\expandafter\def\csname genSys@DeepSeek-OCR-2@rankE\endcsname{47}
\expandafter\def\csname genSys@DeepSeek-OCR-2@rankF\endcsname{47}
\expandafter\def\csname genSys@LiteParse (ocria-nano)@headline\endcsname{59.7}
\expandafter\def\csname genSys@LiteParse (ocria-nano)@rankA\endcsname{48}
\expandafter\def\csname genSys@LiteParse (ocria-nano)@rankB\endcsname{47}
\expandafter\def\csname genSys@LiteParse (ocria-nano)@rankC\endcsname{45}
\expandafter\def\csname genSys@LiteParse (ocria-nano)@rankD\endcsname{48}
\expandafter\def\csname genSys@LiteParse (ocria-nano)@rankE\endcsname{48}
\expandafter\def\csname genSys@LiteParse (ocria-nano)@rankF\endcsname{48}
\expandafter\def\csname genSys@PyMuPDF4LLM (OCR)@headline\endcsname{48.2}
\expandafter\def\csname genSys@PyMuPDF4LLM (OCR)@rankA\endcsname{49}
\expandafter\def\csname genSys@PyMuPDF4LLM (OCR)@rankB\endcsname{50}
\expandafter\def\csname genSys@PyMuPDF4LLM (OCR)@rankC\endcsname{50}
\expandafter\def\csname genSys@PyMuPDF4LLM (OCR)@rankD\endcsname{49}
\expandafter\def\csname genSys@PyMuPDF4LLM (OCR)@rankE\endcsname{50}
\expandafter\def\csname genSys@PyMuPDF4LLM (OCR)@rankF\endcsname{50}
\expandafter\def\csname genSys@PP-StructureV3@headline\endcsname{47.4}
\expandafter\def\csname genSys@PP-StructureV3@rankA\endcsname{50}
\expandafter\def\csname genSys@PP-StructureV3@rankB\endcsname{49}
\expandafter\def\csname genSys@PP-StructureV3@rankC\endcsname{49}
\expandafter\def\csname genSys@PP-StructureV3@rankD\endcsname{50}
\expandafter\def\csname genSys@PP-StructureV3@rankE\endcsname{49}
\expandafter\def\csname genSys@PP-StructureV3@rankF\endcsname{49}
\expandafter\def\csname genSys@PyMuPDF4LLM@headline\endcsname{40.5}
\expandafter\def\csname genSys@PyMuPDF4LLM@rankA\endcsname{51}
\expandafter\def\csname genSys@PyMuPDF4LLM@rankB\endcsname{52}
\expandafter\def\csname genSys@PyMuPDF4LLM@rankC\endcsname{51}
\expandafter\def\csname genSys@PyMuPDF4LLM@rankD\endcsname{51}
\expandafter\def\csname genSys@PyMuPDF4LLM@rankE\endcsname{51}
\expandafter\def\csname genSys@PyMuPDF4LLM@rankF\endcsname{52}
\expandafter\def\csname genSys@LiteParse (Tesseract)@headline\endcsname{36.6}
\expandafter\def\csname genSys@LiteParse (Tesseract)@rankA\endcsname{52}
\expandafter\def\csname genSys@LiteParse (Tesseract)@rankB\endcsname{51}
\expandafter\def\csname genSys@LiteParse (Tesseract)@rankC\endcsname{52}
\expandafter\def\csname genSys@LiteParse (Tesseract)@rankD\endcsname{52}
\expandafter\def\csname genSys@LiteParse (Tesseract)@rankE\endcsname{52}
\expandafter\def\csname genSys@LiteParse (Tesseract)@rankF\endcsname{51}
\expandafter\def\csname genSys@LiteParse@headline\endcsname{30.8}
\expandafter\def\csname genSys@LiteParse@rankA\endcsname{53}
\expandafter\def\csname genSys@LiteParse@rankB\endcsname{53}
\expandafter\def\csname genSys@LiteParse@rankC\endcsname{53}
\expandafter\def\csname genSys@LiteParse@rankD\endcsname{53}
\expandafter\def\csname genSys@LiteParse@rankE\endcsname{53}
\expandafter\def\csname genSys@LiteParse@rankF\endcsname{53}
\expandafter\def\csname genSys@OpenDataLoader@headline\endcsname{26.5}
\expandafter\def\csname genSys@OpenDataLoader@rankA\endcsname{54}
\expandafter\def\csname genSys@OpenDataLoader@rankB\endcsname{54}
\expandafter\def\csname genSys@OpenDataLoader@rankC\endcsname{54}
\expandafter\def\csname genSys@OpenDataLoader@rankD\endcsname{54}
\expandafter\def\csname genSys@OpenDataLoader@rankE\endcsname{54}
\expandafter\def\csname genSys@OpenDataLoader@rankF\endcsname{54}
\newcommand{\genValMathShift}{$-$0.04}
\newcommand{\genValMathLo}{$-$0.13}
\newcommand{\genValMathHi}{0.00}
\newcommand{\genValNfkcDown}{5.0}
\newcommand{\genValNfkcUp}{0}
\newcommand{\genValSystems}{2}
\newcommand{\genValPages}{399}
\newcommand{\genValShiftMax}{0.04}
\newcommand{\genValShiftMean}{0.01}
\newcommand{\genValCIMax}{0.09}
\newcommand{\genValNedRawMax}{23.3}
\newcommand{\genValNedWsMax}{0.5}
\newcommand{\genValCtrlMax}{0.13}

\newcommand{\genValDigitDrop}{11.6}
\newcommand{\genValDigitNed}{0.4}

\newcommand{\genNoOutputSys}{Gemini 4 Neon}
\newcommand{\genNoOutputPct}{65}
\newcommand{\genParamFrontier}{Indra OCR ($\sim$17M, 68.3); Nemotron 3.5 Parse (0.63B, 70.6); Surya OCR 2 (0.67B, 79.8); Surya OCR 2.5 (0.69B, 82.5); PaddleOCR-VL-1.8 (0.96B, 83.2); dots.mocr (3.0B, 83.3); chandra-ocr-2 (4.5B, 85.6)}

%% file: tables/gen-final/analysis_macros.tex
\newcommand{\anStarFlashShift}{$-$4.8}

\newcommand{\anStarSonnetShift}{$-$3.0}

\newcommand{\anStarOpusShift}{$-$1.9}

\newcommand{\anStarOtherShiftMin}{$-$4.9}
\newcommand{\anStarOtherShiftMax}{$-$0.1}
\newcommand{\anDlShiftMin}{$-$2.9}
\newcommand{\anDlShiftMax}{$-$1.0}
\newcommand{\anDlBestRankClean}{1}
\newcommand{\anNDl}{8}

%% file: tables/gen-final/benchtrust_agree_macros.tex
\newcommand{\genAgreeMean}{58\%}
\newcommand{\genAgreeBench}{12}

\newcommand{\genAgreeModels}{7}
\newcommand{\genAgreeModelPairs}{21}
\newcommand{\genAgreeTops}{5}

%% file: tables/gen-final/benchtrust_plane_macros.tex
\newcommand{\genPlaneBench}{11}

%% file: release.tex
\newcommand{\scorerName}{1.13.2}

\newcommand{\vTwoName}{\OPB{} v1.1}
\providecommand{\invType}{\code{no\_invented\_text}}

%% file: sections/body/abstract.tex
Public document-parsing benchmarks disagree: two of them order a pair of parsers the same way \genAgreeMean{} of the time on average, and they differ in how they score outputs. Edit distance can charge more for rewriting a correct table from HTML to Markdown than for a wrong price, model judges change between versions, and reference answers contain errors as large as the gaps between systems.
We treat the scorer as a measuring instrument whose behavior should be specified and tested.
\opb{} (\vTwoName{}) grades parsers with \nTests{} pass/fail tests on \nPages{} pages in \nLangs{} languages, across text, tables and layout; each test checks one claim under a declared matching rule and records where its answer came from.
The scorer contains no model: content that renders alike reads alike, and numbers are never edited. Metamorphic relations, checked on generated inputs and on a sample of the released tests, cover rewrites the scorer must ignore and errors it must catch.
Among the \genNHeadlineSystems{} systems with a headline score, \genTierAdjSigHolm{} of \genTierAdjTotal{} gaps between adjacent systems are statistically resolved (Holm-corrected).

%% file: sections/body/intro.tex
\section{Introduction}
\label{sec:intro}

\begin{figure}[t]
\centering
\includegraphics[width=\linewidth]{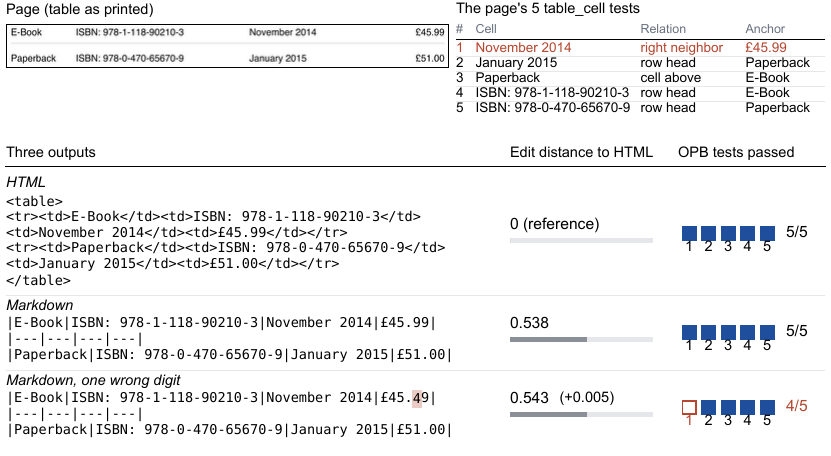}
\caption{Same table, three outputs. A two-row price table from an \OPB{} page, written as HTML, as Markdown, and as Markdown with one wrong price (\pounds45.49 for \pounds45.99). Normalized character edit distance between the raw strings and the HTML output charges the change of format 0.538 and the wrong price a further 0.005. \OPB's five \code{table\_cell} tests on the page pass both correct outputs and fail exactly the test that checks that price.}
\label{fig:teaser}
\end{figure}

\begin{figure}[t]
\centering
\begin{minipage}[c]{0.58\linewidth}\centering\includegraphics[width=\linewidth]{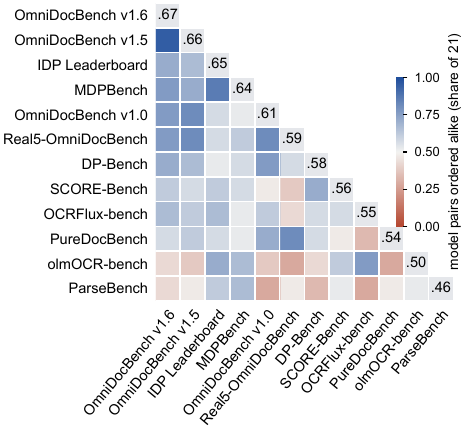}\end{minipage}\hfill
\begin{minipage}[c]{0.38\linewidth}
\caption{Pairwise rank agreement between \genAgreeBench{} public parsing benchmarks: the share of the \genAgreeModelPairs{} pairs of \nword{\genAgreeModels} open models that two benchmarks order the same way by headline score (0.5 is chance). The diagonal gives each benchmark's mean agreement with the others, by which the rows are sorted. The benchmarks use different documents, so the figure describes disagreement, not its cause. Data from \citet{datalab2026trust}.}
\label{fig:agreement}
\end{minipage}
\end{figure}

Document parsers turn PDFs and scans into the text, tables and structure that retrieval, extraction and model training depend on. Practitioners choose a parser by reading leaderboards, and the leaderboards disagree. When \nword{\genAgreeModels} open models are run through \genAgreeBench{} public parsing benchmarks, \nword{\genAgreeTops} different models come first on at least one, and two benchmarks order a pair of models the same way \genAgreeMean{} of the time on average (\cref{fig:agreement}) \citep{datalab2026trust}.

The benchmarks also differ in how they score, and three problems recur.
(i)~\emph{Convention}: edit distance to a single reference cannot distinguish a different rendering from a different reading (\cref{fig:teaser}); the tree-edit-distance metric TEDS scores a table whose two year headers are swapped at 0.999 \citep{zhang2026parsebench}.
(ii)~\emph{Judgment}: model judges show position and self-preference biases, and change when their vendor updates them \citep{wang2024fair,panickssery2024selfpref,chen2023chatgptdrift}.
(iii)~\emph{Ground truth}: an audit of OmniDocBench v1.5 confirmed errors in 12.08\% of its 21{,}353 scored blocks \citep{li2026puredocbench}, and an audit of 59 olmOCR-bench failures attributed 31\% to annotation errors and a further 22\% to ambiguity \citep{rigal2026frbench}.

Unit tests, introduced to document parsing by olmOCR-bench \citep{poznanski2025olmocr}, ask one yes-or-no question about a page and check it with code, as code benchmarks such as HumanEval replaced string overlap with tests that run the generated code \citep{chen2021codex}.
They remove the judge and separate two requirements a single similarity score trades off: sensitivity to content errors (a wrong digit must fail) and tolerance of equivalent renderings (HTML and Markdown tables hold the same content). Meeting both depends on three things a test seldom declares: which claim it checks, what it treats as equivalent, and where its answer came from.

We treat a benchmark's scorer as a measuring instrument whose invariances and sensitivities should be specified and tested. Such an instrument is intrinsic: its tests check conditions that downstream extraction and retrieval depend on (a price, a cell under its headers, the order of two passages). It complements extrinsic evaluation, which measures the gain on one task through one pipeline, and model judges, which adapt to one collection and its criteria (\cref{sec:conclusion}). It applies to content that code can check. We make four contributions.
\begin{itemize}
\item A specification of unit-test scoring in which four components (reader, match level, edit model and test types) define every verdict and no model grades (\cref{sec:scoring}).
\item \OPB, a benchmark of \nTests{} tests on \nPages{} pages in \nLangs{} languages, with a recorded derivation for every answer and content tags (\cref{sec:data}).
\item Tests of the scorer: metamorphic relations for invariance and sensitivity, and a probe study of format invariance and error sensitivity of the headline (\cref{sec:instrument}).
\item Results for \nSystems{} systems, reported with their uncertainty and their dependence on family weights (\cref{sec:results}).
\end{itemize}
The authors work at Datalab, whose systems appear on the leaderboard; \cref{sec:disclosure} states this conflict and what is released to check it.

%% file: sections/body/benchmark.tex
\section{\opb}
\label{sec:opb}

\subsection{Scoring}
\label{sec:scoring}

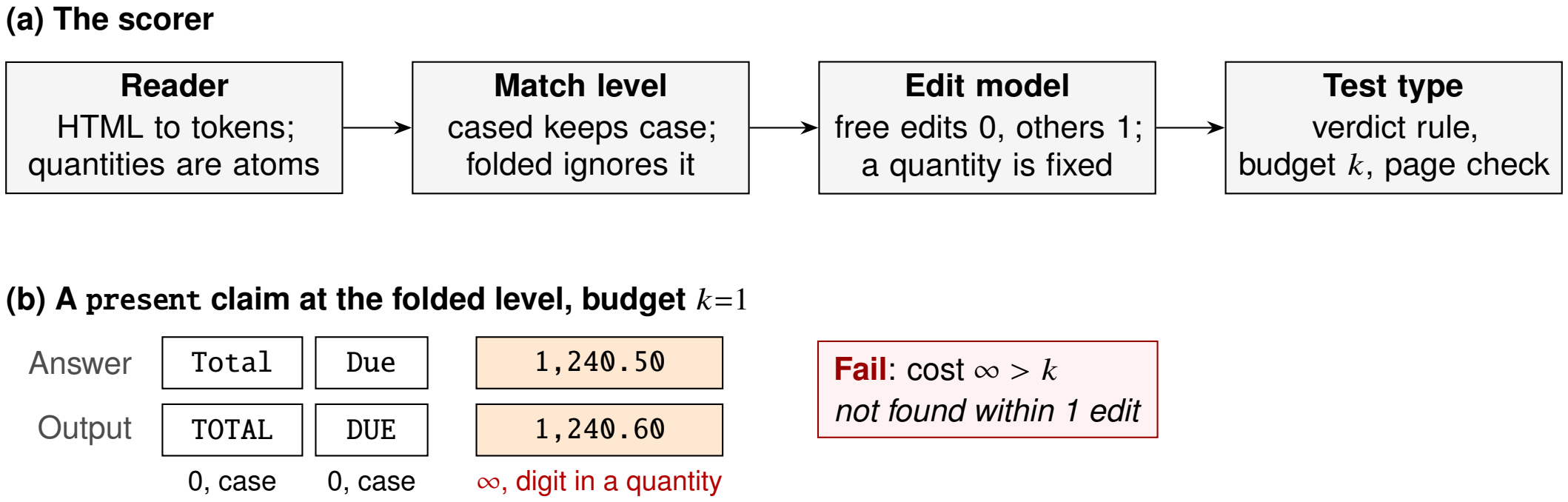
\begin{figure}[t]
\centering
\input{figures/fig_scoring}
\caption{(a) The four components of the scorer. (b) An example verdict. The reader treats \code{1,240.60} as one quantity, so the changed digit is not allowed at any budget; the difference in letter case costs zero edits at the folded level.}
\label{fig:scoring}
\end{figure}

For each page, a system returns an HTML document (a Markdown output is converted to HTML before it is graded) and, optionally, a list of labeled layout blocks.
Each test states a claim about the page, such as the presence of the string \code{Total Due 1,240.50}, and the scorer returns \pass{} or \fail{} for that claim.
The scorer computes most text claims with four components (\cref{fig:scoring}); the other test types read their objects directly (\cref{tab:schema}).
A \code{layout\_kind} test scores the label of the block holding a line: the smallest block that covers at least half of the line's box. Only that label is scored, so a block per line and a block per paragraph score alike.

The \emph{reader} turns the HTML into tokens and reads a number together with its sign, currency or glued unit as one quantity. A claim is compared at one of two \emph{match levels}: cased keeps letter case, and folded ignores it. The \emph{edit model} charges nothing for a difference the level ignores and one edit for any other change, while quantities, dates and the digits of identifiers are protected at every budget. A claim passes when its cheapest match costs at most its budget $k$. The \emph{test type} sets the verdict rule: \code{present} needs at least one match, \code{absent} none, \code{repeat} exactly $n$, and \code{order} two matches in sequence. \Cref{tab:schema} defines every test type, and \cref{app:spec} specifies each component.

\paragraph{Design.} Every output is read once, by one parser and one set of rules, and every test type judges that one reading; a text answer is read by the same rules, independent of the claim. Content that renders alike reads alike in HTML, Unicode or LaTeX, and a claim asks whether text is written on the page, not what it denotes. Content is therefore scored as printed: how a character is drawn is free, which character is written is not, and a number keeps the page's format (\cref{tab:rules}; \cref{app:boundary} gives cases near the boundary of a rule). Every rule gives the same verdict in every script and numeral system, and a looser match level or a larger budget never loses a match. ParseBench-2 \citep{doulcet2026parsebench2} takes the opposite position: writing \code{1,250} as \code{1250} costs nothing there.

\begin{table}[t]
\centering
\small
\begin{tabularx}{\linewidth}{@{}>{\raggedright\arraybackslash}p{0.34\linewidth} X@{}}
\toprule
Difference & Examples \\
\midrule
\multicolumn{2}{@{}l}{\emph{Free (zero edits)}} \\
\addlinespace[1pt]
How a character is drawn & a ligature and its letters; \texttrademark{} and \code{TM}; a hyphen and an en dash in prose \\
How a value is notated & \code{1/2}, \textonehalf{} and $\frac{1}{2}$; \code{10\^{}2}, \code{10\textsuperscript{2}} and \code{10<sup>2</sup>} \\
Case of a word & \code{Total} and \code{TOTAL}, unless the test claims case \\
An output-only mark & a footnote mark or a struck run, for a positive claim: \code{Smith} and \code{Smith<sup>1</sup>} \\
\addlinespace[3pt]
\multicolumn{2}{@{}l}{\emph{Never free}} \\
\addlinespace[1pt]
Another character & \emph{\'e} and \emph{e}; $\kappa$ and \code{k}; \textcircled{1} and \code{1}; digits of two scripts \\
Spelling of a number & \code{1,000} and \code{1000}; \code{.5} and \code{0.5}; \code{0.50} and \code{0.5}; \code{+5} and \code{5} \\
Case of a glued unit & \code{1M} and \code{1m} \\
\bottomrule
\end{tabularx}
\caption{What a claim treats as equal. Differences in the first group cost no edits; those in the second always cost, because the page prints them.}
\label{tab:rules}
\end{table}

On clean print, in mathematics and for short claims, no edit is allowed: the text must match exactly at the claim's match level. On handwritten, degraded or rotated pages a few edits are allowed, more for longer claims (\cref{app:tolerance}). A test that checks letter case allows no edit. A bare negative claim, such as \code{absent}, passes an empty output. The rules fail some outputs a reader might accept, such as a word split by a space (\code{con tains}) or a footnote number printed after a number, which reads as an exponent.

Tests pass or fail, with no partial credit, in three families: text (\nTextFam{} tests), tables (\dsTablesFam) and layout (\dsLayoutFam). The headline is the mean of the three pass rates. It measures tested claims rather than whole-page transcription: invented text is penalized only where a test checks for it, on blank pages and fields, at table ends, in repeated passages and in runs of text the page does not support (\cref{app:tests}). A fourth family, \code{format} (\dsFormatFam{} tests), is released outside the headline. A page a system does not return fails all its tests.

\subsection{Pages and answers}\label{sec:data}

\begin{figure}[t]
\centering
\includegraphics[width=\linewidth]{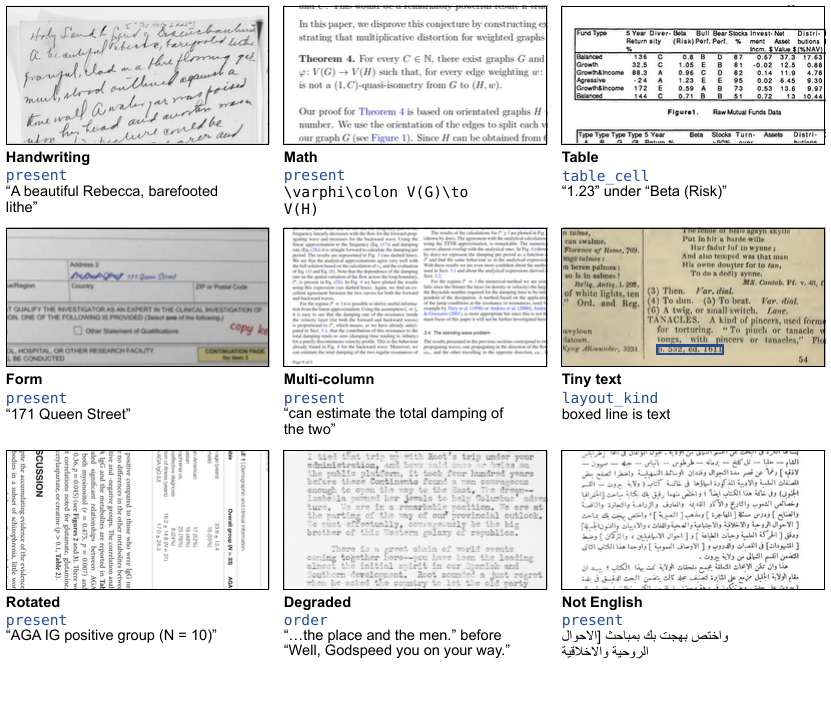}
\caption{Nine pages, one per slice, each with one of its released tests. The box on the tiny-text page is the \code{layout\_kind} target region stored in the test.}
\label{fig:mosaic}
\end{figure}

\begin{figure}[t]
\centering
\includegraphics[width=0.86\linewidth]{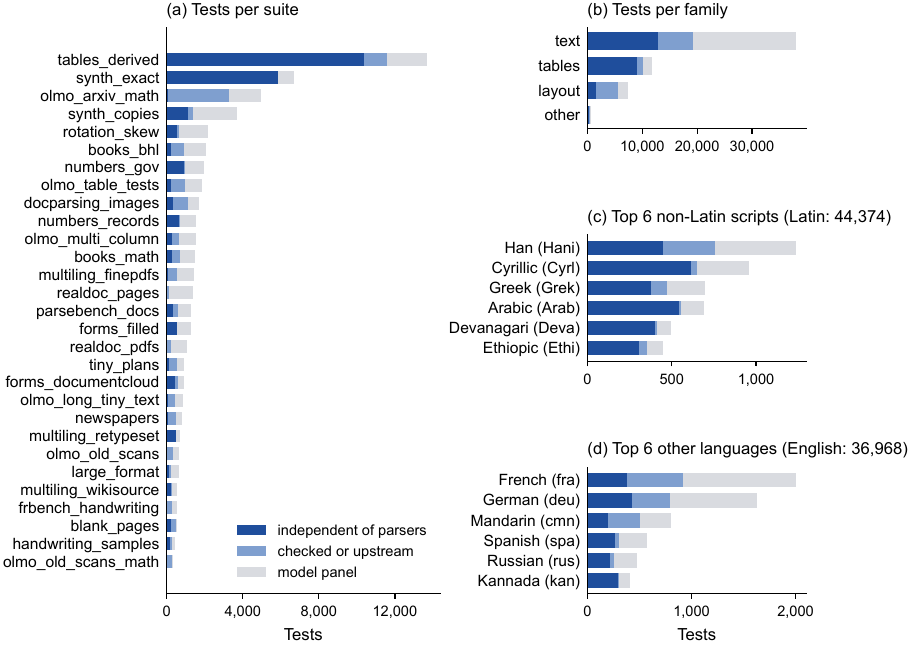}
\caption{The \dsTests{} released tests by suite, family, script and language. Color gives the derivation group of the answer (\cref{tab:derivations-full}). Panel (b) shows the \code{format} family, which is outside the headline, as other.}
\label{fig:composition}
\end{figure}

\OPB{} has \nPages{} pages cut from \nDocs{} documents in \nSuites{} suites (\cref{fig:composition}). It extends olmOCR-bench, whose reviewed tests it reuses, with forms, handwriting, rotated and degraded scans, dense scientific tables and \nLangs{} languages (\cref{fig:mosaic}). Every page's source and license are recorded (\cref{app:construction}).

Every test records where its answer came from (\cref{tab:derivations-full}), ranked by independence from any parser: a publisher's XML, a PDF's text layer, or an authored page or completed form first, then a person's check or agreement between extractors, and last a panel of models, kept only where the models agree. Of all answers, \dsDerGroupPctIndep\% are independent of any parser and \dsDerGroupPctModel\% come from models. The ranking is of independence, not accuracy: a text layer can itself be wrong.

Gemini 3.8 Flash, Claude Sonnet 5.5 and Claude Opus 5.5 helped create or verify tests and are marked on the leaderboard. Scored only on the tests no model could have built or labeled, rather than on all tests, their mean text and table scores change by \anStarFlashShift, \anStarSonnetShift{} and \anStarOpusShift{} points, against \anStarOtherShiftMin{} to \anStarOtherShiftMax{} for the other systems; the \anNDl{} Datalab systems with a headline change by \anDlShiftMin{} to \anDlShiftMax{} points, and the best ranks \ord{\anDlBestRankClean} (\cref{tab:clean}).
Content tags (handwriting, table, rotated, script, language) never affect a verdict and let a reader score the pages that resemble their own.

%% file: figures/fig_scoring.tex
\begin{tikzpicture}[
  font=\sffamily\footnotesize,
  comp/.style={draw=black, fill=black!4, align=center, inner sep=3pt,
               text width=0.2\linewidth, minimum height=1.15cm, anchor=west},
  arr/.style={-{Stealth[length=1.6mm]}, black, thin},
  tok/.style={draw=black, inner sep=2pt, minimum height=4.6mm, font=\footnotesize\ttfamily, anchor=west},
  qty/.style={tok, fill=orange!18},
  rowlab/.style={anchor=east, font=\sffamily\footnotesize, text=black!70},
  cost/.style={font=\sffamily\scriptsize, anchor=north},
  lab/.style={anchor=west, font=\sffamily\footnotesize\bfseries, inner sep=0pt},
]
\node[lab] at (0,0.95) {(a) The scorer};
\def\sp{0.26\linewidth}
\node[comp] (r) at (0,0)        {\textbf{Reader}\\[1pt] HTML to tokens;\\ quantities are atoms};
\node[comp] (l) at (\sp,0)      {\textbf{Match level}\\[1pt] cased keeps case;\\ folded ignores it};
\node[comp] (e) at (2*\sp,0)    {\textbf{Edit model}\\[1pt] free edits 0, others 1;\\ a quantity is fixed};
\node[comp] (c) at (3*\sp,0)    {\textbf{Test type}\\[1pt] verdict rule,\\ budget $k$, page check};
\draw[arr] (r.east) -- (l.west);
\draw[arr] (l.east) -- (e.west);
\draw[arr] (e.east) -- (c.west);
\begin{scope}[yshift=-1.55cm]
\node[lab] at (0,0) {(b) A \texttt{present} claim at the folded level, budget $k{=}1$};
\def\xa{0.1\linewidth}
\node[rowlab] at (\xa-4pt,-0.55) {Answer};
\node[tok, minimum width=1.25cm] (g1) at (\xa,-0.55) {Total};
\node[tok, minimum width=1.0cm, right=3pt of g1] (g2) {Due};
\node[qty, minimum width=2.2cm, right=12pt of g2] (g3) {1,240.50};
\node[rowlab] at (\xa-4pt,-1.15) {Output};
\node[tok, minimum width=1.25cm] (o1) at (\xa,-1.15) {TOTAL};
\node[tok, minimum width=1.0cm, right=3pt of o1] (o2) {DUE};
\node[qty, minimum width=2.2cm, right=12pt of o2] (o3) {1,240.60};
\node[cost] at (o1.south) {0, case};
\node[cost] at (o2.south) {0, case};
\node[cost, text=red!70!black] at (o3.south) {$\infty$, digit in a quantity};
\node[draw=red!60!black, fill=red!5, align=left, inner sep=4pt, anchor=west]
  at ([xshift=0.06\linewidth]o3.east |- g3.south) {\textbf{\textcolor{red!60!black}{Fail}}: cost $\infty > k$\\[1pt] \textit{not found within 1 edit}};
\end{scope}
\end{tikzpicture}

%% file: sections/body/instrument.tex
\section{Testing the Scorer}
\label{sec:instrument}

For a test $t$ and an output $o$ that passes it, the scorer should satisfy
\begin{equation}
\begin{aligned}
t(g(o)) &= t(o) &&\text{for every content-preserving } g,\\
t(h(o)) &= \fail &&\text{for every effective corruption } h,
\end{aligned}
\label{eq:invsens}
\end{equation}
where $g$ changes only what the claim's match level ignores and $h$ moves every match beyond the budget. A scorer that passed every output would meet the first condition and never the second, so both are tested, on finite sets of cases.

The release tests both. Each property of \cref{sec:scoring} is enforced by tests, some exhaustive over short strings (\cref{app:laws}); every positive text and table test passes its own answer written as the output; and grading a page has a bounded cost on any output (\cref{app:verification}). Metamorphic relations state how a system's output should change, or stay the same, when its input is transformed; here they check that a content-preserving rewrite keeps every verdict and that a corruption flips it (\cref{tab:relations}); some restate perturbations of ParseBench-2 \citep{doulcet2026parsebench2}, and the suite runs on generated inputs and, for the relations that apply to real pages, on a seeded sample of the released tests. A failed relation refutes the scorer or the relation; one that holds is evidence, not proof.

\begin{table}[t]
\centering
\footnotesize
\setlength{\tabcolsep}{3pt}
\begin{minipage}[t]{0.485\linewidth}\begin{tabularx}{\linewidth}[t]{@{}>{\raggedright\arraybackslash}X l@{}}
\toprule
\emph{Keep every verdict} & Applies to \\
\midrule
A space as any run of white space; an accent composed or combining & text claims \\
A table as HTML or as Markdown converted to HTML & \code{table\_cell} \\
The answer wrapped in inline markup (\code{<b>}, \code{<span>}, \ldots) & text claims \\
One equation in its written variants (delimiters, braces, fractions) & LaTeX claims \\
All layout boxes scaled or shifted together & \code{layout\_kind} \\
\bottomrule
\end{tabularx}\end{minipage}\hfill
\begin{minipage}[t]{0.485\linewidth}\begin{tabularx}{\linewidth}[t]{@{}>{\raggedright\arraybackslash}X l@{}}
\toprule
\emph{Flip the verdict} & Applies to \\
\midrule
A claim that needs $j$ edits, at budget $j{-}1$ & text claims \\
Two spans swapped & \code{order} \\
$n \pm 1$ copies of the answer & \code{repeat} \\
Body columns swapped under fixed headings & \code{table\_cell} \\
A digit or separator changed, or a digit glued on & number claims \\
A near-miss equation (\code{x\^{}3} for \code{x\^{}2}, \code{0.5} for \code{0.05}) & LaTeX claims \\
\bottomrule
\end{tabularx}\end{minipage}
\caption{Example metamorphic relations.}
\label{tab:relations}
\end{table}

\begin{figure}[t]
\centering
{\small (a)}\par\includegraphics[width=\linewidth]{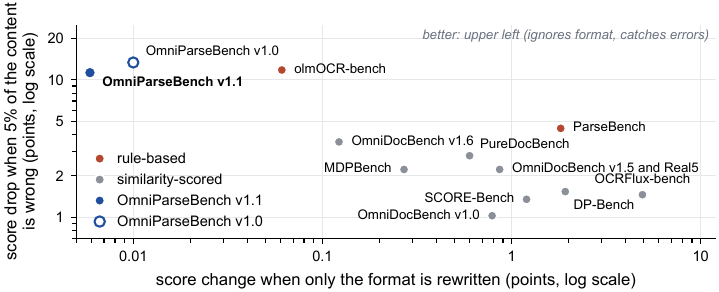}\par\vspace{2pt}
{\small (b)}\par\includegraphics[width=\linewidth]{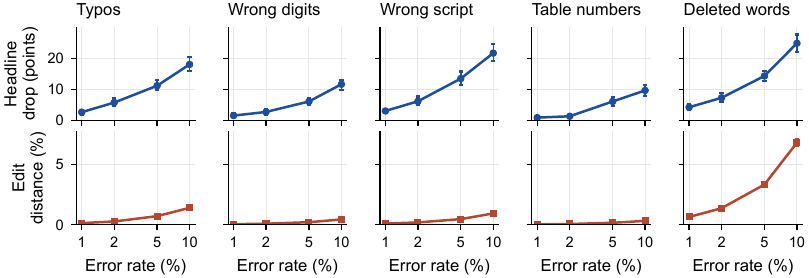}
\caption{Validity probes. (a) One point per benchmark, measuring two things: how far its score moves when an output is only reformatted (x, mean over ten rewrites that keep the content), and how far it drops when 5\% of the content is made wrong (y: digits, typos, confusable script, deleted words). A good scorer sits upper left: it ignores format and catches errors. The hollow point is the earlier release, \OPB{} v1.0; it and the other benchmarks are as measured by \citet{datalab2026trust}; Real5-OmniDocBench coincides with OmniDocBench v1.5. (b) \OPB's headline drop and edit distance against the rate of injected errors, on \genValPages{} pages and \nword{\genValSystems} open systems; layout has no probe. Definitions and per-benchmark values: \cref{app:probes}.}
\label{fig:validity}
\end{figure}

\paragraph{Validity probes.}
A scorer of content should ignore a change of format and respond to a change of content. \Cref{fig:validity}(a) places \OPB{} among \genPlaneBench{} other public benchmarks under the same format-only rewrites and injected errors \citep{datalab2026trust}. For \OPB, \nword{\genValSystems} open systems are graded on \genValPages{} pages before and after each probe (\cref{app:probes}). Ten format-only rewrites move the headline by \genValShiftMean{} points on average and by at most \genValShiftMax, every 95\% interval within $\pm\genValCIMax$. Injected errors lower it in proportion to their rate (\cref{fig:validity}b): digit errors at 10\% of positions cost \genValDigitDrop{} points, more than the widest leaderboard interval ($\pm\genTierHalfMax$), while the edit distance moves by \genValDigitNed\%.

%% file: sections/body/results.tex
\section{Results}
\label{sec:results}

With the scorer tested, we apply it to current parsers. We ran \genNSystems{} systems on all \relPagesNew{} pages and graded them on \genNTests{} headline tests \citep{datalab2026opbrepo}: commercial APIs at their documented settings, frontier LLMs with one short published prompt, and open models with their vendors' documented inference code and settings. No system gets a custom prompt, and adapters only change format; \cref{app:protocol} notes the exceptions.

\begin{figure}[t]
\centering
\includegraphics[width=\linewidth]{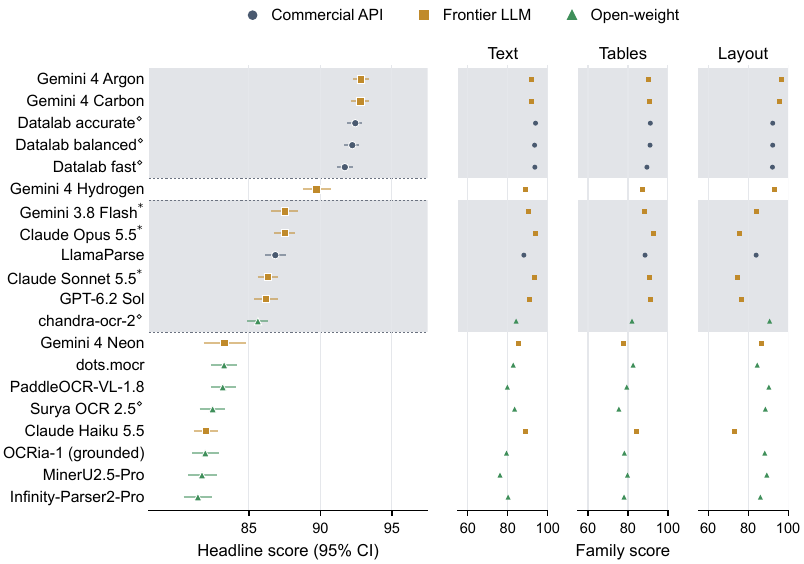}
\caption{Headline scores of the 20 highest-ranked of the \genNHeadlineSystems{} systems that return layout (all are listed in \cref{tab:leaderboard}), with 95\% document-bootstrap intervals (\genTierDraws{} shared draws), and family scores. Shading changes where an adjacent gap is resolved after Holm correction over all system pairs, not where plotted intervals stop overlapping. Bands chain: neighbors cannot be told apart, distant members can. $^\diamond$ Datalab system; $^*$ model that helped create or verify tests. OCRia-1 (grounded): OCRia-1 with vendor grounding and Docling Heron layout. The \genNNoHeadlineSystems{} systems without layout: \cref{app:results}.}
\label{fig:tiers}
\end{figure}

\Cref{fig:tiers} shows the 20 highest-ranked systems; \cref{tab:leaderboard} lists all \genNSystems{}, including those without layout output and hence without a headline.

\begin{figure}[tb]
\centering
\includegraphics[width=0.85\linewidth]{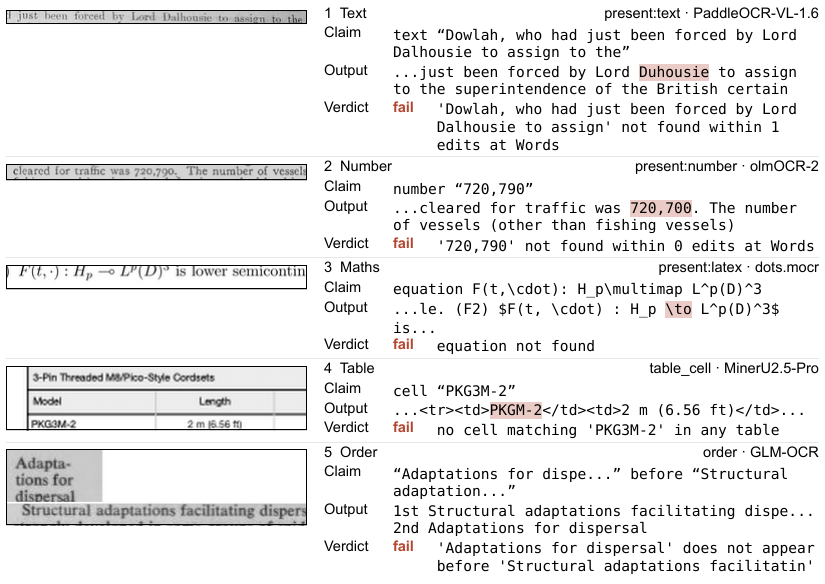}
\caption{Five released tests that an open-weight system fails, one for each kind of claim. Each row shows the tested region of the page, the test's claim, an excerpt of the system's output with the difference shaded, and the verdict and reason as the scorer reports them; its messages call the folded level \code{Words}.}
\label{fig:cases}
\end{figure}

\paragraph{Dependence on family weights.}
The ranking depends on how the families are weighted: against the official ranking, Kendall $\tau_b$ is $\genTauB$ when all tests are pooled and $\genTauC$ without layout (\cref{fig:weighting} in \cref{sec:weighting}). Equal thirds is a declared policy, not a validated weighting.
Layout and tables are weaker than text: on its own, layout separates \fpAdjSigLayout{} of \fpAdjTotal{} neighbors and tables \fpAdjSigTables{} (text \fpAdjSigText).

\paragraph{Failure modes and model scale.}
Text failures dominate every system group and a missing output is the largest category for some systems (\cref{fig:failures} in \cref{app:results}); among open-weight systems the headline rises with parameters only up to a small frontier (\cref{fig:params} in \cref{app:results}). \Cref{fig:cases} shows one failed test from each kind of claim: a printed name misread, a digit changed, one math symbol written as another, a character dropped from a table cell and a marginal heading read after its paragraph.

\paragraph{Uncertainty in the ranking.}
Tests on one page or document fail together, so \OPB's effective sample is far smaller than its test count. A bootstrap over documents gives 95\% headline intervals of $\pm\genTierHalfMin$ to $\pm\genTierHalfMax$ points. After a Holm correction over all system pairs, only \genTierAdjSigHolm{} of the \genTierAdjTotal{} adjacent gaps remain separated (\cref{fig:tiers,sec:tiers}).

\paragraph{Variation across slices.}
Tiny text is the hardest slice for \genSliceTinyHardest{} of the \genNHeadlineSystems{} headline systems and handwriting for \genSliceHandwritingHardest; on handwriting the best score is \genSliceHandwritingBest{} and the best open model reaches \genSliceHandwritingBestOpen{} (\cref{fig:slices} in \cref{app:slices}). A headline rank is therefore an imprecise guide to rank on a particular document collection \citep{oakdenrayner2020hidden}.

%% file: sections/body/related.tex
\section{Related Work}
\label{sec:related-short}

\paragraph{Parsing benchmarks.} Most academic parsing benchmarks score similarity to one reference: OmniDocBench and its variants with edit distance, TEDS and CDM \citep{ouyang2025omnidocbench,li2026puredocbench}, READoc over whole documents \citep{li2025readoc}, and broad suites that treat parsing as one track \citep{yang2025ccocr,fu2025ocrbenchv2}. Extrinsic evaluations score a parser through a downstream task, such as retrieval in OHRBench, which finds that edit distance does not rank parsers as retrieval accuracy does \citep{zhang2025ohrbench}, or question answering through a fixed LLM extractor in RealDocBench \citep{joshi2026realdocbench}.
olmOCR-bench introduced unit tests to document parsing \citep{poznanski2025olmocr}, and \OPB{} reuses its reviewed tests.
Vendors, the authors included, build most recent benchmarks. The closest to \OPB{} is ParseBench-2 \citep{doulcet2026parsebench2}: severity-aware, tolerant of benign changes of representation, and developed on 16{,}059 graded scenarios built from 330 perturbations, some of which \cref{sec:instrument} restates as relations. \OPB{} differs in granularity and provenance: each test checks one claim under a declared rule, each answer records how it was established, and the relations that test the scorer are released with it. Both ParseBench versions accept merged and split layout blocks but also score box geometry \citep{zhang2026parsebench,doulcet2026parsebench2}; an \OPB{} layout test scores only the label of the block holding a line.

\paragraph{Testing scorers.} Methodologically, \OPB{} is closest to metamorphic testing of scorers \citep{ludwick2026sane}, and draws on metamorphic and behavioral testing \citep{chen1998metamorphic,chen2018metamorphic,ribeiro2020checklist}, metric challenge sets \citep{amrhein2022aces,sai2021perturbation} and code benchmarks \citep{chen2021codex,liu2023evalplus}. \Cref{tab:benchmarks} compares how the main benchmarks establish and score answers, and \cref{app:related} extends this section.

\begin{table}[!ht]
\centering
\footnotesize
\begin{tabular}{@{}l l l c c@{}}
\toprule
Benchmark & GT & Metric & Judge & Prov. \\
\midrule
OmniDocBench v1.5 & M+H & NED, TEDS, CDM & no & no \\
READoc & D & edit-distance similarity & no & no \\
olmOCR-bench & M+H & binary unit tests & no & partial \\
ParseBench & M+H & five metrics, unweighted mean & no & no \\
ParseBench-2 & M+H & severity-capped recovery & no & -- \\
RealDocBench & M+H+S & QA via fixed LLM extractor & extractor & no \\
\midrule
\textbf{\OPB} & D+M+H+S & binary unit tests & no & per test \\
\bottomrule
\end{tabular}
\caption{How selected parsing benchmarks establish ground truth (H human, M model-assisted, D derived from source markup, S synthetic) and score outputs. Judge: a model in the scoring path. Prov.: each released item records how its answer was established (partial: a verification flag without the method; --: no per-item release found). The columns omit dimensions where other benchmarks go further than \OPB, such as charts, multi-page documents and graded severity.}
\label{tab:benchmarks}
\end{table}
\FloatBarrier

%% file: sections/body/conclusion.tex
\section{Conclusion and Discussion}
\label{sec:conclusion}

The meaning of a benchmark score depends on the specified behavior of its scorer and on how that behavior is tested.
\OPB{} applies this view: pass/fail claims compared under declared matching rules, answers with recorded provenance, and a model-free scorer tested for invariance and sensitivity with a finite set of relations. Parsing can be evaluated in three complementary ways. Extrinsic evaluation measures the gain in a downstream task such as extraction or retrieval; it answers the question a user asks, but it depends on the rest of the pipeline, and different tasks can rank the same parsers differently \citep{zhang2025ohrbench}. A model judge adapts to a collection and its criteria, at the cost of the instability reviewed in \cref{app:related}. \OPB{} is an intrinsic instrument: its content tests check conditions that downstream use depends on (a price, a cell under its headers, the order of two passages), and its matching rules accept renderings that carry the same content. These conditions are necessary for downstream success but not sufficient, and whether \OPB{} scores predict the gain on a given task is not measured here. The approaches combine: a judge can propose claims about a collection, and once confirmed they become tests of the kind \OPB{} releases. The method applies where correctness decomposes into claims that code can check; a caption or the readability of a layout requires model or human judgment.

Two implications reach beyond \OPB. First, a scorer can be specified and tested like any other program, and a benchmark that releases its scorer's properties and relations with its data lets a reader inspect what a score measures, not only reproduce it. Second, most gaps between adjacent systems lie within their uncertainty: among the \genNHeadlineSystems{} systems with a headline, only \genTierAdjSigHolm{} of \genTierAdjTotal{} adjacent gaps are resolved, and the ranking moves with the family weights ($\tau_b = \genTauB$ and $\genTauC$). A leaderboard should therefore report tiers and their dependence on the weights rather than a single first place. Multi-page structure, the content of charts and judgments of meaning remain outside this method; extending the specification to them is the natural next step.

\paragraph{Limitations and disclosure.}\label{sec:limitations-short}\label{sec:disclosure}
\OPB{} scores tested claims only: about \dsTestsPerPage{} tests per page leave most text untested. Layout and tables have less statistical support than text (\cref{sec:results}), English dominates, and every test is public, so systems can be tuned to it. Frontier LLMs receive page images with a long edge of 2{,}048\,px, while APIs and local parsers receive the PDF (\cref{app:protocol}). The authors work at Datalab, which built \OPB{}; \genNDatalabSystems{} Datalab systems appear on the leaderboard (marked $^\diamond$), and the scorer, tests and verdicts are released.

\paragraph{Availability.}
{\small Scorer (Apache 2.0): \url{https://github.com/datalab-to/omni_parse_bench}.\\
Data, verdicts and scripts: \url{https://huggingface.co/datasets/datalab-to/omni_parse_bench}.\par}

%% file: sections/app/construction.tex
\section{Dataset Construction}
\label{app:construction}
\label{sec:construction}

\subsection{Pages and sources}
\vTwoName{} has \nTests{} tests on \nPages{} single pages cut from \nDocs{} documents in \nSuites{} suites (\cref{tab:suites}). Of the pages, \nImagePages{} (\dsImagePagesPct\%) are images (scans, photographs and composed pages) and the rest are one-page PDFs. Each page is tested on its own, so structure that spans pages is out of scope. The released files carry a canary string and ask not to be used for training, and every result records the dataset revision it was graded against.

The sources cover what earlier benchmarks lack: forms, handwriting, degraded and rotated scans, tiny text, dense tables and non-Latin scripts. \OPB{} reuses pages or tests from five benchmarks \citep{poznanski2025olmocr,zhang2026parsebench,joshi2026realdocbench,somark2026docparsingbench,rigal2026frbench} and pages from the FinePDFs corpus \citep{penedo2025finepdfs}, credited per page: the tests of olmOCR-bench and fr-bench-pdf2md are converted to \OPB's format, and the other reused pages carry tests written for \OPB. The remaining pages come from public collections or are constructed from pages and text with a known answer. The repository records the source and license of every page.

\begin{table}[!ht]
\centering
\small
\begin{tabularx}{\linewidth}{@{}X l r r@{}}
\toprule
Source & Suites & Pages & Tests \\
\midrule
\addlinespace[2pt]
\multicolumn{4}{@{}l}{\emph{From existing benchmarks}} \\
\quad olmOCR-bench & \code{olmo\_*} (6 suites) & 974 & 10{,}248 \\
\quad RealDocBench & \code{realdoc\_*} (2 suites) & 276 & 2{,}457 \\
\quad ParseBench & \code{parsebench\_docs} & 130 & 1{,}299 \\
\quad DocParsingBench & \code{docparsing\_images} & 119 & 1{,}704 \\
\quad fr-bench-pdf2md & \code{frbench\_handwriting} & 29 & 526 \\
\addlinespace[2pt]
\multicolumn{4}{@{}l}{\emph{Collected from public sources}} \\
\quad PubMed Central articles (JATS XML) & \code{tables\_derived} & 526 & 13{,}683 \\
\quad Blank and near-blank pages & \code{blank\_pages} & 248 & 516 \\
\quad Biodiversity Heritage Library books & \code{books\_bhl} & 199 & 2{,}068 \\
\quad FinePDFs corpus & \code{multiling\_finepdfs} & 157 & 1{,}424 \\
\quad Government forms, DocumentCloud & \code{forms\_*} (2 suites) & 152 & 2{,}156 \\
\quad Mathematics books (Wikisource, Gutenberg) & \code{books\_math} & 150 & 1{,}510 \\
\quad Almanacs, numeric tables, records & \code{numbers\_records} & 150 & 1{,}554 \\
\quad Government statistical publications & \code{numbers\_gov} & 148 & 1{,}938 \\
\quad Engineering drawings and maps & \code{large\_format}, \code{tiny\_plans} & 100 & 1{,}548 \\
\quad Retypeset Wikipedia articles & \code{multiling\_retypeset} & 100 & 721 \\
\quad Wikisource transcriptions & \code{multiling\_wikisource} & 99 & 535 \\
\quad Library and archive manuscripts & \code{handwriting\_samples} & 50 & 426 \\
\quad Historical newspapers & \code{newspapers} & 30 & 786 \\
\addlinespace[2pt]
\multicolumn{4}{@{}l}{\emph{Constructed pages}} \\
\quad Rebuilt copies of other pages & \code{synth\_copies} & 491 & 3{,}709 \\
\quad Rotated and skewed copies & \code{rotation\_skew} & 218 & 2{,}192 \\
\quad Pages rendered from known text & \code{synth\_exact} & 186 & 6{,}697 \\
\bottomrule
\end{tabularx}
\caption{The suites of \vTwoName{} by origin. Pages sum to \nPages{} and tests to \nTests.}
\label{tab:suites}
\end{table}

\subsection{Derivations}
Every test records how its answer was established, from a closed vocabulary (\cref{tab:derivations-full}). Of the \nLayout{} \code{layout\_kind} tests, \dsLayoutKindModelPanel{} are labeled by a panel of models, with disagreements settled by a person; the rest come from human review, authored pages, text layers, extractor agreement and published transcriptions.

\begin{table}[!ht]
\centering
\small
\setlength{\tabcolsep}{4pt}
\begin{tabularx}{\linewidth}{@{}l r r X@{}}
\toprule
Derivation & Tests & \% & The answer comes from \\
\midrule
\multicolumn{2}{@{}l}{\emph{Independent of any parser}} & \emph{\dsDerGroupPctIndep} & \\
\quad \code{authored} & \dsDerAuthored & \dsDerPctAuthored & a page or a completed form the authors produced \\
\quad \code{publisher\_markup} & \dsDerPublisherMarkup & \dsDerPctPublisherMarkup & the publisher's JATS XML \\
\quad \code{text\_layer} & \dsDerTextLayer & \dsDerPctTextLayer & the PDF's own text layer \\
\quad \code{source\_transcription} & \dsDerSourceTranscription & \dsDerPctSourceTranscription & the source's own transcription \\
\quad \code{computed} & \dsDerComputed & \dsDerPctComputed & a function of values printed on the page, or a digital twin of the page, kept where it agrees with the print \\
\addlinespace[2pt]
\multicolumn{2}{@{}l}{\emph{Checked by people or other tools}} & \emph{\dsDerGroupPctReviewed} & \\
\quad \code{human\_review} & \dsDerHumanReview & \dsDerPctHumanReview & a person's recorded correction or confirmation \\
\quad \code{upstream\_olmocr} & \dsDerUpstreamOlmocr & \dsDerPctUpstreamOlmocr & the reviewed tests of olmOCR-bench \\
\quad \code{upstream\_frbench} & \dsDerUpstreamFrbench & \dsDerPctUpstreamFrbench & the tests of fr-bench-pdf2md \\
\quad \code{extractor\_agreement} & \dsDerExtractorAgreement & \dsDerPctExtractorAgreement & independent text extractors that agree on the line \\
\addlinespace[2pt]
\multicolumn{2}{@{}l}{\emph{From models}} & \emph{\dsDerGroupPctModel} & \\
\quad \code{model\_panel} & \dsDerModelPanel & \dsDerPctModelPanel & independent models that agree on what the page says \\
\quad \code{model\_review} & \dsDerModelReview & \dsDerPctModelReview & a vision model, blind to the test's reading, that corrects it \\
\bottomrule
\end{tabularx}
\caption{How the answers of the \nTests{} tests were established (the derivations present in the release), grouped from most to least independent of any parser, as in \cref{fig:composition}; \% is the share of all tests.}
\label{tab:derivations-full}
\end{table}

\subsection{Tags}
Every test carries content tags from closed vocabularies: structure (table, multi-column, math, form), rendering (handwriting, tiny, rotated, degraded), role (heading, list, header or footer, footnote, caption, figure, code), \code{typo} (the answer keeps a misspelling the page prints), script and language. Each page also carries at most one century tag (\code{c15} to \code{c21}) and one \code{geo} tag (an ISO 3166-1 alpha-2 code for the place of publication), which its tests inherit. Tags are decided from the page, never from a test or a system's output, and never affect a verdict. They define the hard slices of \cref{fig:slices}.
\FloatBarrier

%% file: sections/app/spec.tex
\section{Scoring Specification}
\label{app:spec}
\label{sec:framework}

This appendix states the rules of scorer \scorerName{}: the reader and its tokens (\cref{app:reader}), the match levels and edits (\cref{app:chain}), the claim schema and the test types (\cref{app:schema,app:tests}), the scorer's properties (\cref{app:laws}), representative verdicts (\cref{app:boundary}), and the heuristics and limits the rules declare (\cref{app:heuristics}). The rules are derived from one grammar and the properties of \cref{sec:scoring}.

\subsection{The reader and its tokens}
\label{app:reader}

An output is a pair: an HTML string (a Markdown output is converted to HTML by the harness's shared converter before it is stored, so a pipe table in stored HTML is text) and an optional list of layout blocks. Each part is \emph{missing} (the system does not produce it) or \emph{supplied}, possibly empty. \Cref{tab:tokens} lists the classes of the tokens the reader produces.

\paragraph{Visible text.} One HTML5 parser (the WHATWG algorithm, so malformed HTML has one reading) builds the tree. The reader drops \code{<script>}, \code{<style>}, \code{<template>}, \code{<noscript>}, \code{<head>}, \code{<title>}, comments, hidden inputs, and elements with the \code{hidden} attribute or an inline style that hides them, with everything inside. Image alt text is not page text; a figure contributes its caption. Stylesheets are not evaluated, so a class that hides text by CSS is read as visible, a declared limit (\cref{app:heuristics}). One lexer feeds both the text view and the format reader, which reads each mark from the characters of the fixed tokens, so the two hide and read exactly the same content.

\paragraph{Order of reading.} For each output: parse and apply the visibility rule, keeping markup on each character; scan quantities on the raw characters, with \code{<sup>}, \code{<sub>} and Unicode scripts still visible; fold typography outside quantities (\cref{app:fold}); tokenize the rest. The answer is read the same way, as plain text. Tokens are then fixed for that output: no later step splits or joins one, so a window edge at cased is a window edge at folded.

\begin{table}[!ht]
\centering
\footnotesize
\begin{tabularx}{\linewidth}{@{}l X l@{}}
\toprule
Class & What it is & Examples \\
\midrule
\textsf{Word} & a run of letters and the digits glued to them; an apostrophe between two letters stays inside, while a hyphen between two letters is a word edge, whatever their case (\code{toxic} is found in \code{non-toxic}); the digits of a word are exact. In Han, kana, Thai, Lao, Khmer, Myanmar and Tibetan each cluster is its own word; Hangul is a spaced script & \code{Total}, \code{self-aware}, \code{FY2023}, \code{A4} \\
\textsf{Qty} & a number with its sign, separators and exponent, together with an adjacent percent, per-mille or currency sign, character of an unspaced script, or run of one to three letters glued to it in any script, read as one token by the quantity scan; a date is one protected quantity & \code{-1,240.5}, \code{45\%}, \code{10kg}, \code{\$45}, \code{10\textsuperscript{5}}, \code{12/05/2021} \\
\textsf{Mark} & a footnote mark: a \code{<sup>} run of one to three digits or of \code{*}, \code{\textdagger}, \code{\textdaggerdbl}, \code{\S}, \code{\P}, or a bracketed number, not right after a digit; also one to \stMarkChars{} of those signs glued to the end of a word or number, but not between two operands (\code{5*3}). A positive claim passes if the page satisfies it with every raised run and bracketed number read as a mark, or as text & \code{Smith\textsuperscript{1}}, \code{[12]}, \code{Total\textdagger} \\
\textsf{Sym} & any other visible character & \code{:}, \code{(}, \textcircled{\scriptsize A} \\
\textsf{Space}, \textsf{Break} & the gap between two tokens on a line; the boundary between two lines or blocks & \\
\textsf{Wrap} & in the answer and the output: a hyphen, en dash, em dash or soft hyphen (not the minus sign) at a line end, followed by a letter of the same case and script & \code{self-}$\hookleftarrow$\code{aware} \\
\bottomrule
\end{tabularx}
\caption{Token classes. The class of a token determines which edits have zero cost, which cost one, and which are protected (\cref{tab:costs}).}
\label{tab:tokens}
\end{table}

\paragraph{Quantities.} A quantity is the longest match, left to right, of a grammar of sign, currency, digits, separators, exponent and suffix, ending at a token edge; its roles are protected (\cref{app:chain}). Equality is by spelling, never by value: \code{1,000} $\neq$ \code{1000}, \code{1,5} $\neq$ \code{1.5}, and no locale is guessed. A sign belongs to a number only in sign position (after a line start, a space, an opening bracket or an operator), so \code{-5} is not found in \code{x-5}. A run of one to three letters glued to a number, in any script, is part of the quantity and compared exactly, case included (\code{2.4kV} never equals \code{2.4kv}); the reader keeps no list of units or currency codes. A run spaced from its number is an ordinary word whose case folds (\code{775 nm} equals \code{775 nM}), and the blank before it is not free. A number joins a percent, per-mille or currency sign, including the CJK characters for yen, yuan and won, with or without a blank; any other blank before or after a number is an ordinary blank. A bare number in the answer is found only as a standalone quantity, never inside a number glued to letters. A raised run after a number is its exponent, an atom of its own: \code{10\^{}2}, \code{10\textsuperscript{2}} and \code{10<sup>2</sup>} agree; they differ from the plain \code{102} at cased (at folded, superscript digits fold to plain digits), and an exponent the output adds or changes fails at both levels. Dates are protected as written, a run of letters and digits is a word whose digits are exact, and a subscript digit after a letter is a protected part of its word (\code{CO\textsubscript{2}}). Han numerals are words; a digit followed by a Han magnitude sign is a quantity.

\paragraph{One reader.} Every test type reads through one parser, one fold, one table of character classes, one edit distance and one LaTeX reader (KaTeX, which renders both the math projection and the format marks of a math span); no test type keeps a tokenizer, fold or matcher of its own. The reader holds no dictionary: units, currency codes and ordinals are recognized by shape alone. Unicode 18.0.0 is the one source of character properties: \code{unicodedata2} 18.0.0, the tables of the \code{regex} package and a case-folding table generated from the Unicode data file, never the interpreter's own; KaTeX is pinned by version.

\paragraph{Projections.} Every argument of a test reads one projection: \emph{flat} (all lines in reading order, tables cell by cell; a window may cross spaces, breaks and the seam of two adjacent cells of one row, which reads as one blank, but never two rows nor a cell together with text outside the table), \emph{grid} (each table as a grid of cells with row and column spans; a \code{table\_cell} claim reads one cell), \emph{math} (math spans as KaTeX symbol sequences), \emph{marks} (flat text with the inline marks on each character), \emph{markup} (the element tree, for the structural table, figure and list tests) or \emph{blocks} (the layout list).

\subsection{Match levels and edits}
\label{app:chain}

A text claim is read at one of two match levels, cased $\sqsubseteq$ folded (named \code{Cased} and \code{Words} in the scorer's code and messages); the near-empty-page test counts the characters the reader holds and reads no level. The level determines which edits have zero cost; the answer and the output are read at the same level. A claim of capitalization reads cased, where a change of case costs one edit; the released tests give every such claim budget 0.
The distance is optimal string alignment over grapheme clusters, with the token classes known. A test matches when some window of the projection, starting and ending at token edges, is within the budget $k$ of the claim. A window takes in any number of free cells (blanks, breaks and optional runs such as raised marks); the work bound of the search is a resource limit, not a verdict rule. \Cref{tab:costs} gives the cost of each edit at each level.

\begin{table}[!ht]
\centering
\footnotesize
\begin{tabularx}{\linewidth}{@{}X c c@{}}
\toprule
Edit & cased & folded \\
\midrule
Typography: a look-alike dash, quote, space or ligature; a compatibility form; an invisible character & 0 & 0 \\
A wrapped line-end hyphen in the output & 0 & 0 \\
Case of a letter in a word & 1 & 0 \\
A letter inserted, deleted or substituted; two adjacent letters swapped & 1 & 1 \\
A footnote mark the output adds & 0 & 0 \\
A footnote mark in the answer, omitted or moved & $\infty$ & $\infty$ \\
A space of the answer between two letters or digits, omitted (\code{Total Due}, \code{TotalDue}) & 1 & 1 \\
A space beside punctuation, a bracket or a symbol, omitted or added (\code{M (SD)}, \code{M(SD)}) & 0 & 0 \\
A space the output adds between two letters or digits & 1 & 1 \\
A line break, deleted (it always matches a space in the answer) & 0 & 0 \\
A block break, deleted, between two letters or digits & 1 & 1 \\
A block break, deleted, elsewhere & 0 & 0 \\
One space between a number and a percent, per-mille or currency sign (CJK currency characters included) & 0 & 0 \\
A raised exponent printed flat on a letter or unit base (\code{x\textsuperscript{$-$1}}, \code{x-1}) & $\infty$ & 0 \\
A space the output places between two Hangul syllables, or between a Han, kana or Hangul character and a Latin letter or digit & 0 & 0 \\
Any change to a digit, sign, separator, unit, currency, percent, exponent on a number, date or code digit & $\infty$ & $\infty$ \\
A letter glued to or removed from a digit (\code{40}, \code{40a}) & $\infty$ & $\infty$ \\
\bottomrule
\end{tabularx}
\caption{The cost of an edit at each match level. $0$: no cost. $1$: one unit of the budget. $\infty$: never within budget. A space between two letters or digits is charged at both levels; the rows below state the exceptions.}
\label{tab:costs}
\end{table}

\paragraph{Costs are directional.} The edit model is not an equivalence relation. An output may omit what the answer does not assert and may add apparatus such as a footnote mark; it may not omit what the answer asserts, such as its own footnote number or a digit. A footnote mark in the answer must also keep its position: in one minimum-cost alignment of the two texts with marks set aside, the output's mark must lie in the same gap as the answer's mark, between the corresponding words. Hence \code{a b [1] c d} against \code{a b c [1] d} fails at every budget, whereas \code{alpha [1] beta} against \code{alpha gamma [1] beta} costs five edits, the letters of the inserted word.

\paragraph{Candidate readings.} Where a spelling has two readings, both are kept and a claim may match either; a second reading only adds ways to match. One exception is stated: when both sides carry a letter run glued to a number in the same place, the runs must agree, so \code{12V} against \code{12W} fails at every budget. A \code{\$} is read both as a math delimiter and as a literal character. The answer is read by the same rules as the output, so a math span on either side matches the same text written plainly (\code{\$cat\$} against \code{cat}).

\paragraph{Budgets.} Each claim carries its own budget $k \ge 0$, set at construction. A budget at least as large as the number of content cells in the claim is degenerate, and the loader flags it. A budget never covers a protected role.

\subsection{The claim schema}
\label{app:schema}

Every test type is one row of one table in the scorer; the loader reads a test's roles from it, the runner reads the page check on an empty output from it, and the documentation's table is rendered from it. \Cref{tab:schema} prints it. Locators (anchors, stops, headings, a blank field's label, a format test's context) only place the claim; they read folded with budget 0 and by the same matcher as \code{present}, so a test's anchors do not change with the match level of its claim; the relation texts of a \code{table\_cell} test are read as cell claims. A format test's context is located by its letters and digits alone, and a final period, comma or blank on it is free.

\begin{table}[!ht]
\centering
\scriptsize
\setlength{\tabcolsep}{2.5pt}
\begin{tabularx}{\linewidth}{@{}l l l X l l l@{}}
\toprule
Row & Projection & Level & Relation & Quant. & Budget & Page check \\
\midrule
\multicolumn{7}{@{}l}{\emph{Text}} \\
\code{present} & flat & folded, cased & a window within $k$ of the claim & $\exists$ & claim & fail \\
\code{present} number & flat & folded & one quantity, equal & $\exists$ & 0 & fail \\
\code{present} LaTeX & math & KaTeX & a contiguous symbol sequence at symbol edges & $\exists$ & 0 & fail \\
\code{absent} & flat & folded & a window within $k$ of the claim & $\nexists$ & $\le\frac14$ claim & blank \\
\code{blank\_field} & flat, grid & folded & each copy of the label opens a region to the next stop, which is blank or the printed mask & $\forall$ & 0 & fail \\
\code{order} & flat & folded & a copy of \emph{before} ends before a copy of \emph{after} begins & $\exists$ & each & fail \\
\code{repeat} & flat & folded & exact matches, selected & count & 0 & count \\
\code{page\_near\_empty} & flat, no figures & Id & letters and digits of the text view & count & -- & count \\
\code{no\_excess\_repeats} & flat, no figures & folded & \stRepeatRun-word runs written twice, each word beyond its count on the page & $\nexists$ & 0 & blank \\
\code{no\_invented\_text} & flat, no figures & folded & runs of the output (its text or its tables, by scope) that no window of the page holds & $\nexists$ & 1 per 10 cells & blank \\
\addlinespace[2pt]
\multicolumn{7}{@{}l}{\emph{Tables}} \\
\code{table\_cell} & grid & folded & an anchor line equals the cell; every role has a witness line & $\exists$ & shared & fail \\
\code{table\_cell} shape & grid & folded & as above, with a blank side or no text beyond each anchor & $\forall$ & shared & fail \\
\code{table\_shape} & grid & folded & the tables holding the most anchors have a column and a row count in range & $\forall$ & shared & fail \\
\code{max\_tables} & markup & -- & table elements & $\nexists$ & -- & blank \\
\code{empty\_cell\_ratio} & grid & -- & blank slots over all slots of a table of \stEmptyCellsMin{} or more slots & $\nexists$ & -- & blank \\
\code{no\_block\_in\_cell} & markup & -- & block markup in a cell & $\nexists$ & -- & blank \\
\addlinespace[2pt]
\multicolumn{7}{@{}l}{\emph{Layout}} \\
\code{layout\_kind} & blocks & label order & the holder of the gold line has a label at most the expected one & $\exists!$ & -- & fail \\
\code{layout\_absent} & blocks & label order & a block whose label is at most a forbidden kind & $\nexists$ & -- & blank \\
\addlinespace[2pt]
\multicolumn{7}{@{}l}{\emph{Format}} \\
\code{format} & marks & folded & the context is found, the span carries the marks, none spill & $\exists$ & 0 & fail \\
\code{format} absent & marks & folded & context (locator); a mark set off is on the span (claim) & $\exists\wedge\nexists$ & 0 & fail \\
\code{list\_markers} & markup lines & folded & each item is a line, in order, of an ordered-list item or after a written bullet & $\forall$ & 0 & fail \\
\code{heading\_levels} & markup headings & folded & each text is a heading element; the levels order as the gold's depths & $\forall$ & 0 & fail \\
\bottomrule
\end{tabularx}
\caption{The claim schema of scorer \scorerName. Quantifiers: $\exists$ some witness; $\nexists$ none; $\exists!$ exactly one in the selection; $\forall$ at least one anchor, and each has a witness; count, the size of the selection lies in a range; $\exists\wedge\nexists$, the locator has a witness and the claim has none. A selection keeps, left to right, the leftmost and then longest candidate and drops overlaps. Level: \emph{folded, cased} reads cased when the test claims case; the format and list tests locate their text at folded and read marks and markup. Page check: what a supplied but empty output gets; \emph{blank} passes it, as it passes any output without the reading the test forbids; \emph{count} lets the statistic decide. A missing page output fails every row; on a page declared blank, a missing block list alone reads as empty.}
\label{tab:schema}
\end{table}

\paragraph{Test records.} A test is a record of seven keys: an identifier, its test type, the output it reads (\code{html}, or \code{blocks} for the two layout types), its derivation, its content tags, its arguments and its settings. An argument is one piece of gold content compared with the output and holds exactly one of three kinds, \code{text}, \code{number} or \code{latex}; a \code{text} argument may add a box per line on the page and a flag that keeps letter case. A count, threshold, kind, list of kinds, list of heading depths or set of marks is an argument of the form \code{\{"value": v\}}, so every argument states what the test claims. Settings hold only the optional parameters a type reads with a default, such as the run length of \code{no\_invented\_text} or the minimum table size of \code{empty\_cell\_ratio}. \code{absent} and \code{blank\_field} are test types of their own, read by the verdict rules $\mathrm{count}=0$ and an empty region after a label. A \code{present}, \code{order}, \code{repeat} or \code{table\_cell} test may also carry an argument that declares classes of characters the page cannot tell apart, for that test only; no released test declares one.

\begin{figure}[!ht]
\centering
\includegraphics[width=\linewidth]{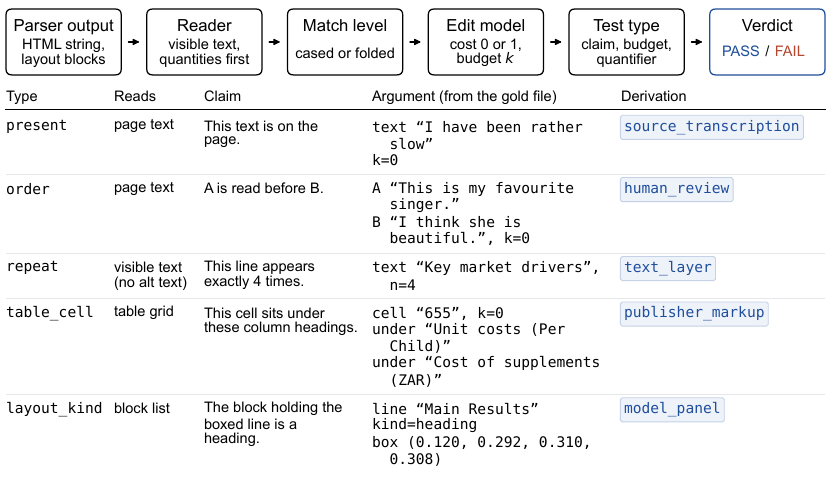}
\caption{Five representative released tests, each with its arguments as stored and how its answer was established.}
\label{fig:anatomy}
\end{figure}

\paragraph{Missing, empty and blank.} A part the test reads that is missing fails the test, with one exception given below for blocks on a blank page. A supplied but empty projection fails every positive test and passes every bare negative test: an output that writes nothing writes nothing the test forbids. A page is declared blank when its tests include a near-empty-page test or its record marks it blank; on such a page a missing block list reads as an empty one, so a negative layout test passes there, while a positive layout test still fails without blocks. A negative format test needs its context first, so an empty output fails it; once the context is found, it passes when the span carries none of the marks it sets off, also on an output that carries no marks at all.

\subsection{Test types}
\label{app:tests}

\Cref{tab:test-types} gives the condition under which each test type passes, and \cref{fig:anatomy} shows five representative released tests.

{\small
\begin{longtable}{@{}l r >{\raggedright\arraybackslash}p{0.66\linewidth}@{}}
\toprule
Type & Tests & Passes when \\
\midrule
\endfirsthead
\toprule
Type & Tests & Passes when \\
\midrule
\endhead
\bottomrule
\caption{Test types in \vTwoName{} and their pass conditions under scorer \scorerName. Comparisons are at the match level the schema gives (\cref{tab:schema}), with protected roles exact at any budget. A dash marks a type with no released tests.}\label{tab:test-types}
\endlastfoot
\code{present} (text) & \nPresentText{} & Some window of running text, at token edges, is within $k_t$ edits of the answer at folded (a window may run across adjacent cells of one row, never across two rows); a claim of capitalization reads cased, and the released ones have $k_t{=}0$. \\
\code{present} (number) & \nPresentNumber{} & The number occurs as a standalone quantity of the same spelling (digits, separators, sign, percent and currency): after a currency symbol, before a percent or per-mille sign or a character of an unspaced script, or before a spaced letter run; never inside a number glued to letters. \\
\code{present} (LaTeX) & \nPresentLatex{} & The answer's KaTeX symbol sequence occurs contiguously in a math span of the output or, for a plain equation, in its plain-text or \code{<sup>} spelling. Braces are syntax, and the order of a subscript and a superscript on one base does not matter. Case counts. \\
\code{absent} & \dsAbsent{} & No window of the view is within $k_t$ edits of a known wrong reading of at least \stAbsentMinWords{} words or \stAbsentMinChars{} folded characters, with $k_t$ at most \stAbsentBudgetShare{} of its length; a single symbol glyph, such as a checkbox, needs no minimum length. \\
\code{blank\_field} & \dsBlankField{} & After every copy of the label, nothing is written up to the next listed label beyond one copy of the printed mask; in a table, the rest of the label's cell and the cell to its right are blank, and the cell below it when the label stands in a header row. \\
\code{order} & \nOrder{} & Some copy of \emph{before} ends before some copy of \emph{after} begins, each within its own budget. \\
\code{no\_excess\_repeats} & \dsNoExcessRepeats{} & No run of \stRepeatRun{} consecutive words occurs twice with each of its words written more often than on the page. The text is read outside figure regions, without image text, and each letter and digit of a math span counts as a word; scripts written without spaces are refused. The \code{min\_run} setting changes the run length. \\
\code{no\_invented\_text} & \dsNoInventedText{} & \Cref{app:invented} defines it: no run of \stInventedRun{} or more content cells (letters and digits) of the output lies outside every window that the page's text holds, with one edit allowed per ten content cells of a window. A \code{scope} setting reads either the text outside tables and figures (the default) or the cells of tables, each against the page's whole text. An output with no content cell passes. \\
\code{repeat} & \nRepeat{} & A line or number appears exactly $n$ times as whole words in the page view; $n$ may be 0, which asks that it is absent. \\
\code{table\_cell} & \nTableCell{} & Some \code{<table>} has a cell matching the answer, as a whole or by one \code{<br>} line, and every stated role holds: neighbors (\code{up}, \code{down}, \code{left}, \code{right}), heading walks (\code{top\_heading}, \code{left\_heading}, \code{right\_heading}), \code{headings} in order, \code{section}, \code{row\_groups}. Cell lines are made by \code{<br>}, \code{<li>}, \code{<p>} and \code{<div>}, and math in a cell is read as rendered. A neighbor may match one line of a stacked cell: beside the anchor, the line at the position of the anchor's line; above or below, the line that touches it. A relation text is matched as a cell claim is, so a blank it adds or omits is not free; a trailing run of four or more dots or dashes is a leader and free, a shorter run is text. A neighbor may instead be \code{empty} (every slot on that side is blank) or \code{end} (no cell beyond it has text); a table that follows the anchor's table is another table. With either, every matching anchor cell must have that shape. \\
\code{layout\_kind} & \nLayout{} & Every block of least area that covers at least \stLayoutCover{} of a gold line's box has a label at most the expected one in the label order (two such blocks of equal area with different labels fail): a \code{list} or \code{form} block also passes for \code{text}. \\
\code{layout\_absent} & \dsLayoutAbsent{} & No block, of any size, has a label at most a forbidden kind of the test in the label order; \code{text} is not accepted as a forbidden kind. An empty block list passes; a missing block list fails, except on a page declared blank, where it reads as an empty list. \\
\code{page\_near\_empty} & \dsPageNearEmpty{} & The text view, without image alt text and without invisible format characters, has, outside figure regions, at most $m$ content cells (letters and digits, a letter with its combining marks being one). \\
\code{format} & \dsFormat{} & A span carries each mark the test sets on and none it sets off, among \stMarkKinds, and the letter or digit nearest to it on each side does not carry the span's marks; the span may begin or end inside a word. Reported outside the headline. \\
\code{max\_tables} & \dsMaxTables{} & The output holds at most $N$ tables; a \code{<table>} element and a LaTeX \code{tabular} written in the text count as tables, a pipe table in stored HTML is text. A table inside a figure is the system's reading of the figure, and none of the structural table tests reads it. \\
\code{empty\_cell\_ratio} & \dsEmptyCellRatio{} & Each table of \stEmptyCellsMin{} or more slots outside a figure is not mostly blank slots; a spanning cell counts every slot it covers, and the blank slots of a group row are excused. \\
\code{no\_block\_in\_cell} & \dsNoBlockInCell{} & No cell of a table outside a figure holds an element that a browser's default style sheet draws as a block, a list item or a table. \\
\code{table\_shape} & -- & The output tables that hold the most of two or more anchor cells have a column count and a row count, in slots, within the stated ranges; a span counts the slots it covers. \\
\code{list\_markers} & -- & A numbered list keeps its numbers: each item is a line, in order, of an ordered-list item or after a written bullet; the item text is read as \code{present} reads it. A written bullet is one to three digits, one letter, or a Roman numeral, followed by a full stop or a closing bracket, enclosed in parentheses, or a number in brackets; its value is never read, symbols and a run of written bullets may precede an item's text but a word may not, and the unordered bullets \code{-}, \code{+} and \code{*} are not written bullets. Reported with the format family. \\
\code{heading\_levels} & \dsHeadingLevels{} & Each named text begins a heading element (\code{<h1>} to \code{<h6>}), and the headings' levels compare as the gold's depths do: a smaller depth has a smaller level, equal depths an equal level. The levels themselves are not read. The named text is read as \code{present} reads it, against the heading's first line: the text before the first block element nested in the heading. Symbols, written bullets or a section number may precede the named text, but a word may not; two named texts never share one heading, and a text found more than once may be any of its copies. Reported with the format family. \\
\end{longtable}
}

\input{sections/app/invented_def}

\paragraph{Budgets as realized.}\label{app:tolerance}\label{sec:tolerance} A budget forgives the noise of a source, never its content. Budget is 0 for math, on clean print, for claims shorter than \budgetMinG{} graphemes, and for claims in which letters are fewer than half of the non-blank characters. Otherwise a claim of $G$ graphemes (counted at half for Chinese, Japanese and Korean) has at most $k = \min(\budgetHwMax, \lfloor G/\budgetHwRate \rfloor)$ on a handwritten page and $\min(\budgetDegMax, \lfloor G/\budgetDegRate \rfloor)$ on a degraded or rotated one. Of the \nPresentText{} text \code{present} tests, \dsPresentKZero{} have $k_t{=}0$, \dsPresentKOne{} have 1, \dsPresentKTwo{} have 2, \dsPresentKThree{} have \dsPresentKMax, the largest budget. Of the \dsTextDigit{} text answers with a digit, \dsTextDigitEdits{} allow an edit, which applies only to letters; none of the \dsCellDigit{} cells with a digit allows one. Only \dsExactCase{} tests claim case. A name is protected from edits only when its test has $k_t{=}0$. In the released tests, answers exact by construction (a text layer, publisher markup or a computed source), table cells and \code{absent} claims all have $k_t{=}0$; the scorer itself accepts a positive budget for \code{absent} (up to a quarter of its length) and a shared one for table cells. A claim sets case, always with $k_t{=}0$, when its derivation verifies it.

\subsection{Scorer properties}
\label{app:laws}

\Cref{tab:laws} lists six properties of the scorer (\cref{sec:scoring}) and their checks; the release states the full list, each with the test that enforces it. The release documentation (\nolinkurl{docs/scoring/laws.md}) calls the design properties of \cref{sec:scoring} axioms and these properties propositions. Each is stated with its preconditions and any documented exception. The match levels are cased and folded. Let $W_p(t,o)$ be the raw candidates (every window that satisfies the claim's relation, before any selection) of test $t$ on output $o$ at level $p$. Checks marked \emph{dataset} run over the released tests.

\begin{table}[!ht]
\centering
\footnotesize
\begin{tabularx}{\linewidth}{@{}l X X@{}}
\toprule
Property & Statement and preconditions & How it is checked \\
\midrule
L1 Reflexivity & A text answer written as the output passes its own claim at cased and folded with $k{=}0$; every positive text and table test passes its own answer. & Fixture tests and a fixed list of awkward answers (mixed scripts, currencies, exponents, footnote marks, mathematics); dataset: the answer of every test and every text string \\
L2 Nesting & $p \sqsubseteq q \Rightarrow W_p(t,o) \subseteq W_q(t,o)$ for raw candidates and a fixed budget, for $p, q \in \{\text{cased}, \text{folded}\}$. Tokens are fixed per output, and the step from cased to folded only maps one character to one character or removes whole tokens. No exceptions are recorded. & All pairs of short strings over \{a, A, b, space, 1, line break\} at $k{=}0$ (a subsample); a randomized relation with case, mark and repetition changes; dataset: every text string \\
L3 One fold & The fold is applied once to each string, the answer and the output alike, before any comparison; on a string with no hyphen or dash at a line end before a letter, no elision in brackets and no two bullets separated only by blanks, a folded string is a fixed point of the fold. & Randomized relations on restricted alphabets and fixed cases; dataset: every text string in that scope, where a string that is not a fixed point fails the check \\
L4 One reading per script & A raised or lowered character is one form whether written in markup, as a Unicode glyph or in TeX. After a number it is the number's exponent, an atom of its own, so that \code{10\textsuperscript{2}}, \code{10\^{}2} and \code{10<sup>2</sup>} agree with the glyph, and they differ from the plain \code{102} at cased. & Metamorphic relations in both directions on generated cases; dataset: every text string, for \code{format} tests \\
L5 Direction & A looser match level only adds passes to $\exists$ claims and only adds failures to $\nexists$ claims; count and $\exists!$ claims read a selection and have no direction. & Follows from L2; an \code{absent} test passes exactly where the matching \code{present} test fails \\
L6 Budget & A claim that passes with budget $k$ passes with $k{+}1$. & Randomized relations and fixed cases at both match levels \\
\bottomrule
\end{tabularx}
\caption{Six properties of scorer \scorerName{} and their checks.}
\label{tab:laws}
\end{table}

\subsection{Verdicts near rule boundaries}
\label{app:boundary}

\Cref{tab:boundary} lists verdicts for inputs near the boundary of a rule.

\begin{table}[!ht]
\centering
\footnotesize
\begin{tabularx}{\linewidth}{@{}l l X@{}}
\toprule
Answer $\sim$ output & Verdict & Rule \\
\midrule
\multicolumn{3}{@{}l}{\emph{Passes}} \\
\code{net -5} $\sim$ \code{net \textendash5} & pass & the dash family is one character \\
\code{Total Due} $\sim$ \code{TOTAL DUE} & pass & the case of a word folds \\
\code{4.8 \%} $\sim$ \code{4.8\%}; \code{\$ 5} $\sim$ \code{\$5} & pass & the blank between a number and a percent or currency sign is free \\
\code{Total Due} $\sim$ \code{Totl Due}, $k{=}1$ & pass & one letter edit within the budget \\
\code{10\^{}2} $\sim$ \code{10<sup>2</sup>} & pass & one exponent in two notations \\
\code{CO\textsubscript{2}} $\sim$ \code{CO<sub>2</sub>} & pass & one subscript in two notations \\
\code{x\textsuperscript{$-$1}} $\sim$ \code{x-1} & pass & an exponent on a letter base may be printed inline \\
\code{1\textonehalf} $\sim$ \code{1 1/2} & pass & one mixed number in two notations \\
\code{Smith} $\sim$ \code{Smith<sup>1</sup>} & pass & a footnote mark the output adds is free \\
\code{\$cat\$} $\sim$ \code{\$bat\$}, $k{=}1$ & pass & a letter inside mathematics costs what it costs outside \\
\addlinespace[2pt]
\multicolumn{3}{@{}l}{\emph{Fails}} \\
\code{Total} $\sim$ \code{Totally} & fail & a match starts and ends at word edges \\
\code{Total 40} $\sim$ \code{Total40} & fail ($k{=}0$) & a space between a letter and a digit costs one edit \\
\code{10 kg} $\sim$ \code{10kg} & fail ($k{=}0$) & the blank before a unit word is not free \\
\code{1M} $\sim$ \code{1m}; \code{12V} $\sim$ \code{12W} & fail & a letter run glued to a number is part of its quantity, compared exactly \\
\code{5} $\sim$ \code{5kg} & fail & a bare number is found only as a standalone quantity \\
\code{1,000} $\sim$ \code{1000} & fail & a separator is part of a number's spelling \\
\code{June 7, 2016} $\sim$ \code{June 7,2016} & fail & a comma before a space and a comma between digits differ \\
\code{2023} $\sim$ \code{2024}, any $k$ & fail & a digit is protected \\
\code{10\textsuperscript{2}} $\sim$ \code{10\textsuperscript{3}} & fail & an exponent digit is protected \\
\code{10 cells} $\sim$ \code{10\textsuperscript{5} cells} & fail & an exponent the output adds is a protected role \\
\code{\$x\textasciicircum 2\$} $\sim$ \code{\$x\textasciicircum 3\$} & fail & an exponent is protected inside mathematics as well \\
\code{a b [1] c d} $\sim$ \code{a b c [1] d} & fail & a footnote mark in the answer keeps its position \\
\textcircled{\scriptsize 1} $\sim$ \code{1} & fail & an enclosed numeral is a symbol, not its number \\
\bottomrule
\end{tabularx}
\caption{Verdicts for inputs near the boundary of a rule (folded, $k{=}0$ unless stated).}
\label{tab:boundary}
\end{table}

\subsection{Declared heuristics and limits}
\label{app:heuristics}

Several rules are fixed conventions rather than consequences of these properties; they are listed here.
\begin{itemize}
\item \textbf{Letter runs beside numbers.} Units and currency codes are recognized by shape, not by a list: every run of one to three letters glued to a number is part of its quantity, so a short word glued to a number (\code{1May}) is compared as exactly as a unit, and a letter run spaced from its number, or of four or more letters, is an ordinary word.
\item \textbf{Decades.} A four-digit number from 1000 to 2099 ending in 0 with a glued \code{s} (\code{1990s}), or a two-digit tens number after an apostrophe (\code{'80s}), also reads as a decade; a bare \code{30s} is seconds.
\item \textbf{Compounds in unspaced scripts.} In Han and kana a match may start inside a compound; only a dictionary segmenter could stop it, and segmenters differ by version.
\item \textbf{Hidden by class.} Text hidden by a stylesheet class is read as visible.
\item \textbf{Short claims.} An edit budget permits changes to whole short words as well as typographical errors, so a claim whose meaning depends on one short word, such as a negation, should have a budget of zero.
\item \textbf{Math.} Equations are compared as symbol sequences, not values: $a{+}b$ against $b{+}a$ fails on purpose. Context-dependent equivalences, such as a Fraktur I and J in one old print, are different letters unless a test declares them equal.
\end{itemize}

\subsection{Invariance and sensitivity}

Let $o^\star$ be an output that passes $t$, and $W_t(o^\star)$ the set of its witnesses.
\begin{itemize}
\item A transformation $g$ is \emph{content-preserving for $t$} if every edit it makes has zero cost at the match level of $t$'s claim (\cref{tab:costs}): format rewrites, entity encoding, typography, and (at folded) case.
\item A corruption $h$ is \emph{effective for $t$} if it moves every witness in $W_t(o^\star)$ outside the budget $k_t$ and creates no new witness. For an existential test, corrupting one of two copies of the answer is not a corruption of the claim.
\end{itemize}
Given the edit model, sensitivity holds by construction for protected roles; what can fail is the set of zero-cost edits. If a level disregards a distinction that carries content, some content-changing edit becomes content-preserving by definition, and the test cannot see it. Sensitivity failures are therefore failures of the zero-cost rules.
Both conditions are checked as \emph{metamorphic relations}: families of output pairs whose correct relationship is known by construction, even though no single output's correct score is. \emph{Flip} relations apply input mutations: each changes an output in a way that must change a verdict. They mutate the scorer's inputs, not the scorer, so no mutation score applies; one would require faulty versions of the scorer itself \citep{demillo1978mutation,dwarakanath2018mrs}.

\subsection{Aggregation}
{\sloppy A test's family is a function of its test type alone, and a family's score is its pass rate. The text family comprises the \code{present}, \code{absent}, \code{blank\_field}, \code{order}, \code{repeat}, \code{no\_excess\_repeats}, \code{no\_invented\_text} and blank-page (\code{page\_near\_empty}) tests. The table family comprises \code{table\_cell} and the structural table tests of \cref{tab:schema}. The layout family comprises \code{layout\_kind} and \code{layout\_absent}. The \code{format}, \code{list\_markers} and \code{heading\_levels} tests form a fourth family, released with the benchmark and not part of the headline.\par} The headline is the unweighted mean of the three family scores,
\begin{equation*}\textstyle H = \frac13\,(S_{\text{text}} + S_{\text{tables}} + S_{\text{layout}}),\qquad S_f = \frac{\#\{t \in f : t \text{ passes}\}}{\#\{t \in f\}},\end{equation*}
not the share of tests passed, and it does not depend on the order of tests or pages. Each family counts for one third regardless of size: adding layout tests makes the layout score more precise, not more heavily weighted.
A system that returns no block list fails every layout test and has a layout score of 0, and the leaderboard lists such a system without a headline.
\Cref{sec:weighting} reports how much the weighting moves ranks.

\subsection{The typography fold}
\label{app:fold}
Before either match level, the reader folds typography outside quantities, identically for the answer and the output. It keeps diacritics, digits, currency signs, and punctuation outside the families below.
\begin{enumerate}
\item LaTeX symbols read as the character the equation tests render them as (\code{\$\textbackslash neg p\$} as $\neg p$), and math delimiters are removed; super- and subscripts keep their roles (\cref{app:reader}).
\item NFKC, except that an enclosed numeral or other enclosed alphanumeric stays a symbol; squared or cubed unit symbols read as a unit with an exponent. Before NFKC, a few look-alike symbols are mapped, and spacing accents typed after a letter become combining accents; no letter is read as a letter of another script, so a Greek $\kappa$ is not \code{k}, even inside a Latin word (\code{NF$\kappa$B}). An enclosed letter (\textcircled{\scriptsize C}) is a symbol without case at both match levels, so \textcircled{\scriptsize C} and \textcircled{\scriptsize c} are different symbols.
\item Private-use and Unicode format characters (zero-width characters, bidi controls, soft hyphens) are removed, as are a combining stroke or low line and the Arabic tatweel; a zero-width joiner or non-joiner that draws nothing is dropped, while one that changes the drawn form (after a virama, between joining Arabic-script letters, in an emoji sequence) is kept, and Malayalam chillu letters equal their legacy sequences.
\item Checkbox glyphs and their bracket spellings are unified into a checked box, an unchecked box, a tick and a cross; a tick and a cross are not a checked box, and $\surd$ is the root sign, never a tick.
\item A line-start bullet is a bullet cell: it is free on the page and costs one edit when a claim writes one that the page lacks. A leader becomes a space: a run of dots (the full stop, the middle dot and the ideographic full stop) and dashes that weighs \stLeaderWeight{} or more, where an ellipsis weighs three and every other glyph one, and that ends a line or cell or precedes a number on its line. Between two words, a run of that weight, with or without blanks inside it, is read as the blank the answer writes there, in the answer and in the output alike. A lighter run is text, so three dots are an ellipsis and three dashes are text. A dash after a blank and before a digit is a sign, not part of a leader, and a full stop glued to the word before it stays with that word. A run of four or more \code{=} also becomes a space. A run of four or more underscores is a leader wherever it stands, glued to a word or spaced (\code{\_ \_ \_ \_}); three or fewer underscores are ordinary symbols. A run of three or more \code{*} becomes a space only on a line that holds nothing else; beside text it is text.
\item The dash, quote, space, arrow and tilde families are each unified; \code{\ldots} becomes \code{...}, the fraction slash \code{/}, CJK full-width punctuation ASCII, and Romanian cedilla letters comma-below letters. A raised dot is not a full stop: \code{2\textperiodcentered 3} and \code{2.3} differ.
\item Whitespace runs collapse.
\end{enumerate}
Case is not part of the fold: folded lowercases word letters one for one (the dotted capital \.{I} lowers to \code{i} with a dot above, never to a plain \code{i}), and never the letters of a quantity or of a test that claims case (\cref{sec:scoring}).
\FloatBarrier

%% file: sections/app/invented_def.tex
\paragraph{The invented-text test.}
\label{app:invented}
An \invType{} test asks whether the output contains text that the page does not print. It is defined only on pages whose full printed text is known: pages with the publisher's JATS markup whose PDF holds no image object, since text drawn as pixels cannot be certified. The reference is the page's full text layer, including running heads, footers and margins, together with the JATS text of its paragraphs, captions and table cells. The output is read as the scorer reads it for the text family, without figure bodies and alt text, and split at block and table-cell boundaries.
Content cells are compared: a content cell is a letter or a digit with its combining marks, and a number is one atom, so an invented number is invented text. Only content cells count toward a run and a window. A window of the output is covered if it lies in one block or table cell, holds at least \code{min\_span} content cells (10) or is the whole unit, and occurs in the reference, anywhere and in any order, within one edit per \code{edit\_rate} content cells (10) of the window. The test fails when \stInventedRun{} consecutive content cells of the output, counted across adjacent units, lie in no covered window (the \code{run} setting). The \code{scope} setting reads either the text outside tables and figures (the default) or the cells of tables. An output with no content cell passes; how little it writes decides nothing.

%% file: sections/app/verification.tex
\section{Scorer Verification}
\label{app:verification}
\label{sec:verification}

\subsection{Core checks}
The release's test suite holds unit tests of each rule, property-based tests, metamorphic relations and checks over the released tests, which run when the dataset is present.

\paragraph{Determinism and comparability.}
The verdict and the reason of a test are a function of the test, the output and the scorer version alone. Scoring every released page twice, with every cache cleared, gives identical verdicts and reasons, and the summary does not depend on the order of tests or pages. A test that raises an exception on well-formed output fails with a reason that begins \code{scorer error:} and is logged, so one failing test never ends the grading of a run and never passes. Scores are comparable only within one scorer version; since grading calls no model, saved outputs can be rescored under a new version without new inference.

\paragraph{Empty and missing outputs.}
A page that a system failed, refused or answered in the wrong shape counts with every test failed and is never left out of a mean. The runner reads each test type's page check on an empty output from its row of the schema (\cref{tab:schema}), so the documented check and the scorer cannot differ. Every positive text and table test passes its own answer written as the output; this is checked on every released test.

\paragraph{One reader.}
{\sloppy Every test type that reads page text reads it at a match level of \cref{app:chain}, or its schema row names one of two reasons: an equation is compared by what KaTeX renders (\code{present} with a LaTeX answer), or the test reads markup, counts or labels (\code{layout\_kind}, \code{layout\_absent}, \code{max\_tables}, \code{empty\_cell\_ratio}, \code{no\_block\_in\_cell}). A type that locates text (\code{heading\_levels}, \code{list\_markers}, \code{format}, \code{table\_shape}) locates it by the match that \code{present} uses. A test checks every schema row against this rule.\par}

\paragraph{Sensitivity.}
A changed digit, sign or currency symbol in a quantity fails its claim at every budget. Deleting one character from a released text claim with budget 0 fails it, unless the deletion falls in a documented zero-cost class (white space, a leader, a footnote mark, a line-end hyphen or an invisible character).

\paragraph{Bounded cost.}
Grading one page costs a bounded amount of time and memory for any output, including one glyph repeated, a wall of digits, an empty grid of table cells or deeply nested tables, and no wall-clock timeout decides a verdict. An input guard fails every test that reads a \emph{degenerate} output, with that reason: raw text over \stDegRaw{} characters, text without markup over \stDegText{} characters, markup nested deeper than \stDegDepth{} levels, more than \stDegElements{} elements, more than \stDegUnclosed{} unclosed start tags of one formatting element, or braces nested deeper than \stDegGroups{} levels. A passage written many times is not degenerate; \code{no\_excess\_repeats} judges it. Math nested more than \stMathNesting{} groups deep is not read as math.

\paragraph{Property-based tests.}
Generated outputs \citep{maciver2019hypothesis} check that a test's answer embedded in unrelated text still passes; that the fold treats the answer and the output alike, however blocks split; that a number is found as written and never with a digit changed; that text within $k_t$ edits is found; and that no HTML built from tags, entities, math, Markdown or marks raises an error.

\paragraph{Executable documentation.}
Every rule table in the scoring documentation is generated from cases run against the scorer, so the documented examples and the scorer agree.

\subsection{Metamorphic relations}
\label{app:relations}
{\sloppy \Cref{sec:instrument} and \cref{tab:relations} summarize the relations; the release ships them as tests in \code{tests/metamorphic/}, organized by area in its README. Relations that must \emph{keep} verdicts cover case, whitespace, accents and entities; Markdown converted to HTML; inline wrappers and footnote marks; layout-box scaling; row reordering; math readers and delimiters; added blocks and test batching; stray markup; and pathological or broken input. Relations that must \emph{flip} verdicts cover exact edit budgets, swapped spans for \code{order}, $n\pm1$ copies for \code{repeat}, changed neighbors and swapped columns for \code{table\_cell}, changed digits and separators, digits glued to numbers, single deleted characters in zero-edit tests, near-miss equations, and missing or extra formatting marks.\par}

\subsection{Validity probes}
\label{app:probes}
\Cref{fig:validity} grades saved outputs of MinerU2.5-Pro and dots.mocr on \genValPages{} pages, drawn with seed 20261214 and stratified by suite, with the released scorer, before and after a probe. Only the \code{html} field of an output changes, and the headline is the mean of the text and table pass rates over the sample, the two families the probes reach.

A \emph{format-only rewrite} changes how the same content is written and must not move the headline: bold Markdown to HTML, compact, pretty-printed or newline-separated HTML, HTML tables to pipe tables, pipe tables to HTML and to pretty-printed HTML, the two math delimiter conventions, and Unicode compatibility normalization. Rewrites that produce Markdown are read through the harness's Markdown converter. An \emph{injected error} changes the content at 1, 2, 5 or 10\% of eligible units: a digit in a number, letters of a word (a typo), whole words, characters replaced by confusable characters of another script, or a number in a table cell. The drop is the difference of the headline before and after the probe, in points, with a 95\% interval from 1{,}000 bootstrap draws over documents, paired with the unprobed run.

\begin{figure}[!ht]
\centering
\includegraphics[width=\linewidth]{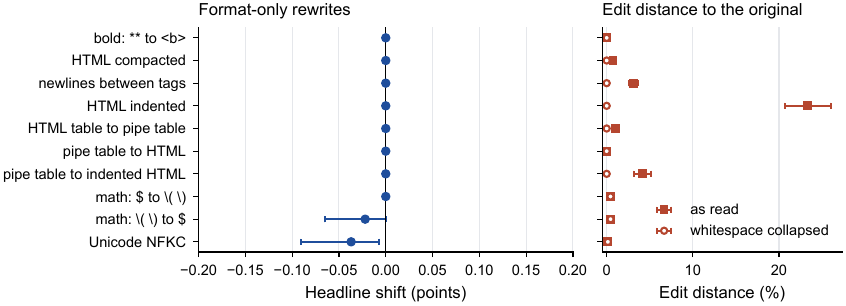}
\caption{\OPB{} headline shift under the ten format-only rewrites (mean of the two systems, 95\% intervals), beside the edit distance each rewrite causes, as read and with whitespace collapsed.}
\label{fig:validity-fmt}
\end{figure}

Edit distance is the normalized Levenshtein distance between the text the scorer reads from the original and from the probed output, reported as read and with every run of whitespace collapsed to one space. Three rewrites (bold Markdown to HTML, Markdown tables to HTML and Unicode normalization) change the read text by at most \genValCtrlMax\% and act as controls. Under the format-only rewrites, the largest single-system shift is \genValMathShift{} points (interval \genValMathLo{} to \genValMathHi), Unicode normalization flips \genValNfkcDown{} tests down and \genValNfkcUp{} up on average, and edit distance reaches \genValNedRawMax\% under HTML indentation but at most \genValNedWsMax\% once whitespace is collapsed (\cref{fig:validity-fmt}). The probes cover the text and table families; layout has none.

\paragraph{Other benchmarks.} \Cref{tab:probes} gives the values behind \cref{fig:validity}(a). The values for the other benchmarks and for the earlier release, \OPB{} v1.0, are those published by \citet{datalab2026trust}, who applied the same rewrites and errors to a sample of pages of each benchmark: rule-based benchmarks inject errors into the MinerU2.5-Pro and dots.mocr outputs, and similarity-scored benchmarks into the ground truth scored as a prediction. A benchmark's format shift is the mean, over the rewrites it supports, of the larger absolute shift on the two systems, and its drop is the smaller of the two; IDP Leaderboard supports one rewrite and is left out. For \OPB{}, the headline in this comparison is the mean of the text and table pass rates, the two families the probes reach, under the same rule.

\begin{table}[!ht]
\centering
\small
\begin{tabular}{@{}l r r r r r r@{}}
\toprule
 & & Format & \multicolumn{4}{c}{Drop at 5\% errors} \\
\cmidrule(l){4-7}
Benchmark & Rewrites & shift & Digits & Typos & Script & Words \\
\midrule
\input{tables/gen-final/probes_rows}
\end{tabular}
\caption{Format shift and headline drop at 5\% injected errors, in points, ordered by format shift; Rewrites counts the rewrites of the ten that a benchmark supports. All rows but the first from \citet{datalab2026trust}.}
\label{tab:probes}
\end{table}
\FloatBarrier

%% file: tables/gen-final/probes_rows.tex
\OPB{} v1.1 & 10 & 0.01 & 6.13 & 11.19 & 13.48 & 14.31 \\
\midrule
OmniParseBench v1.0 & 9 & 0.01 & 3.96 & 9.94 & 14.00 & 25.61 \\
olmOCR-bench & 10 & 0.06 & $-$0.07 & 7.38 & 13.45 & 26.41 \\
OmniDocBench v1.6 & 10 & 0.12 & 0.33 & 0.21 & 0.98 & 12.62 \\
MDPBench & 10 & 0.27 & 0.20 & 0.50 & 1.50 & 6.70 \\
PureDocBench & 10 & 0.60 & 0.23 & 0.20 & 1.02 & 9.76 \\
OmniDocBench v1.0 & 10 & 0.79 & 0.13 & 0.09 & 0.58 & 3.30 \\
OmniDocBench v1.5 and Real5-OmniDocBench & 10 & 0.86 & 0.35 & 0.31 & 1.34 & 6.90 \\
SCORE-Bench & 10 & 1.20 & 0.33 & 0.23 & 0.90 & 3.93 \\
ParseBench & 10 & 1.82 & 0.64 & 2.50 & 5.23 & 9.36 \\
DP-Bench & 10 & 1.92 & 0.40 & 0.47 & 1.59 & 3.68 \\
OCRFlux-bench & 6 & 4.92 & 0.09 & 0.28 & 1.25 & 4.21 \\
\bottomrule

%% file: sections/app/protocol.tex
\section{Run Protocols}
\label{app:protocol}

Every system has an output for all \relPagesNew{} pages of \vTwoName{}, graded with scorer \opbversion{} \citep{datalab2026opbrepo}, and every result is recomputed from the per-test verdicts by one published script. The \genNSystems{} systems fall into four groups, each with its own protocol.
\begin{itemize}\sloppy
\item \textbf{Commercial parsing APIs} (Azure Document Intelligence, Datalab, Extend, LlamaParse, Mistral OCR 4.1, Reducto) run with their documented options and a 900\,s timeout per page. \Cref{tab:closed-apis} records the exact model, tier, API version and run date for each third-party parsing API.
\item \textbf{Frontier LLMs} (Gemini, GPT, Claude) are called through one adapter. They share one short published transcription prompt and one layout prompt, receive page images with a long edge of 2{,}048\,px, and use default sampling and reasoning.
\item \textbf{Open-weight models and pipelines} (including Docling, PP-StructureV3 and MonkeyOCR) are self-served with each vendor's documented inference stack, prompt, client code and post-processing; we add none. Weights are scored as released: OCRia-1 runs from the BF16 weights of its model card, not the quantized build its vendor serves. Departures from vendor settings are listed per model \citep{datalab2026openmodels}. One is a non-default flag: MonkeyOCR runs with \code{--pred-abandon}, without which it leaves headers, footers and page numbers unread, while \OPB{} scores the whole page.
\item \textbf{Local parsers} (LiteParse, MarkItDown, OpenDataLoader, pdf-inspector, PyMuPDF4LLM, pdftext and pdftotext) read a PDF's own text layer at their documented settings, alone and in their OCR modes: Tesseract and ocria-nano for LiteParse, PP-OCRv6 for pdf-inspector and the default for PyMuPDF4LLM. Indra OCR, a small OCR model, and standalone Tesseract also run locally.
\end{itemize}
We use no results a vendor ran itself; a vendor may contribute an adapter, and we run the system with it. No system receives a custom prompt, and adapters only change format: they map a vendor's output to HTML and its block types to \OPB's labels, and are checked to lose nothing. A page with no usable output fails all its tests, and a system that returns no layout blocks gets no headline (\cref{tab:leaderboard}). Hosted systems may change after the run; each row describes the system as it was run.

\begin{table}[h]
\centering
\small
\caption{Third-party closed parsing API configurations as run (from each run's \code{settings.json} and API responses).}
\label{tab:closed-apis}
\begin{tabular}{@{}l >{\raggedright\arraybackslash}p{0.48\linewidth} l@{}}
\toprule
System & Settings & Run date \\
\midrule
Extend (performance engine 2.1, agentic) & Extend Parse, performance engine 2.1.0 (engine \code{parse\_performance}), agentic text and tables, API 2026-02-09 & Dec 8, 2026 \\
Reducto (R-1, agentic) & R-1 parse model, agentic text, agentic table mode max, hybrid extraction & Dec 8, 2026 \\
LlamaParse (Agentic Plus) & Agentic Plus tier, API version 2026-11-19 & Dec 8, 2026 \\
Azure Document Intelligence (prebuilt-layout) & Azure AI Document Intelligence, \code{prebuilt-layout} model, API 2025-11-01 & Dec 8, 2026 \\
Mistral OCR 4.1 & Mistral OCR 4.1 (\code{mistral-ocr-4-1}) & Dec 8, 2026 \\
\bottomrule
\end{tabular}
\end{table}

%% file: sections/app/results.tex
\section{Full Results}
\label{app:results}

\FloatBarrier
\subsection{Leaderboard}
\Cref{tab:leaderboard} lists all \genNSystems{} systems, including those without layout output and hence without a headline (\cref{app:protocol} gives run protocols). A page with no output is the largest share of failures for some systems: \genNoOutputPct\% of the failures of \genNoOutputSys{}. A negative claim passes a silent output, so a text-layer extractor that writes nothing on a page without a text layer earns that page's negative-claim credit; the credit reflects a different behavior on such pages, not better parsing.

{\footnotesize
\setlength{\tabcolsep}{2.2pt}\renewcommand{\arraystretch}{0.9}
\begin{longtable}{@{}l l r r c c r r r@{}}
\toprule
System & Weights & Params & Headline & 95\% interval & Rank & Text & Tables & Layout \\
\midrule
\endfirsthead
\toprule
System & Weights & Params & Headline & 95\% interval & Rank & Text & Tables & Layout \\
\midrule
\endhead
\bottomrule
\caption{\vTwoName{} results on all \relPagesNew{} pages, graded with scorer \opbversion. Headline is the mean of the three family scores, with a 95\% document-clustered bootstrap interval (\genTierDraws{} draws); Rank is the 95\% interval of its headline rank over the same draws. Rows without a headline return no layout blocks. $^\diamond$: Datalab's own system. $^*$: a model that helped create or verify some tests.}\label{tab:leaderboard}
\endlastfoot
Gemini 4 Argon & closed & -- & 92.8 & [92.3, 93.4] & 1--3 & 91.7 & 90.2 & 96.7 \\
Gemini 4 Carbon & closed & -- & 92.8 & [92.1, 93.4] & 1--4 & 91.8 & 90.9 & 95.6 \\
Datalab accurate $^\diamond$ & closed & -- & 92.4 & [91.9, 92.9] & 1--3 & 93.9 & 91.2 & 92.3 \\
Datalab balanced $^\diamond$ & closed & -- & 92.2 & [91.7, 92.7] & 3--4 & 93.4 & 91.0 & 92.3 \\
Datalab fast $^\diamond$ & closed & -- & 91.7 & [91.2, 92.2] & 5 & 93.5 & 89.5 & 92.2 \\
Gemini 4 Hydrogen & closed & -- & 89.7 & [88.8, 90.7] & 6 & 88.8 & 87.2 & 93.2 \\
Gemini 3.8 Flash $^*$ & closed & -- & 87.5 & [86.5, 88.4] & 7--9 & 90.3 & 88.1 & 84.2 \\
Claude Opus 5.5 $^*$ & closed & -- & 87.5 & [86.8, 88.2] & 7--9 & 93.9 & 92.8 & 75.8 \\
LlamaParse (Agentic Plus) & closed & -- & 86.8 & [86.1, 87.6] & 8--10 & 88.0 & 88.5 & 84.0 \\
Claude Sonnet 5.5 $^*$ & closed & -- & 86.3 & [85.6, 87.1] & 9--12 & 93.2 & 91.0 & 74.8 \\
GPT-6.2 Sol & closed & -- & 86.2 & [85.4, 87.0] & 9--12 & 90.8 & 91.4 & 76.4 \\
chandra-ocr-2 $^\diamond$ & open & 4.5B & 85.6 & [84.9, 86.4] & 11--12 & 84.1 & 82.0 & 90.8 \\
Gemini 4 Neon & closed & -- & 83.3 & [81.8, 84.8] & 13--17 & 85.3 & 77.9 & 86.7 \\
dots.mocr & open & 3.0B & 83.3 & [82.3, 84.2] & 13--15 & 82.7 & 82.6 & 84.5 \\
PaddleOCR-VL-1.8 & open & 0.96B & 83.2 & [82.3, 84.1] & 13--16 & 79.8 & 79.4 & 90.3 \\
Surya OCR 2.5 $^\diamond$ & open & 0.69B & 82.5 & [81.6, 83.3] & 14--18 & 83.4 & 75.4 & 88.6 \\
Claude Haiku 5.5 & closed & -- & 82.0 & [81.1, 82.8] & 16--20 & 88.8 & 84.3 & 72.9 \\
OCRia-1 (+ vendor grounding, Docling Heron) & open & 5.2B & 82.0 & [81.1, 82.9] & 16--20 & 79.4 & 78.2 & 88.3 \\
MinerU2.5-Pro & open & 1.2B & 81.7 & [80.8, 82.7] & 16--21 & 76.1 & 79.8 & 89.3 \\
Infinity-Parser2-Pro & open & 35.1B MoE & 81.4 & [80.4, 82.4] & 18--21 & 80.1 & 78.0 & 86.1 \\
GPT-6 Luna & closed & -- & 81.0 & [80.0, 82.1] & 19--23 & 78.6 & 81.5 & 82.9 \\
Extend (performance engine 2.1, agentic) & closed & -- & 80.6 & [79.8, 81.3] & 21--24 & 77.9 & 89.4 & 74.4 \\
Mistral OCR 4.1 & closed & -- & 80.3 & [79.1, 81.3] & 21--24 & 80.1 & 80.0 & 80.7 \\
Surya OCR 2 $^\diamond$ & open & 0.67B & 79.8 & [78.8, 80.7] & 22--25 & 81.5 & 72.1 & 85.8 \\
MiniCPM-OCR-1.0 & open & 1.3B & 78.9 & [77.9, 80.0] & 24--26 & 73.3 & 76.5 & 87.0 \\
Reducto (R-1, agentic) & closed & -- & 78.7 & [77.8, 79.7] & 25--26 & 83.5 & 81.5 & 71.1 \\
OvisOCR3 & open & 0.85B & 77.6 & [76.4, 78.9] & 27--29 & 75.2 & 74.1 & 83.5 \\
PaddleOCR-VL-1.6 & open & 0.96B & 77.4 & [76.4, 78.4] & 27--29 & 72.0 & 72.4 & 87.8 \\
Azure Document Intelligence (prebuilt-layout) & closed & -- & 77.4 & [76.4, 78.3] & 27--29 & 79.2 & 78.5 & 74.4 \\
LightOnOCR-3-4B & open & 4.5B & 76.1 & [74.9, 77.4] & 30--31 & 81.0 & 68.4 & 79.1 \\
OXR-1.0 & open & 1.4B & 75.5 & [74.4, 76.7] & 30--33 & 71.1 & 73.5 & 82.1 \\
GPT-6.1 Terra & closed & -- & 75.0 & [74.0, 76.0] & 31--33 & 86.4 & 88.5 & 50.0 \\
LightOnOCR-3-0.8B & open & 0.85B & 74.9 & [73.6, 76.2] & 31--33 & 78.4 & 68.8 & 77.6 \\
Datalab lite $^\diamond$ & closed & -- & 73.1 & [72.1, 74.1] & 34--35 & 76.8 & 76.3 & 66.2 \\
Infinity-Parser2-Flash & open & 2.2B & 72.4 & [71.3, 73.6] & 34--35 & 74.5 & 62.2 & 80.6 \\
Unlimited-OCR 2 & open & 3.3B & 71.2 & [70.0, 72.4] & 36--39 & 68.0 & 68.5 & 77.1 \\
GLM-OCR & open & 1.3B & 71.2 & [69.9, 72.5] & 36--39 & 66.8 & 64.3 & 82.5 \\
Granite-Docling & open & 2.7B & 70.8 & [69.7, 71.9] & 36--39 & 66.5 & 68.5 & 77.5 \\
Nemotron 3.5 Parse & open & 0.63B & 70.6 & [69.2, 72.1] & 36--39 & 65.7 & 69.6 & 76.5 \\
Unlimited-OCR & open & 3.3B & 68.6 & [67.3, 69.9] & 40--42 & 66.2 & 65.5 & 74.1 \\
MonkeyOCR & open & 4.1B & 68.3 & [67.1, 69.4] & 40--42 & 66.2 & 65.2 & 73.5 \\
Indra OCR $^\diamond$ & open & $\sim$17M & 68.3 & [67.3, 69.3] & 40--42 & 74.1 & 64.3 & 66.5 \\
LiteParse (OCRia-nano-1.5) & open & 32M & 66.3 & [65.3, 67.4] & 43--45 & 71.8 & 65.0 & 62.2 \\
Docling (formula) & open & n/a & 66.3 & [65.1, 67.4] & 43--44 & 59.9 & 54.8 & 84.1 \\
Docling & open & n/a & 65.8 & [64.6, 66.9] & 44--45 & 58.4 & 54.8 & 84.1 \\
HunyuanOCR-1.5 & open & 1.0B & 64.4 & [63.1, 65.7] & 46 & 63.9 & 55.3 & 73.9 \\
DeepSeek-OCR-2 & open & 3.4B & 62.2 & [61.0, 63.5] & 47 & 57.0 & 59.4 & 70.3 \\
LiteParse (ocria-nano) & open & n/a & 59.7 & [58.6, 60.8] & 48 & 61.4 & 57.6 & 60.3 \\
PyMuPDF4LLM (OCR) & open & n/a & 48.2 & [47.0, 49.4] & 49--50 & 44.5 & 35.4 & 64.8 \\
PP-StructureV3 & open & n/a & 47.4 & [46.4, 48.6] & 49--50 & 44.9 & 43.5 & 53.9 \\
PyMuPDF4LLM & open & n/a & 40.5 & [39.2, 41.8] & 51 & 34.3 & 35.8 & 51.5 \\
LiteParse (Tesseract) & open & n/a & 36.6 & [35.7, 37.5] & 52 & 49.6 & 19.5 & 40.7 \\
LiteParse & open & n/a & 30.8 & [29.8, 31.8] & 53 & 38.4 & 20.0 & 33.9 \\
OpenDataLoader & open & n/a & 26.5 & [25.7, 27.4] & 54 & 34.8 & 13.3 & 31.5 \\
OCRia-1 & open & 5.2B & -- & -- & -- & 79.4 & 78.3 & -- \\
OvisOCR2 & open & 0.85B & -- & -- & -- & 71.2 & 69.2 & -- \\
Nanonets-OCR2-3B & open & 3.8B & -- & -- & -- & 69.0 & 60.6 & -- \\
OvisOCR & open & 1.4B & -- & -- & -- & 68.3 & 66.2 & -- \\
Xiaomi-OCR-0 & open & 0.87B & -- & -- & -- & 64.3 & 73.7 & -- \\
olmOCR-2 & open & 8.3B & -- & -- & -- & 63.4 & 58.0 & -- \\
pdf-inspector (OCR) & open & n/a & -- & -- & -- & 58.4 & 22.2 & -- \\
pdf-inspector (OCR, forced) & open & n/a & -- & -- & -- & 56.1 & 21.7 & -- \\
Tesseract & open & n/a & -- & -- & -- & 46.7 & 10.2 & -- \\
pdftext $^\diamond$ & open & n/a & -- & -- & -- & 36.9 & 10.2 & -- \\
pdftotext & open & n/a & -- & -- & -- & 36.2 & 10.2 & -- \\
pdf-inspector & open & n/a & -- & -- & -- & 34.3 & 22.2 & -- \\
MarkItDown & open & n/a & -- & -- & -- & 24.4 & 14.3 & -- \\
\end{longtable}
}

\FloatBarrier
\subsection{Local parsers}
\label{app:textlayer}
Local parsers copy a PDF's text layer, and \dsDerTextLayer{} tests take their answer from that same layer (\cref{tab:derivations-full}). On those tests a text-layer copy passes most of them; on a scan it has nothing to copy. \Cref{tab:textlayer} therefore splits each local parser's text score by the source of the answer and by whether the page has a text layer, with Indra OCR, Tesseract and chandra-ocr-2 for reference. A page has a text layer if pdfium extracts at least one visible character from it.

\begin{table}[ht]
\centering
\footnotesize
\setlength{\tabcolsep}{4pt}
\begin{tabular}{@{}l r r r r@{}}
\toprule
& \multicolumn{2}{c}{Answer source} & \multicolumn{2}{c}{Page} \\
\cmidrule(lr){2-3}\cmidrule(l){4-5}
System & Text layer & Other & Text layer & No text layer \\
\midrule
LiteParse & 84.7 & 30.7 & 74.4 & 5.9 \\
LiteParse (Tesseract) & 84.7 & 43.8 & 74.2 & 27.4 \\
LiteParse (ocria-nano) & 89.6 & 56.7 & 77.5 & 46.8 \\
LiteParse (OCRia-nano-1.5) & 93.2 & 68.2 & 82.3 & 62.3 \\
OpenDataLoader & 87.3 & 26.1 & 66.8 & 5.9 \\
PyMuPDF4LLM & 88.0 & 25.4 & 65.8 & 5.9 \\
PyMuPDF4LLM (OCR) & 88.8 & 37.2 & 65.9 & 25.2 \\
pdf-inspector & 83.0 & 26.2 & 65.7 & 5.9 \\
pdf-inspector (OCR) & 86.5 & 53.7 & 68.8 & 49.0 \\
pdf-inspector (OCR, forced) & 78.8 & 52.4 & 64.1 & 49.0 \\
MarkItDown & 59.6 & 18.6 & 44.9 & 5.9 \\
pdftext $^\diamond$ & 93.2 & 27.5 & 71.3 & 5.9 \\
pdftotext & 87.2 & 27.7 & 69.8 & 5.9 \\
\midrule
Indra OCR $^\diamond$ & 93.8 & 70.8 & 83.4 & 65.6 \\
Tesseract & 73.8 & 42.2 & 56.5 & 37.9 \\
chandra-ocr-2 $^\diamond$ & 92.9 & 82.7 & 90.1 & 78.8 \\
\bottomrule
\end{tabular}
\caption{Text-family pass rates (\%) of local parsers, split by the answer's source and by whether the page has a text layer.}
\label{tab:textlayer}
\end{table}

\FloatBarrier
\subsection{Layout by kind}
\label{app:layoutkinds}
Each layout test asks for one specified kind of block over a place on the page. \Cref{tab:layoutkinds} splits the \code{layout\_kind} pass rate of each system with a headline by the \lkNKinds{} kinds that have tests, \lkTestsAll{} tests in all. The three core kinds (heading, text, table) are also scored together. A zero in a white cell means the system has a block type for the kind but did not emit it on these pages.

\begin{table}[p]
\centering
\scriptsize
\setlength{\tabcolsep}{1.8pt}
\expandafter\tabular\expandafter{\lkColSpec}
\toprule
System & Text & Heading & Table & Caption & Equation & Footnote & \makecell{Page\\furn.} & Figure & List & Code & \makecell{Core\\kinds} & All \\
\midrule
Gemini 4 Argon & 97.5 & 95.5 & 97.0 & 94.2 & 98.9 & 97.6 & 92.4 & 98.1 & 100.0 & 91.7 & 96.8 & 96.5 \\
Gemini 4 Carbon & 96.3 & 94.4 & 95.3 & 93.9 & 98.3 & 95.8 & 90.9 & 97.1 & 100.0 & 100.0 & 95.5 & 95.3 \\
Datalab accurate $^\diamond$ & 98.6 & 89.9 & 97.8 & 89.7 & 98.9 & 69.4 & 91.9 & 96.2 & 66.7 & 0.0 & 95.9 & 90.9 \\
Datalab balanced $^\diamond$ & 98.6 & 89.8 & 98.0 & 89.7 & 98.9 & 69.4 & 91.9 & 95.9 & 66.7 & 0.0 & 95.9 & 90.9 \\
Datalab fast $^\diamond$ & 98.5 & 92.6 & 97.5 & 90.4 & 98.5 & 65.8 & 91.6 & 97.5 & 66.7 & 0.0 & 96.5 & 90.7 \\
Gemini 4 Hydrogen & 95.2 & 89.3 & 94.2 & 95.5 & 99.1 & 88.0 & 91.6 & 97.1 & 100.0 & 100.0 & 93.3 & 93.1 \\
Gemini 3.8 Flash $^*$ & 90.5 & 80.1 & 91.3 & 84.8 & 95.0 & 53.3 & 84.9 & 89.8 & 100.0 & 91.7 & 87.7 & 82.4 \\
Claude Opus 5.5 $^*$ & 83.6 & 64.8 & 91.5 & 79.4 & 69.0 & 40.4 & 65.9 & 93.7 & 66.7 & 100.0 & 80.0 & 72.2 \\
LlamaParse & 93.9 & 78.7 & 93.3 & 79.1 & 88.3 & 51.6 & 78.1 & 93.0 & 0.0 & 66.7 & 89.4 & 81.5 \\
Claude Sonnet 5.5 $^*$ & 75.7 & 69.6 & 88.2 & 59.0 & 69.8 & 60.5 & 57.5 & 80.6 & 66.7 & 91.7 & 76.9 & 70.8 \\
GPT-6.2 Sol & 82.3 & 70.3 & 80.5 & 74.9 & 70.3 & 44.3 & 80.2 & 79.0 & 66.7 & 75.0 & 78.4 & 72.3 \\
chandra-ocr-2 $^\diamond$ & 98.5 & 90.8 & 95.9 & 89.2 & 99.3 & 58.3 & 92.1 & 97.8 & 66.7 & 0.0 & 95.6 & 89.0 \\
Gemini 4 Neon & 94.2 & 79.0 & 89.2 & 94.8 & 99.1 & 62.7 & 90.0 & 95.6 & 66.7 & 100.0 & 88.6 & 86.2 \\
dots.mocr & 95.3 & 82.0 & 88.5 & 90.6 & 97.2 & 48.7 & 75.6 & 93.3 & 66.7 & \textcolor{black!45}{0.0} & 89.8 & 82.5 \\
PaddleOCR-VL-1.8 & 95.3 & 81.1 & 94.9 & 86.8 & 96.1 & 78.6 & 89.3 & 93.3 & 0.0 & 91.7 & 91.1 & 89.1 \\
Surya OCR 2.5 $^\diamond$ & 97.9 & 92.1 & 95.8 & 89.5 & 98.5 & 43.1 & 92.8 & 95.2 & 33.3 & 0.0 & 95.7 & 86.5 \\
Claude Haiku 5.5 & 66.8 & 68.5 & 89.0 & 65.7 & 59.4 & 52.6 & 72.5 & 85.7 & 100.0 & 83.3 & 72.5 & 68.5 \\
OCRia-1 (grounded) & 95.4 & 86.4 & 95.3 & 79.1 & 95.7 & 69.1 & 86.4 & 87.3 & 66.7 & 58.3 & 92.8 & 87.3 \\
MinerU2.5-Pro & 96.5 & 78.5 & 95.9 & 93.7 & 96.1 & 68.8 & 90.0 & 94.0 & 0.0 & 91.7 & 91.2 & 88.1 \\
Infinity-Parser2-Pro & 96.2 & 86.7 & 92.9 & 85.7 & 98.7 & 41.9 & 90.0 & 94.3 & \textcolor{black!45}{0.0} & \textcolor{black!45}{0.0} & 92.7 & 84.1 \\
GPT-6 Luna & 84.8 & 72.6 & 90.1 & 80.0 & 79.0 & 67.2 & 81.1 & 93.3 & 100.0 & 91.7 & 82.5 & 80.1 \\
Extend & 97.3 & 80.5 & 97.0 & 0.0 & 97.8 & \textcolor{black!45}{0.0} & 81.6 & 94.3 & \textcolor{black!45}{0.0} & \textcolor{black!45}{0.0} & 92.4 & 70.2 \\
Mistral OCR 4.1 & 96.5 & 83.3 & 93.0 & 90.1 & 96.5 & \textcolor{black!45}{0.0} & 91.2 & 91.7 & 66.7 & 100.0 & 91.9 & 77.3 \\
Surya OCR 2 $^\diamond$ & 96.7 & 86.6 & 92.3 & 88.6 & 98.0 & 33.7 & 91.7 & 93.7 & 33.3 & 0.0 & 92.7 & 83.1 \\
MiniCPM-OCR-1.0 & 91.3 & 77.2 & 94.7 & 85.2 & 96.7 & 67.0 & 85.0 & 91.7 & \textcolor{black!45}{0.0} & 100.0 & 88.0 & 85.0 \\
Reducto & 98.3 & 90.6 & 96.7 & \textcolor{black!45}{0.0} & \textcolor{black!45}{0.0} & \textcolor{black!45}{0.0} & 91.2 & 98.4 & 100.0 & \textcolor{black!45}{0.0} & 95.7 & 65.9 \\
OvisOCR3 & 93.7 & 70.6 & 89.9 & 86.5 & 97.6 & 45.6 & 87.6 & 92.7 & \textcolor{black!45}{0.0} & 100.0 & 86.1 & 81.0 \\
PaddleOCR-VL-1.6 & 95.2 & 76.7 & 94.8 & 85.2 & 97.0 & 67.5 & 84.3 & 90.2 & \textcolor{black!45}{0.0} & 100.0 & 89.8 & 85.9 \\
Azure & 97.4 & 76.4 & 93.3 & \textcolor{black!45}{0.0} & 95.2 & 0.0 & 88.5 & 94.0 & \textcolor{black!45}{0.0} & \textcolor{black!45}{0.0} & 90.4 & 69.5 \\
LightOnOCR-3-4B & 94.5 & 69.9 & 89.4 & 80.7 & 95.2 & 20.3 & 77.8 & 87.6 & 66.7 & 66.7 & 86.2 & 75.1 \\
OXR-1.0 & 95.9 & 74.2 & 90.0 & 84.8 & 95.2 & 27.9 & 88.1 & 95.9 & \textcolor{black!45}{0.0} & 100.0 & 88.3 & 79.2 \\
GPT-6.1 Terra & 49.4 & 36.9 & 50.1 & 35.0 & 38.0 & 19.9 & 43.4 & 51.1 & 66.7 & 58.3 & 46.0 & 40.4 \\
LightOnOCR-3-0.8B & 93.3 & 67.9 & 84.4 & 79.4 & 95.2 & 20.4 & 76.1 & 86.7 & 0.0 & 83.3 & 83.9 & 73.6 \\
Datalab lite $^\diamond$ & 93.7 & 84.0 & 89.4 & 61.9 & 0.0 & 5.3 & 69.7 & 0.0 & 66.7 & 0.0 & 89.9 & 61.0 \\
Infinity-Parser2-Flash & 94.9 & 79.1 & 85.3 & 85.0 & 97.8 & 21.1 & 83.3 & 90.2 & \textcolor{black!45}{0.0} & \textcolor{black!45}{0.0} & 88.1 & 77.3 \\
Unlimited-OCR 2 & 94.7 & 71.2 & 85.6 & 27.8 & 97.4 & 24.8 & 87.3 & 88.6 & 0.0 & 41.7 & 85.8 & 72.9 \\
GLM-OCR & 94.6 & 65.9 & 87.8 & 84.8 & 96.7 & 49.4 & 83.8 & 93.0 & \textcolor{black!45}{0.0} & 100.0 & 84.7 & 80.3 \\
Granite-Docling & 98.0 & 84.6 & 92.6 & 73.3 & 98.0 & 33.1 & 0.2 & 90.2 & 66.7 & 58.3 & 92.9 & 73.4 \\
Nemotron 3.5 Parse & 94.3 & 61.0 & 80.6 & 81.8 & 93.1 & 38.4 & 79.9 & 82.2 & 0.0 & 0.0 & 81.5 & 75.1 \\
Unlimited-OCR & 94.7 & 64.9 & 85.8 & 29.1 & 95.2 & 12.8 & 82.6 & 86.3 & 0.0 & 16.7 & 84.0 & 69.3 \\
MonkeyOCR & 94.5 & 78.5 & 92.6 & 0.0 & 97.0 & 0.0 & 83.8 & 88.9 & 0.0 & 0.0 & 89.5 & 68.5 \\
Indra OCR $^\diamond$ & 94.2 & 74.9 & 91.4 & 52.0 & \textcolor{black!45}{0.0} & 6.8 & 81.9 & \textcolor{black!45}{0.0} & 66.7 & \textcolor{black!45}{0.0} & 88.0 & 60.6 \\
LiteParse (OCRia-nano-1.5) & 97.3 & 64.2 & 83.8 & 0.0 & 0.0 & 0.0 & 79.9 & 35.2 & 0.0 & 0.0 & 84.6 & 55.5 \\
Docling (formula) & 93.3 & 77.8 & 86.7 & 78.7 & 91.8 & 56.4 & 80.7 & 93.7 & 66.7 & 66.7 & 87.3 & 81.7 \\
Docling & 93.3 & 77.8 & 86.7 & 78.7 & 91.8 & 56.4 & 80.7 & 93.7 & 66.7 & 66.7 & 87.3 & 81.7 \\
HunyuanOCR-1.5 & 83.7 & 68.5 & 76.2 & 63.7 & 85.5 & 28.9 & 80.0 & 76.5 & 0.0 & 0.0 & 77.6 & 69.3 \\
DeepSeek-OCR-2 & 94.2 & 73.0 & 86.4 & 79.8 & 97.6 & 0.0 & 0.0 & 88.6 & 0.0 & 0.0 & 86.3 & 64.6 \\
LiteParse (ocria-nano) & 94.7 & 57.6 & 80.1 & \textcolor{black!45}{0.0} & \textcolor{black!45}{0.0} & \textcolor{black!45}{0.0} & 80.2 & 35.9 & 0.0 & 0.0 & 80.6 & 53.4 \\
PyMuPDF4LLM (OCR) & 89.0 & 42.4 & 70.0 & 57.0 & 62.7 & 1.9 & 71.1 & 79.7 & 66.7 & \textcolor{black!45}{0.0} & 71.1 & 58.7 \\
PP-StructureV3 & 75.0 & 16.4 & 90.9 & 20.6 & 55.7 & 9.3 & 1.0 & 87.6 & 0.0 & 50.0 & 61.8 & 45.5 \\
PyMuPDF4LLM & 51.5 & 30.0 & 53.2 & 57.4 & 46.0 & 1.9 & 62.3 & 67.3 & 66.7 & \textcolor{black!45}{0.0} & 45.7 & 42.1 \\
LiteParse (Tesseract) & 74.0 & 31.5 & 37.6 & \textcolor{black!45}{0.0} & \textcolor{black!45}{0.0} & \textcolor{black!45}{0.0} & 0.0 & 32.7 & 0.0 & 0.0 & 53.2 & 30.7 \\
LiteParse & 46.8 & 19.6 & 33.3 & \textcolor{black!45}{0.0} & \textcolor{black!45}{0.0} & \textcolor{black!45}{0.0} & 0.0 & 32.7 & 0.0 & 0.0 & 35.8 & 21.2 \\
OpenDataLoader & 50.8 & 19.3 & 12.3 & 7.4 & \textcolor{black!45}{0.0} & \textcolor{black!45}{0.0} & 0.0 & 65.1 & 0.0 & \textcolor{black!45}{0.0} & 32.7 & 21.7 \\
\midrule
Tests & 1{,}614 & 976 & 789 & 446 & 461 & 992 & 581 & 315 & 3 & 12 & 3{,}379 & 6{,}189 \\
\bottomrule
\endtabular
\caption{Pass rate (\%) of layout tests by kind, for the systems with a headline, sorted as in \cref{tab:leaderboard}. The last row counts the tests of each kind. All: the pass rate over all \code{layout\_kind} tests (the layout score of \cref{tab:leaderboard} also counts \code{layout\_absent}). A system whose output has no block type for a kind fails every test of that kind; grey: the vendor's label set (the scorer's adapter table) has no block type for the kind. Systems without an adapter are not marked. A rate over few tests is coarse. OCRia-1 (grounded): OCRia-1 with vendor grounding and Docling Heron layout.}
\label{tab:layoutkinds}
\end{table}

\subsection{Tests no model built}
\label{app:clean}
\Cref{tab:clean} backs the comparison of \cref{sec:data}. For every system with a headline, it gives the mean of the text and table pass rates on all tests and on the tests that no model could have built or labeled, the difference with its 95\% interval, and the rank on each set.

{\footnotesize
\begin{longtable}{@{}l r r l r r@{}}
\toprule
System & All & \makecell[r]{No\\model} & \makecell[l]{Difference\\{}[95\% interval]} & \makecell[r]{Rank,\\all} & \makecell[r]{Rank,\\no model} \\
\midrule
\endfirsthead
\toprule
System & All & \makecell[r]{No\\model} & \makecell[l]{Difference\\{}[95\% interval]} & \makecell[r]{Rank,\\all} & \makecell[r]{Rank,\\no model} \\
\midrule
\endhead
\bottomrule
\caption{Text and table pass rates (mean of the two families) on all tests and on the tests that no model could have built or labeled.}\label{tab:clean}
\endlastfoot
Claude Opus 5.5 $^*$ & 93.3 & 91.5 & $-$1.9 [$-$2.1, $-$1.6] & 1 & 2 \\
Datalab accurate $^\diamond$ & 92.5 & 91.5 & $-$1.0 [$-$1.2, $-$0.8] & 2 & 1 \\
Datalab balanced $^\diamond$ & 92.2 & 91.2 & $-$1.0 [$-$1.2, $-$0.8] & 3 & 3 \\
Claude Sonnet 5.5 $^*$ & 92.1 & 89.1 & $-$3.0 [$-$3.3, $-$2.7] & 4 & 5 \\
Datalab fast $^\diamond$ & 91.5 & 90.3 & $-$1.1 [$-$1.4, $-$0.9] & 5 & 4 \\
Gemini 4 Carbon & 91.4 & 88.6 & $-$2.8 [$-$3.1, $-$2.4] & 6 & 6 \\
GPT-6.2 Sol & 91.1 & 88.3 & $-$2.8 [$-$3.2, $-$2.4] & 7 & 7 \\
Gemini 4 Argon & 90.9 & 88.1 & $-$2.8 [$-$3.1, $-$2.4] & 8 & 8 \\
Gemini 3.8 Flash $^*$ & 89.2 & 84.4 & $-$4.8 [$-$5.2, $-$4.4] & 9 & 11 \\
LlamaParse (Agentic Plus) & 88.3 & 86.5 & $-$1.8 [$-$2.1, $-$1.5] & 10 & 9 \\
Gemini 4 Hydrogen & 88.0 & 84.6 & $-$3.4 [$-$3.8, $-$3.0] & 11 & 10 \\
GPT-6.1 Terra & 87.5 & 83.5 & $-$3.9 [$-$4.4, $-$3.5] & 12 & 13 \\
Claude Haiku 5.5 & 86.5 & 83.7 & $-$2.8 [$-$3.2, $-$2.4] & 13 & 12 \\
Extend (performance engine 2.1, agentic) & 83.7 & 79.6 & $-$4.1 [$-$4.5, $-$3.7] & 14 & 16 \\
chandra-ocr-2 $^\diamond$ & 83.1 & 80.2 & $-$2.9 [$-$3.3, $-$2.5] & 15 & 15 \\
dots.mocr & 82.6 & 80.5 & $-$2.1 [$-$2.6, $-$1.7] & 16 & 14 \\
Reducto (R-1, agentic) & 82.5 & 78.7 & $-$3.8 [$-$4.3, $-$3.4] & 17 & 17 \\
Gemini 4 Neon & 81.6 & 77.5 & $-$4.1 [$-$4.6, $-$3.5] & 18 & 18 \\
Mistral OCR 4.1 & 80.0 & 76.2 & $-$3.9 [$-$4.3, $-$3.4] & 19 & 21 \\
GPT-6 Luna & 80.0 & 75.6 & $-$4.5 [$-$4.9, $-$4.0] & 20 & 24 \\
PaddleOCR-VL-1.8 & 79.6 & 76.4 & $-$3.2 [$-$3.6, $-$2.7] & 21 & 20 \\
Surya OCR 2.5 $^\diamond$ & 79.4 & 76.6 & $-$2.8 [$-$3.2, $-$2.4] & 22 & 19 \\
Infinity-Parser2-Pro & 79.1 & 75.6 & $-$3.5 [$-$4.0, $-$3.0] & 23 & 23 \\
Azure Document Intelligence (prebuilt-layout) & 78.8 & 75.9 & $-$3.0 [$-$3.4, $-$2.5] & 24 & 22 \\
OCRia-1 (+ vendor grounding, Docling Heron) & 78.8 & 74.7 & $-$4.0 [$-$4.5, $-$3.5] & 25 & 27 \\
MinerU2.5-Pro & 77.9 & 74.9 & $-$3.1 [$-$3.6, $-$2.6] & 26 & 26 \\
Surya OCR 2 $^\diamond$ & 76.8 & 74.5 & $-$2.3 [$-$2.7, $-$1.9] & 27 & 28 \\
Datalab lite $^\diamond$ & 76.5 & 75.4 & $-$1.2 [$-$1.6, $-$0.7] & 28 & 25 \\
MiniCPM-OCR-1.0 & 74.9 & 71.4 & $-$3.5 [$-$4.0, $-$3.0] & 29 & 29 \\
LightOnOCR-3-4B & 74.7 & 70.4 & $-$4.2 [$-$4.7, $-$3.7] & 30 & 30 \\
OvisOCR3 & 74.7 & 70.2 & $-$4.5 [$-$5.0, $-$4.0] & 31 & 31 \\
LightOnOCR-3-0.8B & 73.6 & 69.5 & $-$4.2 [$-$4.7, $-$3.7] & 32 & 33 \\
OXR-1.0 & 72.3 & 69.6 & $-$2.6 [$-$3.2, $-$2.1] & 33 & 32 \\
PaddleOCR-VL-1.6 & 72.2 & 68.8 & $-$3.4 [$-$3.9, $-$2.9] & 34 & 34 \\
Indra OCR $^\diamond$ & 69.2 & 67.0 & $-$2.2 [$-$2.6, $-$1.7] & 35 & 35 \\
LiteParse (OCRia-nano-1.5) & 68.4 & 65.9 & $-$2.5 [$-$3.0, $-$2.0] & 36 & 36 \\
Infinity-Parser2-Flash & 68.4 & 64.5 & $-$3.9 [$-$4.4, $-$3.4] & 37 & 38 \\
Unlimited-OCR 2 & 68.3 & 64.3 & $-$3.9 [$-$4.4, $-$3.4] & 38 & 39 \\
Nemotron 3.5 Parse & 67.7 & 63.8 & $-$3.8 [$-$4.4, $-$3.3] & 39 & 40 \\
Granite-Docling & 67.5 & 65.0 & $-$2.5 [$-$3.0, $-$1.9] & 40 & 37 \\
Unlimited-OCR & 65.8 & 62.3 & $-$3.6 [$-$4.1, $-$3.0] & 41 & 41 \\
MonkeyOCR & 65.7 & 62.2 & $-$3.5 [$-$4.1, $-$3.0] & 42 & 42 \\
GLM-OCR & 65.5 & 61.9 & $-$3.6 [$-$4.1, $-$3.1] & 43 & 43 \\
HunyuanOCR-1.5 & 59.6 & 55.4 & $-$4.2 [$-$4.8, $-$3.7] & 44 & 46 \\
LiteParse (ocria-nano) & 59.5 & 56.7 & $-$2.8 [$-$3.3, $-$2.3] & 45 & 44 \\
DeepSeek-OCR-2 & 58.2 & 56.1 & $-$2.1 [$-$2.7, $-$1.5] & 46 & 45 \\
Docling (formula) & 57.4 & 53.1 & $-$4.3 [$-$4.8, $-$3.8] & 47 & 47 \\
Docling & 56.6 & 51.7 & $-$4.9 [$-$5.4, $-$4.3] & 48 & 48 \\
PP-StructureV3 & 44.2 & 43.8 & $-$0.4 [$-$0.9, 0.1] & 49 & 49 \\
PyMuPDF4LLM (OCR) & 40.0 & 36.8 & $-$3.2 [$-$3.7, $-$2.7] & 50 & 50 \\
PyMuPDF4LLM & 35.1 & 34.7 & $-$0.4 [$-$0.9, 0.2] & 51 & 51 \\
LiteParse (Tesseract) & 34.6 & 31.5 & $-$3.1 [$-$3.6, $-$2.6] & 52 & 52 \\
LiteParse & 29.2 & 29.1 & $-$0.1 [$-$0.6, 0.4] & 53 & 53 \\
OpenDataLoader & 24.1 & 22.5 & $-$1.5 [$-$2.0, $-$1.1] & 54 & 54 \\
\end{longtable}
}

\FloatBarrier
\subsection{Failure modes and model scale}
\begin{figure}[ht]
\centering
\includegraphics[width=0.6\linewidth]{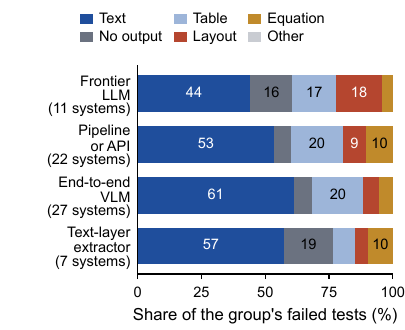}
\caption{Share of failed tests by kind and system group (number of systems in parentheses). A group's failures are pooled over its systems. The grouping is by architecture: frontier LLMs, pipelines and vendor APIs, end-to-end open VLMs, and extractors of a PDF's text layer. A page for which a system returns no output fails all its tests.}
\label{fig:failures}
\end{figure}

Text failures dominate every system group, and a missing output is the largest category for some systems (\cref{fig:failures}).

\begin{figure}[ht]
\centering
\includegraphics[width=0.6\linewidth]{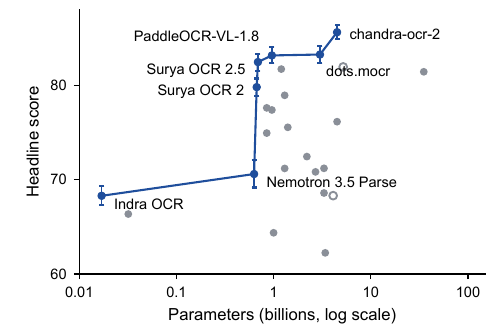}
\caption{Headline against parameter count for the open-weight systems with a headline that state one. Parameters are the vendor-stated totals. Hollow points are pipelines whose count covers only their recognition models (MonkeyOCR and OCRia-1 grounded); they are left off the frontier. The line joins the systems that no smaller system matches, with 95\% intervals: \genParamFrontier{}.}
\label{fig:params}
\end{figure}

Among open-weight systems that state a parameter count, the headline rises with size only up to a small frontier (\cref{fig:params}).

\subsection{Uncertainty}
\label{sec:tiers}
\OPB{} has \nDocs{} documents, but tests on one document fail together, so the effective sample is smaller than the test count.
Between-document variation explains a third to a half of the pass/fail variance for strong systems (median $\eta^2$ of \fpEtaSqText{} for text, \fpEtaSqTables{} for tables and \fpEtaSqLayout{} for layout). Weighting documents by test count leaves \fpEffDocsText, \fpEffDocsTables{} and \fpEffDocsLayout{} effective documents for the three families. Document-clustered standard errors are \fpSeRatioMin--\fpSeRatioMax{} times the naive ones that treat tests as independent.
A cluster bootstrap over documents, with the same \genTierDraws{} resamples for every system, gives 95\% intervals of $\pm\genTierHalfMin$ to $\pm\genTierHalfMax$ headline points. A rotated or rebuilt copy of a page and its source page form one cluster, since they share their content.
Of the \genTierAdjTotal{} gaps between adjacent headline ranks, \genTierAdjSig{} have a paired 95\% interval that excludes zero, and of all \genTierPairsTotal{} system pairs, \genTierPairsSig{} do. These counts describe single comparisons and are not adjusted for multiple comparisons; adjacent pairs are also chosen after the systems are ranked. For the family of all pairs, each paired gap has a two-sided bootstrap $p$-value $2(\min(k_{\le},k_{\ge})+1)/(B+1)$ from $B=\genTierPDraws$ further document resamples, where $k_{\le}$ and $k_{\ge}$ count the draws with the gap at most and at least zero, and Holm's step-down procedure at a family-wise level of 5\% is applied over all pairs. Then \genTierAdjSigHolm{} adjacent gaps and \genTierPairsSigHolm{} pairs remain separated. The headline statements of the paper use these corrected counts.
Because bands chain, a system can also trade places with one that is not its neighbor; the interval of each system's rank over the same draws (\cref{tab:leaderboard}) shows how far it can move. We resample documents rather than tests, following \citet{bates2026readbenchmark}.
The paired interval of Gemini 4 Argon and Carbon includes zero, as do those of most neighbors in the middle of the table.
Rankings on two random halves of the documents agree at $\tau_b = \genSplitHalfTau$ (\genSplitHalfLo{} to \genSplitHalfHi).
These intervals cover only the sampling of documents, not run-to-run variation of stochastic systems, which we have not measured.
The scorer ships the tools behind these statements: \code{opb intervals} computes cluster-bootstrap intervals and \code{opb compare} paired gaps on shared documents.

\FloatBarrier
\subsection{Each family on its own}
\label{sec:families}
The headline is a macro average, so each family's weaknesses reach it at full weight. \Cref{tab:families} applies the checks of \cref{sec:tiers} to each family separately, with the same bootstrap draws.
Tables separate the fewest neighbors (\fpAdjSigTables{} of \fpAdjTotal) and the fewest system pairs (\fpPairSigTables{} of \fpPairTotal). Layout spreads the top \fpTopN{} systems most (SD \fpSdTopLayout{} points, against \fpSdAllLayout{} over all systems), so among them it explains \fpEffWeightTopLayout\% of the headline's variance against \fpEffWeightAllLayout\% overall.

\begin{table}[ht]
\centering
\small
\begin{tabular}{@{}l r r r r@{}}
\toprule
 & Text & Tables & Layout & Headline \\
\midrule
Tests & \fpTestsText & \fpTestsTables & \fpTestsLayout & \fpTestsHeadline \\
Document clusters & \fpDocsText & \fpDocsTables & \fpDocsLayout & \fpDocsHeadline \\
Half-width, median / max & \fpHalfMedText{} / \fpHalfMaxText & \fpHalfMedTables{} / \fpHalfMaxTables & \fpHalfMedLayout{} / \fpHalfMaxLayout & \fpHalfMedHeadline{} / \fpHalfMaxHeadline \\
Neighbors separated (of \fpAdjTotal) & \fpAdjSigText & \fpAdjSigTables & \fpAdjSigLayout & \fpAdjSigHeadline \\
All pairs separated (of \fpPairTotal) & \fpPairSigText & \fpPairSigTables & \fpPairSigLayout & \fpPairSigHeadline \\
SD across systems, all / top \fpTopN & \fpSdAllText{} / \fpSdTopText & \fpSdAllTables{} / \fpSdTopTables & \fpSdAllLayout{} / \fpSdTopLayout & \fpSdAllHeadline{} / \fpSdTopHeadline \\
Effective weight, all / top \fpTopN{} (\%) & \fpEffWeightAllText{} / \fpEffWeightTopText & \fpEffWeightAllTables{} / \fpEffWeightTopTables & \fpEffWeightAllLayout{} / \fpEffWeightTopLayout & 100 \\
\bottomrule
\end{tabular}
\caption{Each family on its own (\fpNSystems{} headline systems, \fpDraws{} document-level bootstrap draws). Half-widths are of 95\% intervals, in points. Effective weight is the family's share of the variance of the headline across systems.}
\label{tab:families}
\end{table}

\FloatBarrier
\subsection{Weighting sensitivity}
\label{sec:weighting}
\begin{figure}[!ht]
\centering
\includegraphics[width=\linewidth]{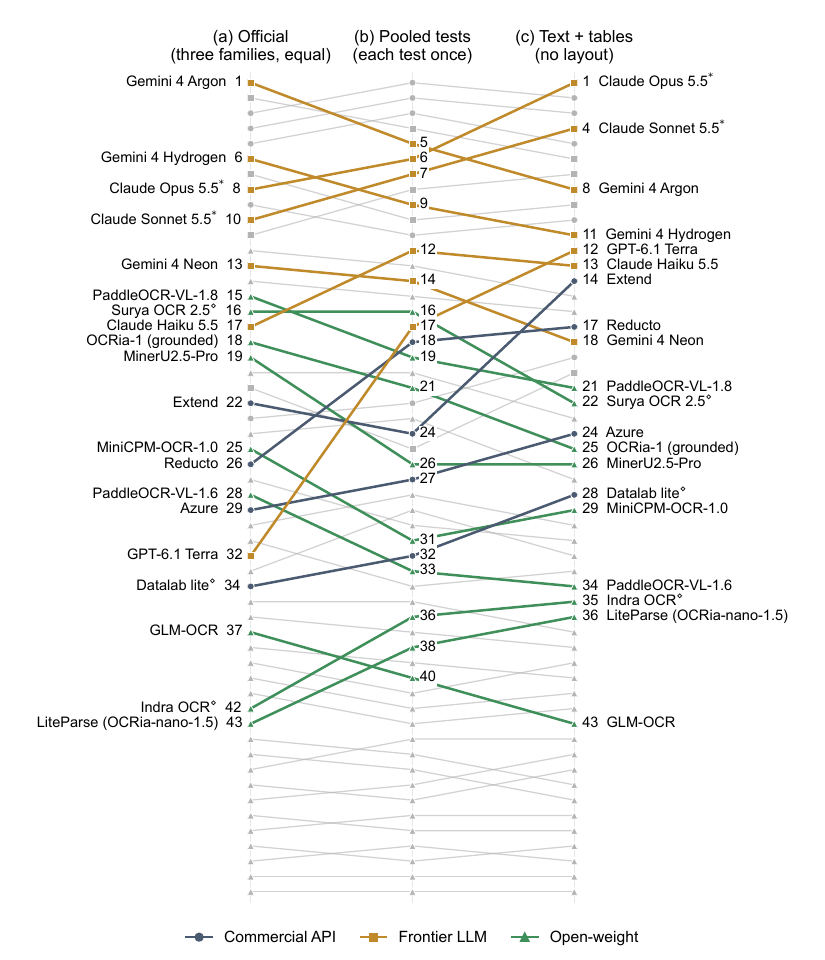}
\caption{Rank under (a) the official headline, the mean of three families; (b) all tests pooled; (c) text and tables only. Every headline system is drawn; those that move at least five places from their official rank in (b) or (c) are colored by group and labeled, the others grey; \cref{tab:weighting} ranks all headline systems.}
\label{fig:weighting}
\end{figure}
\Cref{tab:weighting} reranks the \genNHeadlineSystems{} headline systems under three alternatives to the official aggregation of \cref{sec:opb}. Against the official ranking, Kendall $\tau_b$ is $\genTauB$ when all tests are pooled, $\genTauC$ without layout and $\genTauF$ when each family is averaged over suites, against $\genTauNoiseA$ across document resamples; under pooled scoring, \genFlipB{} of the \genNResolvedA{} pairs that the official headline separates reverse. Without layout, \genMoveRise{} rise, while \genMoveFall{} fall. Three suites hold \genSuiteTopThreeN{} tests (\genSuiteTopThreePct\% of the headline tests).
Each family score pools its tests, so a suite counts in proportion to its tests. Averaging each family over its suites instead (each suite with at least 30 tests in the family counting once; \genNSuiteCellsText{} text, \genNSuiteCellsTables{} table and \genNSuiteCellsLayout{} layout suites) moves systems by up to \genMaxRankShiftF{} places. Within families, $\tau$ is \genTauSuiteText{} for text, \genTauSuiteTables{} for tables and \genTauSuiteLayout{} for layout. On average, pooled score minus suite mean is \genSuiteGapText{} points for text, \genSuiteGapTables{} for tables and \genSuiteGapLayout{} for layout, so the largest text and table suites are easier than the rest and the largest layout suites harder.

\begin{table}[!htp]
\centering
\scriptsize
\begin{tabular}{@{}l r r r r r r@{}}
\toprule
 & \multicolumn{2}{c}{Score} & \multicolumn{4}{c}{Rank} \\
\cmidrule(lr){2-3}\cmidrule(l){4-7}
System & (a) & (d) & (a) & (b) & (c) & (d) \\
\midrule
\input{tables/gen-final/weighting_rows}
\end{tabular}
\caption{Score under the official headline (a) and the per-suite headline (d), and rank of each headline system under alternative aggregations. (a) the official headline, the mean of the three family scores; (b) all tests pooled; (c) text and tables only; (d) the mean of three family scores, each the mean pass rate over suites. Kendall $\tau$ against (a): \genTauB, \genTauC{} and \genTauF.}
\label{tab:weighting}
\end{table}

\subsection{Slices}
\label{app:slices}
\begin{figure}[!tb]
\centering
\includegraphics[width=0.85\linewidth]{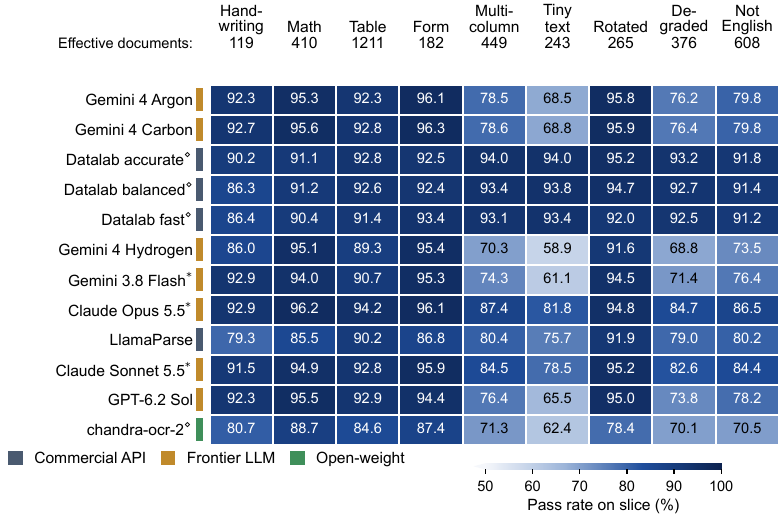}
\caption{Pass rates on nine tagged slices (layout tests excluded) for the 12 highest-ranked systems, ordered by headline; \cref{tab:slices} gives every headline system. Column headers give each slice's effective number of documents; the handwriting slice, with \genSliceHandwritingEff, and the form slice, with \genSliceFormEff, are uncertain by several points. Color runs linearly from 50 to 100 and clips below 50; the numbers in the cells are exact.}
\label{fig:slices}
\end{figure}
\Cref{tab:slices} gives pass rates on the nine hard slices defined by the content tags (\cref{app:construction}); \cref{fig:slices} shows them for the highest-ranked systems.

\begin{table}[!htp]
\centering
\scriptsize
\setlength{\tabcolsep}{3.5pt}
\begin{tabular}{@{}l r r r r r r r r r@{}}
\toprule
System & HW & Math & Table & Form & MCol & Tiny & Rot. & Degr. & non-En \\
\midrule
\input{tables/gen-final/slices_rows}
\end{tabular}
\caption{Pass rates (\%) on tagged slices for the headline systems, ordered by headline: handwriting, math, table, form, multi-column, tiny text, rotated, degraded, and not English. Layout tests are excluded. The last two rows give each slice's test count and its effective number of documents.}
\label{tab:slices}
\end{table}

%% file: tables/gen-final/weighting_rows.tex
Gemini 4 Argon & 92.8 & 90.6 & 1 & 5 & 8 & 1 \\
Gemini 4 Carbon & 92.8 & 90.6 & 2 & 4 & 6 & 2 \\
Datalab accurate $^\diamond$ & 92.4 & 89.9 & 3 & 1 & 2 & 3 \\
Datalab balanced $^\diamond$ & 92.2 & 89.4 & 4 & 2 & 3 & 5 \\
Datalab fast $^\diamond$ & 91.7 & 89.6 & 5 & 3 & 5 & 4 \\
Gemini 4 Hydrogen & 89.7 & 87.6 & 6 & 9 & 11 & 6 \\
Gemini 3.8 Flash $^*$ & 87.5 & 86.5 & 7 & 10 & 9 & 8 \\
Claude Opus 5.5 $^*$ & 87.5 & 86.9 & 8 & 6 & 1 & 7 \\
LlamaParse (Agentic Plus) & 86.8 & 82.2 & 9 & 11 & 10 & 13 \\
Claude Sonnet 5.5 $^*$ & 86.3 & 85.9 & 10 & 7 & 4 & 9 \\
GPT-6.2 Sol & 86.2 & 85.7 & 11 & 8 & 7 & 10 \\
chandra-ocr-2 $^\diamond$ & 85.6 & 82.8 & 12 & 13 & 15 & 12 \\
Gemini 4 Neon & 83.3 & 84.3 & 13 & 14 & 18 & 11 \\
dots.mocr & 83.3 & 77.3 & 14 & 15 & 16 & 20 \\
PaddleOCR-VL-1.8 & 83.2 & 77.4 & 15 & 19 & 21 & 19 \\
Surya OCR 2.5 $^\diamond$ & 82.5 & 79.1 & 16 & 16 & 22 & 15 \\
Claude Haiku 5.5 & 82.0 & 78.9 & 17 & 12 & 13 & 16 \\
OCRia-1 (+ vendor grounding, Docling Heron) & 82.0 & 77.5 & 18 & 21 & 25 & 18 \\
MinerU2.5-Pro & 81.7 & 75.7 & 19 & 26 & 26 & 25 \\
Infinity-Parser2-Pro & 81.4 & 77.3 & 20 & 20 & 23 & 21 \\
GPT-6 Luna & 81.0 & 76.8 & 21 & 25 & 20 & 22 \\
Extend (performance engine 2.1, agentic) & 80.6 & 80.0 & 22 & 24 & 14 & 14 \\
Mistral OCR 4.1 & 80.3 & 76.0 & 23 & 22 & 19 & 24 \\
Surya OCR 2 $^\diamond$ & 79.8 & 76.1 & 24 & 23 & 27 & 23 \\
MiniCPM-OCR-1.0 & 78.9 & 72.6 & 25 & 31 & 29 & 31 \\
Reducto (R-1, agentic) & 78.7 & 78.8 & 26 & 18 & 17 & 17 \\
OvisOCR3 & 77.6 & 73.2 & 27 & 30 & 31 & 29 \\
PaddleOCR-VL-1.6 & 77.4 & 69.8 & 28 & 33 & 34 & 32 \\
Azure Document Intelligence (prebuilt-layout) & 77.4 & 74.5 & 29 & 27 & 24 & 28 \\
LightOnOCR-3-4B & 76.1 & 75.7 & 30 & 28 & 30 & 26 \\
OXR-1.0 & 75.5 & 69.7 & 31 & 34 & 33 & 34 \\
GPT-6.1 Terra & 75.0 & 75.3 & 32 & 17 & 12 & 27 \\
LightOnOCR-3-0.8B & 74.9 & 73.1 & 33 & 29 & 32 & 30 \\
Datalab lite $^\diamond$ & 73.1 & 64.0 & 34 & 32 & 28 & 40 \\
Infinity-Parser2-Flash & 72.4 & 69.7 & 35 & 35 & 37 & 33 \\
Unlimited-OCR 2 & 71.2 & 65.3 & 36 & 37 & 38 & 38 \\
GLM-OCR & 71.2 & 68.8 & 37 & 40 & 43 & 35 \\
Granite-Docling & 70.8 & 66.6 & 38 & 39 & 40 & 36 \\
Nemotron 3.5 Parse & 70.6 & 65.7 & 39 & 41 & 39 & 37 \\
Unlimited-OCR & 68.6 & 64.0 & 40 & 42 & 41 & 39 \\
MonkeyOCR & 68.3 & 62.8 & 41 & 43 & 42 & 41 \\
Indra OCR $^\diamond$ & 68.3 & 61.2 & 42 & 36 & 35 & 42 \\
LiteParse (OCRia-nano-1.5) & 66.3 & 60.3 & 43 & 38 & 36 & 43 \\
Docling (formula) & 66.3 & 59.0 & 44 & 45 & 47 & 45 \\
Docling & 65.8 & 58.6 & 45 & 46 & 48 & 46 \\
HunyuanOCR-1.5 & 64.4 & 59.8 & 46 & 44 & 44 & 44 \\
DeepSeek-OCR-2 & 62.2 & 58.1 & 47 & 48 & 46 & 47 \\
LiteParse (ocria-nano) & 59.7 & 53.3 & 48 & 47 & 45 & 48 \\
PyMuPDF4LLM (OCR) & 48.2 & 44.1 & 49 & 50 & 50 & 50 \\
PP-StructureV3 & 47.4 & 44.8 & 50 & 49 & 49 & 49 \\
PyMuPDF4LLM & 40.5 & 35.2 & 51 & 52 & 51 & 52 \\
LiteParse (Tesseract) & 36.6 & 36.5 & 52 & 51 & 52 & 51 \\
LiteParse & 30.8 & 30.0 & 53 & 53 & 53 & 53 \\
OpenDataLoader & 26.5 & 28.8 & 54 & 54 & 54 & 54 \\
\bottomrule

%% file: tables/gen-final/slices_rows.tex
Gemini 4 Argon & 92.3 & 95.3 & 92.3 & 96.1 & 78.5 & 68.5 & 95.8 & 76.2 & 79.8 \\
Gemini 4 Carbon & 92.7 & 95.6 & 92.8 & 96.3 & 78.6 & 68.8 & 95.9 & 76.4 & 79.8 \\
Datalab accurate $^\diamond$ & 90.2 & 91.1 & 92.8 & 92.5 & 94.0 & 94.0 & 95.2 & 93.2 & 91.8 \\
Datalab balanced $^\diamond$ & 86.3 & 91.2 & 92.6 & 92.4 & 93.4 & 93.8 & 94.7 & 92.7 & 91.4 \\
Datalab fast $^\diamond$ & 86.4 & 90.4 & 91.4 & 93.4 & 93.1 & 93.4 & 92.0 & 92.5 & 91.2 \\
Gemini 4 Hydrogen & 86.0 & 95.1 & 89.3 & 95.4 & 70.3 & 58.9 & 91.6 & 68.8 & 73.5 \\
Gemini 3.8 Flash $^*$ & 92.9 & 94.0 & 90.7 & 95.3 & 74.3 & 61.1 & 94.5 & 71.4 & 76.4 \\
Claude Opus 5.5 $^*$ & 92.9 & 96.2 & 94.2 & 96.1 & 87.4 & 81.8 & 94.8 & 84.7 & 86.5 \\
LlamaParse (Agentic Plus) & 79.3 & 85.5 & 90.2 & 86.8 & 80.4 & 75.7 & 91.9 & 79.0 & 80.2 \\
Claude Sonnet 5.5 $^*$ & 91.5 & 94.9 & 92.8 & 95.9 & 84.5 & 78.5 & 95.2 & 82.6 & 84.4 \\
GPT-6.2 Sol & 92.3 & 95.5 & 92.9 & 94.4 & 76.4 & 65.5 & 95.0 & 73.8 & 78.2 \\
chandra-ocr-2 $^\diamond$ & 80.7 & 88.7 & 84.6 & 87.4 & 71.3 & 62.4 & 78.4 & 70.1 & 70.5 \\
Gemini 4 Neon & 83.5 & 95.3 & 81.7 & 94.7 & 59.9 & 44.5 & 89.3 & 58.9 & 65.5 \\
dots.mocr & 67.9 & 87.8 & 84.8 & 77.4 & 71.8 & 62.9 & 79.8 & 67.7 & 72.0 \\
PaddleOCR-VL-1.8 & 73.1 & 75.1 & 82.1 & 72.9 & 71.2 & 63.8 & 84.4 & 68.3 & 66.4 \\
Surya OCR 2.5 $^\diamond$ & 70.0 & 87.2 & 79.5 & 85.4 & 71.3 & 64.8 & 70.6 & 69.6 & 70.8 \\
Claude Haiku 5.5 & 82.9 & 92.1 & 87.4 & 91.6 & 76.3 & 68.2 & 86.8 & 74.5 & 76.3 \\
OCRia-1 (+ vendor grounding, Docling Heron) & 75.6 & 87.7 & 81.8 & 81.4 & 60.3 & 45.2 & 72.0 & 57.1 & 56.8 \\
MinerU2.5-Pro & 53.0 & 86.9 & 81.0 & 68.8 & 61.2 & 50.7 & 70.0 & 55.9 & 56.9 \\
Infinity-Parser2-Pro & 80.4 & 89.4 & 81.3 & 76.5 & 63.9 & 48.3 & 67.7 & 59.4 & 59.7 \\
GPT-6 Luna & 73.7 & 83.1 & 83.7 & 86.9 & 54.8 & 37.4 & 76.6 & 50.7 & 54.7 \\
Extend (performance engine 2.1, agentic) & 83.5 & 41.8 & 90.7 & 90.4 & 72.3 & 67.7 & 89.4 & 72.5 & 69.5 \\
Mistral OCR 4.1 & 76.3 & 87.5 & 83.0 & 84.0 & 56.3 & 41.5 & 84.7 & 55.4 & 61.8 \\
Surya OCR 2 $^\diamond$ & 65.3 & 86.1 & 76.2 & 78.7 & 69.3 & 64.7 & 61.1 & 69.4 & 70.8 \\
MiniCPM-OCR-1.0 & 56.5 & 84.5 & 79.1 & 70.8 & 53.9 & 40.1 & 68.0 & 50.0 & 48.8 \\
Reducto (R-1, agentic) & 84.2 & 91.2 & 85.1 & 90.6 & 63.8 & 48.2 & 85.6 & 60.8 & 61.6 \\
OvisOCR3 & 62.1 & 88.0 & 78.6 & 80.6 & 50.7 & 33.6 & 75.7 & 46.8 & 48.0 \\
PaddleOCR-VL-1.6 & 53.4 & 77.6 & 74.9 & 65.1 & 56.6 & 46.7 & 69.9 & 53.6 & 52.7 \\
Azure Document Intelligence (prebuilt-layout) & 60.8 & 76.6 & 82.0 & 86.5 & 67.6 & 62.8 & 85.9 & 65.0 & 63.5 \\
LightOnOCR-3-4B & 80.2 & 89.1 & 74.7 & 86.5 & 62.1 & 48.8 & 76.2 & 60.9 & 58.4 \\
OXR-1.0 & 66.5 & 88.7 & 74.9 & 62.9 & 52.6 & 34.6 & 57.4 & 48.5 & 44.7 \\
GPT-6.1 Terra & 91.1 & 92.6 & 90.5 & 93.8 & 64.3 & 47.2 & 92.0 & 61.4 & 66.7 \\
LightOnOCR-3-0.8B & 72.2 & 88.4 & 74.9 & 83.3 & 58.4 & 43.9 & 76.4 & 55.7 & 53.1 \\
Datalab lite $^\diamond$ & 56.6 & 73.8 & 79.1 & 64.8 & 67.0 & 64.9 & 79.9 & 64.0 & 65.8 \\
Infinity-Parser2-Flash & 72.9 & 88.0 & 67.7 & 73.8 & 53.6 & 36.7 & 53.1 & 50.4 & 49.3 \\
Unlimited-OCR 2 & 48.8 & 74.1 & 70.7 & 63.6 & 49.6 & 38.3 & 40.4 & 48.5 & 49.6 \\
GLM-OCR & 56.0 & 85.1 & 67.2 & 59.3 & 44.1 & 26.7 & 62.1 & 40.0 & 40.3 \\
Granite-Docling & 55.4 & 73.4 & 70.8 & 64.5 & 47.4 & 33.0 & 59.9 & 43.4 & 46.3 \\
Nemotron 3.5 Parse & 54.1 & 69.3 & 71.4 & 67.8 & 42.2 & 23.9 & 64.2 & 38.9 & 43.1 \\
Unlimited-OCR & 45.4 & 83.7 & 66.4 & 59.6 & 45.6 & 31.9 & 20.8 & 43.2 & 44.6 \\
MonkeyOCR & 57.1 & 83.8 & 67.9 & 62.0 & 42.8 & 23.6 & 55.6 & 36.2 & 36.3 \\
Indra OCR $^\diamond$ & 44.0 & 62.1 & 70.3 & 59.3 & 63.7 & 62.7 & 73.1 & 60.3 & 64.0 \\
LiteParse (OCRia-nano-1.5) & 44.1 & 60.4 & 70.8 & 64.4 & 58.2 & 55.2 & 73.5 & 54.9 & 57.8 \\
Docling (formula) & 36.6 & 32.0 & 61.6 & 54.7 & 40.8 & 29.7 & 50.5 & 35.6 & 41.4 \\
Docling & 36.6 & 20.2 & 61.5 & 54.7 & 40.3 & 29.7 & 50.5 & 35.3 & 41.1 \\
HunyuanOCR-1.5 & 52.6 & 67.2 & 60.2 & 58.3 & 42.8 & 28.1 & 56.5 & 41.1 & 44.5 \\
DeepSeek-OCR-2 & 39.6 & 73.1 & 58.2 & 52.5 & 36.4 & 20.9 & 15.9 & 33.1 & 38.0 \\
LiteParse (ocria-nano) & 31.4 & 52.7 & 62.7 & 56.8 & 41.0 & 34.0 & 61.4 & 35.9 & 41.0 \\
PyMuPDF4LLM (OCR) & 15.9 & 18.6 & 41.7 & 30.3 & 21.7 & 12.7 & 27.6 & 14.7 & 20.8 \\
PP-StructureV3 & 19.8 & 67.2 & 47.0 & 31.2 & 28.1 & 15.9 & 47.2 & 21.5 & 23.9 \\
PyMuPDF4LLM & 4.4 & 14.9 & 37.7 & 12.0 & 18.4 & 9.1 & 26.3 & 9.3 & 12.8 \\
LiteParse (Tesseract) & 16.8 & 49.2 & 31.9 & 33.1 & 23.2 & 18.0 & 33.4 & 17.8 & 24.0 \\
LiteParse & 4.4 & 46.9 & 26.6 & 12.1 & 16.4 & 9.9 & 31.5 & 9.2 & 13.1 \\
OpenDataLoader & 4.4 & 14.3 & 21.2 & 12.6 & 14.3 & 10.1 & 23.3 & 9.3 & 12.6 \\
\midrule
tests & 1{,}935 & 5{,}060 & 16{,}642 & 3{,}024 & 10{,}284 & 6{,}303 & 3{,}553 & 9{,}492 & 13{,}657 \\
effective documents & 119 & 410 & 1{,}211 & 182 & 449 & 243 & 265 & 376 & 608 \\
\bottomrule

%% file: sections/app/related.tex
\section{Extended Related Work}
\label{app:related}
\label{sec:related}

\subsection{Document-parsing benchmarks}

\paragraph{Similarity to a single reference.}
Widely used academic parsing benchmarks compare a system's output with one reference transcription.
OmniDocBench \citep{ouyang2025omnidocbench} scores page text and reading order with normalized edit distance, tables with TEDS \citep{zhong2020pubtabnet}, and formulas with CDM \citep{wang2024cdm}. It has grown from 981 pages (v1.0) to 1{,}355 (v1.5) and 1{,}651 in its latest release, according to its repository, and has spawned re-captured \citep{zhou2026real5}, photographed \citep{du2025docptbench}, multilingual \citep{li2026mdpbench} and synthetic, source-traceable \citep{li2026puredocbench} variants.
READoc \citep{li2025readoc} scores whole multi-page documents. CC-OCR \citep{yang2025ccocr} and OCRBench v2 \citep{fu2025ocrbenchv2} cover parsing as one track among many and mix edit distance, TEDS, BLEU and F1.
These benchmarks are mostly deterministic and open, but their metrics inherit the weaknesses of string and tree distances (\cref{sec:related-metrics}), and several top models score above 90\% on OmniDocBench v1.5 \citep{li2026puredocbench}.

\paragraph{Unit tests.}
olmOCR-bench \citep{poznanski2025olmocr} introduced binary unit tests to document parsing: text present or absent, natural reading order, a table cell's immediate neighbors, KaTeX-rendered math, and baseline robustness.
\OPB{} descends directly from olmOCR-bench and reuses its reviewed tests (\cref{app:construction}).
However, olmOCR-bench is English, drawn from arXiv papers, web-crawled PDFs and public-domain scans; it has no test type for forms, and each table test asserts at most one relation between cells. Its best systems approach the ceiling set by its label noise. Near the top, gains often come from output conventions or post-processing worth one to two points rather than from better reading \citep{datalab2026whyopb,datalab2025saturating}.
fr-bench-pdf2md \citep{rigal2026frbench} carries the format to French documents.

\paragraph{Capability suites from vendors.}
ParseBench \citep{zhang2026parsebench} (LlamaIndex) scores about 2,000 enterprise pages on five dimensions, including charts and visual grounding, with a dedicated metric for each (record matching for tables, exact data points for charts, rule-based tests for text and layout), and reports their unweighted mean. Its table-record metric catches errors, such as swapped headers, that TEDS misses.
ParseBench-2 \citep{doulcet2026parsebench2} is the closest benchmark to \OPB. It compares text after removing Markdown and HTML syntax and treats benign changes of representation as free. It caps each page's score at one minus the combined penalties of the detected errors, weighted by severity. Its metrics were developed on 16{,}059 graded scenarios built from 330 perturbations, and penalize at most 3.4\% of the benign variants in any suite.
We share its goals, and its severity caps express a distinction that \OPB{} does not: that one wrong digit is worse than a missing comma. We differ in the unit of measurement: \OPB{} reports a pass rate over single-claim tests, and places its policy choices in which claims become tests, their budgets and the family weights, not in a severity cap. We also differ in per-test provenance, language coverage, and how the scorer's invariances are tested.
Other vendor benchmarks include Reducto's RD-TableBench \citep{reducto2024rdtablebench}, Extend's RealDocBench \citep{joshi2026realdocbench}, which scores question answering through a fixed LLM extractor, Unstructured's SCORE \citep{li2025score}, SoMark's DocParsingBench \citep{somark2026docparsingbench} and the Nanonets IDP Leaderboard \citep{nanonets2026idp}.

\subsection{What parsing metrics measure}
\label{sec:related-metrics}
Scoring against a single reference introduces construct-irrelevant variance \citep{messick1995validity}, known in machine translation as reference bias \citep{freitag2020bleu} and in LLM evaluation as format sensitivity \citep{sclar2024formatting,biderman2024lessons}.
Edit distance charges every substitution the same, whether it changes the case of a letter or a digit in an amount. It also counts a valid alternative reading order as many errors \citep{poznanski2025olmocr,rigal2026frbench}.
Once a transcription is mostly right, page-level edit distance is dominated by linearization choices (line breaks, list versus paragraph, caption placement, table rendering) and under-weights hallucinated spans and dropped entities \citep{rigal2026frbench,he2025fincriticaled}. Decomposing the score by error type recovers some of this \citep{bourne2026cev}. Vision-language parsers also silently \emph{correct} misspelled or unusual words, a failure invisible to benchmarks built from clean text \citep{lee2026readrewrite}.
OHRBench finds that edit distance does not rank parsers the way downstream retrieval accuracy does \citep{zhang2025ohrbench}.
TEDS couples structure with OCR, scores an output in the wrong wrapper as zero, and compresses distinct parsers into a narrow band \citep{horn2026beyond}. GriTS \citep{smock2023grits} and table-record metrics \citep{zhang2026parsebench} address parts of this.
CDM renders formulas and matches characters visually, but scores non-compiling LaTeX as zero \citep{wang2024cdm,li2026puredocbench}. Early handwritten-formula work already noted that one expression has several valid LaTeX encodings and proposed evaluating below the expression level, at symbols and their spatial relations \citep{awal2010hmer}.
FinCriticalED scores expert-labeled critical facts \citep{he2025fincriticaled}, the closest analogue to \OPB's per-claim tests, though its scoring instrument is a judge. Several recent works replace these metrics with LLM judges validated against human ratings \citep{horn2026beyond,horn2025formula}. They correlate better with humans than TEDS or CDM, at the costs described next.

\subsection{Models as judges}
Model judges show position, verbosity and self-preference biases \citep{zheng2023judging,wang2024fair,shi2024position}, and a scorer can change individual decisions when presentation order changes even when its aggregate ranking quality holds \citep{frohmann2026order}. They also show self-preference that grows with self-recognition \citep{panickssery2024selfpref}, susceptibility to content-free ``master key'' tokens \citep{zhao2025onetoken}, run-to-run variation even under greedy decoding \citep{atil2024nondeterminism}, and behavior that drifts as hosted models are updated \citep{chen2023chatgptdrift}. Human criteria also drift as people read outputs \citep{shankar2024validators}. A judge also favors systems trained on data from a related model, a contamination called preference leakage \citep{li2026preferenceleakage}.
Agreement between judges can exceed agreement between human raters, which suggests a shared prior rather than independent measurement \citep{horn2026beyond}.
For parsing, Reducto reports that frontier judges flag correct tables as wrong at non-trivial rates, and recommends grounding judges with a reference and splitting the rubric \citep{reducto2026judges}. In a small test, ParseBench-2 reports a judge that misjudges which of two flawed outputs is worse \citep{doulcet2026parsebench2}.
\OPB{} scoring uses no model judge.

\subsection{Evaluation science}
\paragraph{Label errors and construct validity.}
The three declarations of each \OPB{} test (\cref{sec:opb}) map onto validity theory \citep{messick1995validity,jacobs2021measurement}: the claim a test checks bears on content validity, what it treats as equivalent on measurement invariance, and where its answer came from on the error of the criterion itself. We use this vocabulary as a frame only; we do not fit psychometric models or test invariance formally.
Test sets carry label errors that can reverse model rankings \citep{northcutt2021pervasive,gema2025mmlu}. Unit tests are not exempt: an audit of hard SWE-bench Verified problems found flawed tests in most of them \citep{openai2026sweverified}. Psychometric signals can flag broken items \citep{truong2025fantastic}. Holding model outputs fixed and changing only the annotation reference moves a multilingual benchmark score by up to 4.95 F1 points, and 7.55 in one language \citep{kulshreshtha2026samegold}; the task there is PII annotation, not parsing.
A review of 445 LLM benchmarks found validity weaknesses in nearly all of them \citep{bean2025construct}, and benchmark checklists, documentation standards and risk registers have followed \citep{zhu2025abc,sokol2024benchmarkcards,mcgregor2025benchrisk}.
\paragraph{Saturation, contamination and leaderboards.}
Public benchmarks saturate and leak into training data \citep{schaeffer2026contamination,white2025livebench}, and leaderboards can be gamed by selective submission \citep{singh2025leaderboard}.
Responses include refreshed or newly collected test sets \citep{white2025livebench,jain2024livecodebench,deng2025swebenchpro} and successors filtered so current models fail them \citep{phan2026hle}.
\paragraph{Uncertainty.}
Evaluation items are rarely independent. Clustered standard errors and paired comparisons \citep{miller2024errorbars}, seed variance \citep{madaan2024variance} and stratified bootstraps \citep{agarwal2021precipice} are increasingly expected. Top observed scores are inflated by selection on noise, a winner's curse \citep{xu2026winnerscurse}; rank intervals represent ordering uncertainty formally \citep{neuhof2026rankintervals}; and small evaluation sets can lack the power to resolve claimed gains \citep{card2020power}.
\paragraph{Verifiable tests.}
Code benchmarks judge functional correctness with unit tests \citep{chen2021codex,austin2021mbpp,jimenez2024swebench}. EvalPlus showed that \emph{insufficient} tests over-approximate correctness and re-order models \citep{liu2023evalplus}, a warning that applies directly to sparse parsing tests. IFEval made instruction following checkable by deterministic verifiers \citep{zhou2023ifeval}. TestPrism observes that test-based evaluation changes when a single reference implementation is insufficient \citep{li2026testprism}.
\paragraph{Meta-evaluating metrics.}
Machine translation and NLG have long tested metrics with challenge sets and perturbations \citep{amrhein2022aces,sai2021perturbation}, and with error-annotated human evaluation \citep{freitag2021mqm}. SummEval is the canonical meta-evaluation of summarization metrics against human judgments across several quality dimensions \citep{fabbri2021summeval}. Document analysis has weighted layout errors by application scenario \citep{clausner2011prima}, a direct precedent for grading tolerance by stakes. Benchmark agreement itself can be tested \citep{perlitz2024agree}; across many LLM benchmarks the model-by-benchmark score matrix is close to low rank \citep{zeng2026everyeval}. Item response theory finds items that do not discriminate \citep{polo2024tinybenchmarks}. An average score integrates over the benchmark's difficulty distribution, so a headline depends as much on which items it contains as on the systems \citep{sun2026difficulty}; this concern motivates our analysis of family weights (\cref{sec:weighting}). Composite-indicator practice examines the same issue under the names of weighting, aggregation and compensability, since a strong component can mask a weak one \citep{oecd2008handbook}. Metric analysis also has a constraint-based tradition: Amig\'o et al.\ compare clustering metrics by the formal constraints each satisfies \citep{amigo2009clustering}, and \OPB's design properties (\cref{sec:scoring}) are constraints of this kind, each enforced by a test.\label{sec:related-formal}
\paragraph{Metamorphic and behavioral testing.}
When no oracle gives the right output, metamorphic testing checks \emph{relations} between the outputs for related inputs instead \citep{chen1998metamorphic,segura2016metamorphic,chen2018metamorphic}; a relation is a necessary property, so a violation exposes a defect and a satisfied relation proves nothing \citep{barr2015oracle}. Property-based testing checks such properties on generated inputs \citep{claessen2000quickcheck}. Mutation testing measures a test suite by the share of injected faults in the program that it catches \citep{demillo1978mutation,jia2011mutation}; \OPB's flip relations instead mutate the scorer's inputs. CheckList brought invariance and directional tests to NLP models \citep{ribeiro2020checklist}.
We apply the same idea one level up, to the \emph{scorer}. A grader's correct verdict is known for constructed pairs of outputs, so its equivalences and sensitivities can be stated as relations and tested. The closest prior work tests scorers this way. SANE derives metamorphic relations for LLM judges from each judge's specification \citep{ludwick2026sane}; DEMETR tests machine-translation metrics with minimal-pair perturbations that must lower the score \citep{karpinska2022demetr}; and the Judge Reliability Harness applies keep and flip perturbations to LLM judges \citep{dev2026jrh}. \OPB's scorer contains no model, and its relations, in both directions, are fixed, released and checked on generated inputs and on a sample of the released tests.
In molecular docking, PoseBusters showed that a battery of cheap necessary checks beside the headline metric can re-order a field \citep{buttenschoen2024posebusters}. \OPB's metamorphic relations play that role for its grader.